\documentclass[11pt]{article}

\usepackage[T1]{fontenc}
\usepackage[utf8]{inputenc}
\usepackage{lmodern}
\usepackage{microtype}
\usepackage[a4paper,margin=28mm]{geometry}
\usepackage{amsmath,amssymb,amsthm,mathtools}
\usepackage{array}
\usepackage[shortlabels]{enumitem}
\usepackage{etoolbox}
\usepackage{xcolor}
\makeatletter
\@ifundefined{mathcolor}{\input{mathcolor.ltx}}{}
\makeatother
\usepackage{hyperref}
\usepackage[nameinlink,capitalise,noabbrev]{cleveref}

\hypersetup{
  hidelinks,
  pdftitle={Approximation Theory for Transformers},
  pdfsubject={Exact realization, derivative approximation, and optimal rates under continuous parameter selection},
  pdfauthor={Filippo de Feo}
}

\setlist{itemsep=0.25em,topsep=0.35em}

\AtBeginEnvironment{thebibliography}{\setlength{\itemsep}{0pt}\setlength{\parskip}{0pt}}

\newtheorem{theorem}{Theorem}[section]
\newtheorem{lemma}[theorem]{Lemma}
\newtheorem{proposition}[theorem]{Proposition}
\newtheorem{corollary}[theorem]{Corollary}
\theoremstyle{definition}
\newtheorem{definition}[theorem]{Definition}
\newtheorem{remark}[theorem]{Remark}
\newtheorem{example}[theorem]{Example}
\newtheorem{notation}[theorem]{Notation}

\newcommand{\R}{\mathbb{R}}
\newcommand{\N}{\mathbb{N}}
\newcommand{\vecop}{\operatorname{vec}}
\newcommand{\softmax}{\operatorname{softmax}}
\newcommand{\MHA}{\operatorname{MHA}}
\newcommand{\FF}{\operatorname{FF}}
\newcommand{\supp}{\operatorname{supp}}
\newcommand{\cT}{\mathcal{T}}
\newcommand{\cN}{\mathcal{N}}
\newcommand{\cS}{\mathcal{S}}
\newcommand{\norm}[1]{\left\lVert #1\right\rVert}
\newcommand{\abs}[1]{\left\lvert #1\right\rvert}

\makeatletter
\NewDocumentCommand{\VRevisionPartialCite}{m o m}{\begingroup
  \def\VRevisionMarkCiteKey##1{\expandafter\let\csname VRevisionBlackCite@##1\endcsname\@empty
  }\forcsvlist{\VRevisionMarkCiteKey}{#1}\let\VRevisionOriginalCiteFormat\@cite@ofmt
  \renewcommand{\@cite@ofmt}[1]{\ifcsname VRevisionBlackCite@\@citeb\endcsname
      \textcolor{black}{\VRevisionOriginalCiteFormat{##1}}\else
      \VRevisionOriginalCiteFormat{##1}\fi
  }\IfNoValueTF{#2}{\cite{#3}}{\cite[#2]{#3}}\endgroup
}
\makeatother

\title{\bfseries Approximation Theory for Transformers}
\author{Filippo de Feo\thanks{Institut f\"ur Mathematik, Technische
Universit\"at Berlin. Email: \href{mailto:defeo@math.tu-berlin.de}{\texttt{defeo@math.tu-berlin.de}}.}}
\date{\textcolor{black}{26 September 2026}}

\makeatletter
\newenvironment{VRevisionBlackBlock}{\color{black}\pretocmd{\@makefntext}{\color{black}}{}{\PackageError{revision}{Could not color a revision footnote}{}}}{\par}
\makeatother

\begin{document}

\maketitle

\begin{abstract}
We establish the first comprehensive approximation theory for positional transformers
that parallels classical approximation theory for neural networks (NNs).
(i) We prove universal approximation uniformly on compact sets; in $L_\mu^p$; uniformly on compact sets together with derivatives up to order $k$; in weighted Sobolev norms. (ii) We establish $L^p$, Sobolev, $C^k$, and Barron approximation rates.
(iii) The $L^p$ rate is optimal under continuous parameter selection.
\textcolor{black}{The dimension-dependent rates also account for local and sparse token dependence.}
All these results follow from an exact realization theorem, {showing}
that a positional transformer \textcolor{black}{with masked attention,} acting on $n$ tokens, realizes families of
\textcolor{black}{NNs with shared weights and affine positional biases}.
This yields a transfer \textcolor{black}{principle by which transformers inherit NN universality}
results and approximation rates.
\end{abstract}

\tableofcontents

\section{Introduction}

\subsection{Main results}
\label{sec:main-results}
Approximation theory for transformers remains fundamentally incomplete: existing
results address particular architectures, target classes, or error criteria,
while many foundational questions are still open. This contrasts with the extensive
approximation theory available for classical neural networks (NNs) \cite{hornik1991capabilities,pinkus1999approximation}.
In this manuscript, we consider positional encoder transformers acting on $n$ tokens
\textcolor{black}{with a fixed attention mask} $\mathcolor{black}{\mathbf M=(M}_{\mathcolor{black}{i}})_{\mathcolor{black}{i=1}}^{\mathcolor{black}{n}}$\textcolor{black}{, where}
$\mathcolor{black}{M}_{\mathcolor{black}{i}}\mathcolor{black}{\subseteq\{1,\ldots,n\}}$ \textcolor{black}{is the nonempty set of positions that token} $\mathcolor{black}{i}$ \textcolor{black}{can attend to.}
We prove the four universal approximation theorems of Hornik, establish $L^p$, Sobolev, $C^k$,
and Barron rates, and show optimality under continuous parameter selection.
\textit{To the best of our knowledge, this is the first comprehensive approximation theory for a transformer class that parallels the classical theory for NNs}.
We refer to \cref{sec:literature} for a literature review and a comparison with our work.

\paragraph{Exact realization and transfer principle.}
\textcolor{black}{A transformer's feed-forward sublayers are themselves NNs,}
\textcolor{black}{which suggests the following natural two-step approach.}
\begin{enumerate}[label=(\roman*)]
\item \textcolor{black}{We first adapt classical shallow NN approximation results
to approximate the target by a family of NNs, in a form compatible with the
transformer's shared tokenwise feed-forward layer and readout: a family of
networks with shared weights and affine positional biases (\cref{def:shallow-families});
Appendices~\ref{app:proofs-hornik}, \ref{app:proofs-rates}, and~\ref{app:unmasked-rate-transfer}
show that this restriction preserves NN universality and rates.}
\item We prove an exact realization theorem (\cref{thm:compiler}):
a positional transformer acting on $n$ tokens in $\R^d$, with enough
attention heads and model width, realizes \textcolor{black}{the family} of 
\textcolor{black}{NNs in step (i)} exactly as soon as its number $Lq$ of feed-forward hidden units
($L$ is the depth of the transformer and $q$ the hidden width of the
feed-forward network in each block) is at least their hidden
width.\footnote{In particular, a single encoder block suffices.}
\textcolor{black}{When several tokens are visible from position} $\mathcolor{black}{i}$ ($\mathcolor{black}{|M}_{\mathcolor{black}{i}}\mathcolor{black}{|>1}$\textcolor{black}{), softmax}
\textcolor{black}{assigns each a positive weight, so a single head cannot select any one of them by its}
\textcolor{black}{attention weights alone. Instead,} \textit{\textcolor{black}{we engineer a novel mechanism that allows the output matrix to undo the mixing of the visible tokens induced by  attention. This enables the feed-forward sublayers to evaluate exactly the hidden units}
\textcolor{black}{of the NNs being realized.}} \textcolor{black}{We explain this idea in \cref{sec:compiler} and in more detail}
\textcolor{black}{at the beginning of the proof in Appendix}~\textcolor{black}{\ref{app:proof-compiler}.}
\end{enumerate}
\textcolor{black}{Together, (i) and (ii) yield a} \textbf{\textcolor{black}{transfer principle}} \textcolor{black}{by which positional transformers}
\textcolor{black}{inherit NN universality} results and approximation rates.

\paragraph{Universal Approximation.}
We first transfer the four Universal Approximation Theorems (UATs) of Hornik
\cite{hornik1991capabilities} within our transformer class: compact-uniform and arbitrary-finite-measure $L^p$
density, compact-open $C^k$ density, and density in weighted Sobolev spaces (\cref{sec:hornik}). Our UATs also apply to encoder--transformer--decoder architectures in operator learning (\cref{rem:operator-learning}).

\paragraph{Approximation rates.}
The quantitative consequences
include $L^p$ rates ($(Lq)^{-s/(d\,n_{\mathcolor{black}{\mathbf J}})}$),
Sobolev rates ($(Lq)^{-(s-k)/(d\,n_{\mathcolor{black}{\mathbf J}})}$),
$C^k$ rates for H\"older targets ($(Lq)^{-(r+\alpha-k)/(d\,n_{\mathcolor{black}{\mathbf J}})}$), and spectral Barron rates
($(Lq)^{-1/2}$) (\cref{sec:rates}).
Here $s$ is the Sobolev smoothness order; $k$ is the
highest derivative order measured in the approximation error;
 $r+\alpha$ is the H\"older smoothness, with integer $r\geq0$
and $0<\alpha\leq1$. Since the total parameter count $P_{\mathfrak a}$
is proportional to $Lq$, these are rates in $P_{\mathfrak a}$,
and they have the same exponents as the source shallow-network bounds.
\textcolor{black}{Here, we consider targets} $\mathcolor{black}{f}$ \textcolor{black}{whose} $\mathcolor{black}{i}$\textcolor{black}{-th component} $\mathcolor{black}{f}_{\mathcolor{black}{i}}$ \textcolor{black}{depends on the input}
\textcolor{black}{tokens in a prescribed set} $\mathcolor{black}{J}_{\mathcolor{black}{i}}$ \textcolor{black}{of positions visible from} $\mathcolor{black}{i}$
\textcolor{black}{(active token dependence; this setting includes local, sparse, and causal targets; see \cref{def:active-token-dependence}); for}
$\mathcolor{black}{\mathbf J=(J}_{\mathcolor{black}{1}}\mathcolor{black}{,\ldots,J}_{\mathcolor{black}{n}})$, $\mathcolor{black}{n}_{\mathcolor{black}{\mathbf J}}\mathcolor{black}{=\max}_{\mathcolor{black}{1\leq i\leq n}}\mathcolor{black}{|J}_{\mathcolor{black}{i}}\mathcolor{black}{|}$ \textcolor{black}{is} 
 \textcolor{black}{the largest cardinality.}

\paragraph{Optimality under continuous selection.}
For every smooth nonpolynomial activation, the transfer mechanism
yields an affine, $L^p$-continuous parameter selector attaining the rate
$P^{-s/(d\,n_{\mathcolor{black}{\mathbf J}})}$ at total parameter budget $P$ (\cref{sec:lower}). The classical
continuous-information lower bound makes this exponent optimal among
all methods with continuous selection of their real parameters within that budget.

\paragraph{Transformers with deep feed-forward sublayers.}
In \cref{sec:deep}, we also consider transformers whose feed-forward sublayers have several hidden
layers: the exact realization theorem extends to them, and approximation
results for deep networks transfer.

\paragraph{\textcolor{black}{Equivariant targets.}}
\textcolor{black}{Our main theorems cover permutation-equivariant targets. However, the approximants need not themselves be equivariant}. \textcolor{black}{In Appendix}~\textcolor{black}{\ref{sec:equivariant}, we show how to}
\textcolor{black}{construct equivariant transformer approximants}.

\subsection{Relation to the state of the art}
\label{sec:literature}

\paragraph{Exact realization and transfer principle.} Exact realizations yielding transfer principles have precedents in machine learning:
these were established
in \cite{petersen2020equivalence}
between NNs and convolutional NNs.
For transformers,  \cite{gu2026maxout} provides them via exact
realizations of maxout and ReLU networks on \textcolor{black}{compact input sets using transformers with hardmax}
\textcolor{black}{attention; see also}
\VRevisionPartialCite{kratsios2025context}[\textcolor{black}{Proposition~11}]{kratsios2025context} \textcolor{black}{for (non-standard) measure-valued attention, no positional encoding,}
\textcolor{black}{and activation} $\mathcolor{black}{\sigma(x)\coloneqq\alpha}_{\mathcolor{black}{1}}\mathcolor{black}{x}^{\mathcolor{black}{p}}$ \textcolor{black}{for} $\mathcolor{black}{x\geq 0}$, $\mathcolor{black}{\sigma(x)\coloneqq\alpha}_{\mathcolor{black}{2}}\mathcolor{black}{x}$ \textcolor{black}{for} $\mathcolor{black}{x<0}$;
 \cite[Proposition~A.1]{kratsios2026adaptivity} provides these in a single-token setting, without positional
encoding 
(see also \cite[Proposition~C.3]{hong2026closedform} for ReLU activation)\textcolor{black}{;}
\textcolor{black}{Appendix~\ref{app:exact-realization-comparison} identifies obstacles to directly extending the constructions of
Kratsios and Furuya~\cite{kratsios2025context}, Kratsios et al.~\cite{kratsios2026adaptivity}, and Hong et al.~\cite{hong2026closedform}
to standard softmax attention over $n$ tokens.
In contrast, our \cref{thm:compiler} implies exact realization of network families with arbitrary activation
via positional transformers acting on $n$ tokens with masked softmax attention.}

\paragraph{Universal Approximation.}
\emph{Uniform approximation on compact sets.}
The papers \cite{jiao2025regression,lai2026minimax} prove uniform approximation of H\"older
targets on $[0,1]^{d\times n}$ by positional transformers with
ReLU feed-forward networks. \cite{alberti2023sumformer}
\textcolor{black}{proves compact-uniform approximation of continuous permutation-equivariant maps}
\textcolor{black}{without positional encodings}.\footnote{Further compact-uniform universal approximation results are
obtained via positional softmax-attention approximations of maxout and ReLU
networks \cite{gu2026maxout,hu2026relu}, whose constructions add an
auxiliary token. Other compact-uniform results include softmax-attention
universality with additional sequence-wise linear maps
\cite[Theorem~D.1]{hu2026softmax} and H\"older approximation with an
accuracy-dependent number of latent tokens \cite{shi2026localglobal}.}
To the best of our knowledge, these results leave open compact-uniform universality
for positional residual encoders with general continuous nonpolynomial feed-forward activations. Our \cref{thm:hornik2} fills this gap by transferring the
shallow-network compact-open universal approximation theorems
\cite[Theorem 3.1]{pinkus1999approximation} and
\cite[Theorem 2]{hornik1991capabilities}.

\emph{Integral approximation in $L_\mu^p$.}
For fixed-length positional transformers,
\cite{yun2020transformers} establishes universality using
fixed-width, variable-depth networks with ReLU feed-forward
layers; \cite{kajitsuka2024one} uses one
softmax attention layer between two ReLU feed-forward networks.
 \cite{cheng2025unified} gives a broader criterion
requiring an affine-invariant feed-forward family containing
a non-affine Lipschitz map and token-distinguishing attention,
with unrestricted depth.
These results concern continuous targets on compact domains
in Lebesgue $L^p$ (see also \cite{yang2023parrot} \textcolor{black}{for universal approximation in probability).}
\cite{jiao2025regression} also gives $L^p$
approximation bounds on compact domains for H\"older and $W^{1,p}$ targets.\footnote{Related results cover sparse positional
transformers \cite{yun2020sparse,zaheer2020bigbird},
attention-only models \cite[Theorem~G.1]{hu2026softmax},
set models \cite{lee2019set,selby2022multiset},
modified architectures
\cite{luo2022powerful,ramapuram2025sigmoid,liu2025maxaffine,jiao2026curse},
and prompting, in-context, operator, or finite-vocabulary settings
\cite{furuya2025incontext,furuya2026lipschitz,
furuya2026functiongraph,wang2023prompt,petrov2024prompting,
hu2025prompt,hu2026incontext,hsu2026prompting,ma2025vocabulary}.}
\VRevisionPartialCite{backdeluca2025positional}{backdeluca2025positional}
\textcolor{black}{establishes an approximate simulation of massively parallel computations using positional attention for routing and classical NN}
\textcolor{black}{universality via a family of NNs with shared weights and positional biases}.
To the best of our knowledge, existing transformer
universality results leave open universality under arbitrary finite Borel
input measures and merely measurable activation functions.
Our \cref{thm:hornik1} establishes this result for positional transformers by transferring
 \cite[Theorem 1]{hornik1991capabilities}.

\emph{Derivative approximation.}
The preceding function-value approximation results leave open
whether transformers can simultaneously approximate sufficiently smooth
maps and their input derivatives.
To the best of our knowledge, \cref{thm:hornik3,thm:hornik4} provide the
first UATs for transformers that simultaneously approximate functions and their
derivatives in the compact-open $C^k$ topology and weighted Sobolev norms
(for arbitrary finite input measures).

To the best of our knowledge, \cref{thm:hornik2,thm:hornik1,thm:hornik3,thm:hornik4} give the first
complete analogues of Hornik's four classical universal approximation theorems
\cite{hornik1991capabilities} for transformers.

\paragraph{Rates and optimality.}
\emph{Function-value rates.}
For fixed-length positional transformers, the input dimension is $nd$.
With $P$ denoting the total parameter budget, \cite{lai2026minimax} gives an
$L^p$ error bound $O(P^{-(s+\lambda)/(nd)})$ for $C^{s,\lambda}$ targets,
using deep ReLU feed-forward networks.
\cite{jiao2025regression} gives $L^p$ error bounds
$O(P^{-\alpha/(nd)})$ for $\alpha$-H\"older targets and
$O(P^{-1/(nd)})$ for $W^{1,p}$ targets.
For $\alpha$-H\"older targets, \cite[Theorem~4.1]{he2026holder} gives an $L^2$
error bound $O(P^{-\alpha/(nd)})$, using bounded-width ReLU
blocks and one active softmax attention layer.
\cite{yu2025headcount} \textcolor{black}{obtains uniform} $\mathcolor{black}{\varepsilon}$\textcolor{black}{-approximation}
\textcolor{black}{of generalized} $\mathcolor{black}{D}$\textcolor{black}{-retrieval targets using a five-layer ReLU feed-forward}
\textcolor{black}{network and an encoder and feed-forward parameter budget of}
$\mathcolor{black}{O(\varepsilon}^{\mathcolor{black}{-(1+\gamma)}})$ \textcolor{black}{under their component approximation assumptions.}
\cite{siegel2026equivariant} \textcolor{black}{proves uniform}
\textcolor{black}{approximation of permutation-equivariant} $\mathcolor{black}{\alpha}$\textcolor{black}{-H\"older maps on} $\mathcolor{black}{([0,1]}^{\mathcolor{black}{d}})^{\mathcolor{black}{n}}$
\textcolor{black}{by transformers with ReLU activation, with a parameter bound of}
$\mathcolor{black}{\widetilde O(\varepsilon}^{\mathcolor{black}{-nd/(2\alpha)}})$ \textcolor{black}{for uniform error} $\mathcolor{black}{\varepsilon}$
\textcolor{black}{under their dimension assumptions}.\footnote{Other rates concern
pairwise coupling of temporal features~\cite{jiang2024approximation},
long but sparse memories~\cite{wang2024expressive},
column-symmetric polynomials~\cite{takeshita2025polynomials},
infinite-dimensional inputs~\cite{takakura2023infinite},
or low-dimensional manifolds with uniform rates depending on intrinsic
dimension~\cite{havrilla2024scaling};
other constructions use ReLU and floor activations and bias matrices
with different columns~\cite{jiao2026curse}.}
However, for positional transformers with general smooth activations,
these cited results leave open the $L^p$ rate
$P^{-s/(nd)}$ for $W^{s,p}$ targets
\textcolor{black}{and} $\mathcolor{black}{P}^{\mathcolor{black}{-s/(n}_{\mathcolor{black}{\mathbf J}}\mathcolor{black}{d)}}$ for $\mathcolor{black}{W}_{\mathcolor{black}{\mathbf J}}^{\mathcolor{black}{s,p}}$ \textcolor{black}{targets (see \eqref{eq:local-norm})}.
Our \cref{thm:sobolev-rate} with $k=0$ establishes \textcolor{black}{both rates}.

\emph{Derivative and Barron rates.}
To the best of our knowledge, rates for simultaneous approximation
of sufficiently smooth target maps and their derivatives via transformers remain open.
Our results in \cref{sec:rates} provide
the first Sobolev, $C^k$, and Barron derivative-approximation rates
for transformers by transferring classical NN rates.

\emph{Optimality.}
Despite existing upper bounds, questions about optimality
of transformer approximation rates remain, to the best of our knowledge, open.\footnote{Lower bounds for transformer approximation exist but do not match the known upper bounds; see \cite{he2026holder,yu2025headcount}.}
Our \cref{thm:optimal-sobolev} resolves one such question:
 it attains the function-value rate $P^{-s/(n_{\mathbf J}d)}$ with an affine,
$L^p$-continuous parameter selector.

In view of the above comparisons, this manuscript establishes, to the best of our knowledge, the first comprehensive approximation theory for a transformer class that parallels the classical theory for NNs.

\textcolor{black}{In Appendix}~\textcolor{black}{\ref{app:detailed-comparison}, we further compare}
\textcolor{black}{our results with selected works on exact realization}~\VRevisionPartialCite{kratsios2026adaptivity,hong2026closedform,kratsios2025context}{kratsios2026adaptivity,hong2026closedform,kratsios2025context}
\textcolor{black}{and approximation results}~\VRevisionPartialCite{yu2025headcount,backdeluca2025positional,alberti2023sumformer,siegel2026equivariant}{yu2025headcount,backdeluca2025positional,alberti2023sumformer,siegel2026equivariant}.

\paragraph{Outline.}
\Cref{sec:architecture} defines the transformer class;
\cref{sec:compiler} states the exact realization theorem;
\Cref{sec:hornik} develops universal approximation theorems; \Cref{sec:rates} develops quantitative approximation
rates; \cref{sec:lower} establishes optimality under continuous
selection;
\cref{sec:spaces} introduces notations (token spaces and approximation norms); Appendix~\ref{app:proofs} collects the proofs, grouped by main-text section; \cref{sec:deep} treats transformers with deep feed-forward sublayers\textcolor{black}{; Appendix}~\textcolor{black}{\ref{sec:equivariant} discusses equivariant targets}.
\textcolor{black}{Appendix}~\textcolor{black}{\ref{app:detailed-comparison} gives a further comparison with selected works}.

\section{Transformer architecture}
\label{sec:architecture}
Transformers were introduced in \cite{vaswani2017attention}. We use
sequence-to-sequence positional transformers with \textcolor{black}{masked} softmax attention
and, as in \VRevisionPartialCite{yun2020transformers}{yun2020transformers,kim2023memorization,kajitsuka2025optimal,jiao2025regression},
without layer normalization.

\begin{definition}[Positional transformer]
\label[definition]{def:class-pe}
Fix the sequence length $n$, \textcolor{black}{a mask} $\mathcolor{black}{\mathbf M=(M}_{\mathcolor{black}{i}})_{\mathcolor{black}{i=1}}^{\mathcolor{black}{n}}$ \textcolor{black}{(see Appendix}~\textcolor{black}{\ref{app:tokens-masks})}, the token dimension $d$, an activation
function $\sigma:\R\to\R$, and positive integers $w$ (model width, i.e.\ the embedding dimension),
$H$ (number of attention heads), $t$ (head dimension), $q$ (feed-forward
hidden width), and $L$ (depth). Tokens are represented as columns.

\emph{(i) Embedding layer.} Choose $E_{\mathrm{in}}\in\R^{w\times d}$ and
positional vectors $p_1,\ldots,p_n\in\R^w$ and let
$P_{\mathrm{pos}}\coloneqq(p_1,\ldots,p_n)\in\R^{w\times n}$.
For an input $X\in\R^{d\times n}$, define
\[
 Z(X)=(z_1(X),\ldots,z_n(X))\coloneqq E_{\mathrm{in}}X+P_{\mathrm{pos}}\in\R^{w\times n}.
\]

\emph{(ii) Encoder block.} Choose query, key, and value projections,
an output projection, and feed-forward parameters
$W_Q^h,W_K^h,W_V^h\in\R^{t\times w}$ $(1\leq h\leq H)$,
$W_O\in\R^{w\times Ht}$, $B_1\in\R^{q\times w}$,
$B_2\in\R^{w\times q}$, $b_1\in\R^q$, and $b_2\in\R^w$.
For $Z\in\R^{w\times n}$, write $z_i\coloneqq Z_{:,i}$.
Define the attention matrix $\Pi^{(h)}(Z)\in\R^{n\times n}$,
the output of head $h$, the multi-head attention output, and its residual update, respectively, by
\[
\begin{aligned}
 \Pi^{(h)}_{ij}(Z)&\coloneqq
 \left[\softmax_{\mathcolor{black}{M}_{\mathcolor{black}{i}}}\!\left(\bigl(\langle W_Q^hz_i,W_K^hz_\ell\rangle\bigr)_{\ell=1}^{n}\right)\right]_j
 =\frac{\mathcolor{black}{\mathbf1}_{\mathcolor{black}{\{j\in M}_{\mathcolor{black}{i}}\}}\exp\langle W_Q^hz_i,W_K^hz_j\rangle}
 {\sum_{\ell\mathcolor{black}{\in M}_{\mathcolor{black}{i}}}\exp\langle W_Q^hz_i,W_K^hz_\ell\rangle},\\
 \operatorname{head}_h(Z)&\coloneqq W_V^hZ\,\bigl(\Pi^{(h)}(Z)\bigr)^\top\in\R^{t\times n},\qquad [\operatorname{head}_h(Z)]_{:,i}=\sum_{j=1}^n\Pi^{(h)}_{ij}(Z)W_V^hz_j,\\
 \MHA(Z)&\coloneqq W_O
 \begin{pmatrix}\operatorname{head}_1(Z)\\\vdots\\\operatorname{head}_H(Z)\end{pmatrix}\in\R^{w\times n},\\
 U(Z)&\coloneqq Z+\MHA(Z)\in\R^{w\times n},\qquad [U(Z)]_{:,i}=z_i+[\MHA(Z)]_{:,i}.
\end{aligned}
\]
\textcolor{black}{Here} $1\leq i,j\leq n$\textcolor{black}{, and} $\mathcolor{black}{\softmax}_{\mathcolor{black}{M}_{\mathcolor{black}{i}}}$ \textcolor{black}{normalizes over} $\mathcolor{black}{M}_{\mathcolor{black}{i}}$ \textcolor{black}{and assigns zero weight outside} $\mathcolor{black}{M}_{\mathcolor{black}{i}}$.
For $Y\in\R^{w\times n}$, define the feed-forward map $\FF(Y)\in\R^{w\times n}$ by
\[
 \FF(Y)\coloneqq B_2\sigma^\bullet(B_1Y+b_1\mathbf1_n^\top)+b_2\mathbf1_n^\top,\quad
 [\FF(Y)]_{:,i}=B_2\sigma^\bullet(B_1Y_{:,i}+b_1)+b_2,\quad 1\leq i\leq n,
\]
where $\sigma^\bullet$ applies $\sigma$ entrywise (\cref{sec:spaces}), and
$\mathbf1_n\in\R^n$ is the column vector of $n$ ones.
The encoder block $\mathcal B_\sigma:\R^{w\times n}\to\R^{w\times n}$ is
\[
 \mathcal B_\sigma(Z)\coloneqq U(Z)+\FF(U(Z)).
\]

\emph{(iii) Readout.} Choose $R_d\in\R^{d\times w}$, shared across all
output tokens; the readout is $Y\mapsto R_dY\in\R^{d\times n}$ for
$Y\in\R^{w\times n}$.

\emph{(iv) Positional transformer.} Let
$\mathcal B_{(1)},\ldots,\mathcal B_{(L)}$ be $L$ blocks as in
(ii), with the common dimensions $w,H,t,q$ and independent parameters
(indexed by the block, $W_{O,(u)},B_{1,(u)},\ldots$, when the
block matters), and put
\[
 T(X)\coloneqq R_d\bigl(\mathcal B_{(L)}\circ\cdots\circ\mathcal B_{(1)}\bigr)\bigl(Z(X)\bigr)\in\R^{d\times n}.
\]
\textcolor{black}{The fixed mask is suppressed in the notation.} The class of transformers $\cT^{\mathrm{PE}}_{n,d}(\sigma)$ consists of all maps
$T:\R^{d\times n}\to\R^{d\times n}$ so obtained, taking the union over all
positive integers $w,L,H,t,q$ and all real parameters of the stated
shapes.
\end{definition}

\textcolor{black}{We write} $\mathcolor{black}{\cT}^{\mathcolor{black}{\mathrm{PE}}}_{\mathcolor{black}{n,d,\mathbf J}}\mathcolor{black}{(\sigma)}$ \textcolor{black}{for the subclass of} $\mathcolor{black}{\cT}^{\mathcolor{black}{\mathrm{PE}}}_{\mathcolor{black}{n,d}}\mathcolor{black}{(\sigma)}$ \textcolor{black}{whose input--output maps have active token dependence prescribed by} $\mathcolor{black}{\mathbf J}$ \textcolor{black}{in the sense of Definition}~\textcolor{black}{\ref{def:active-token-dependence}.}
\textcolor{black}{We call the members of} $\mathcolor{black}{\cT}^{\mathcolor{black}{\mathrm{PE}}}_{\mathcolor{black}{n,d,\mathbf M}}\mathcolor{black}{(\sigma)}$ \emph{\textcolor{black}{mask-compatible}}.

An \emph{architecture} is a tuple $\mathfrak a=(w,L,H,t,q)$ of positive integers: the model
width, depth, number of heads, head dimension, and feed-forward width in \cref{def:class-pe}.
It leaves all weights and biases, including the positional vectors, unspecified.
The total parameter count $P_{\mathfrak a}$ is\footnote{The contributions
are as follows: input embedding, $wd$; positional vectors, $nw$; readout, $dw$; and, per block, query, key,
and value matrices, $3Htw$; attention output matrix, $Htw$; feed-forward matrices, $2qw$;
feed-forward biases, $q+w$.}
\begin{equation}\label{eq:full-parameter-count}
 P_{\mathfrak a}=w(2d+n)+
 L(4Htw+2qw+q+w).
\end{equation}
We write $T_{\mathfrak a}(\vartheta)$ for the transformer of architecture $\mathfrak a$ with
parameters $\vartheta\in\R^{P_{\mathfrak a}}$, and
$\cT_{\mathfrak a}(\sigma)\coloneqq\{T_{\mathfrak a}(\vartheta):\vartheta\in\R^{P_{\mathfrak a}}\}$,
so that $\cT^{\mathrm{PE}}_{n,d}(\sigma)=\bigcup_{\mathfrak a}\cT_{\mathfrak a}(\sigma)$.

\textcolor{black}{For a prescribed token dependence pattern $\mathbf J$, let $\cT_{\mathfrak a,\mathbf J}(\sigma)$ denote the subclass of $\cT_{\mathfrak a}(\sigma)$ whose maps have active token dependence prescribed by $\mathbf J$ (recall \cref{def:active-token-dependence}). Then
$\cT^{\mathrm{PE}}_{n,d,\mathbf J}(\sigma)=\bigcup_{\mathfrak a}\cT_{\mathfrak a,\mathbf J}(\sigma)$.}
\par

\section{Exact realization}
\label{sec:compiler}
In this section, we state an exact realization theorem for transformers (\cref{thm:compiler}), the mechanism on which our approximation theory is built. The reader interested only in the approximation results can go directly to \cref{sec:hornik,sec:rates,sec:lower}, reading only \cref{def:effective,def:architectures}.

\subsection{The exact realization theorem}\label{sec:realization-theorem}

Given a \textcolor{black}{mask-compatible} target $f:\R^{d\times n}\to \R^{d\times n},$ $f(X)=(f_1(X),\ldots,f_n(X))$ \textcolor{black}{(see Definition}~\textcolor{black}{\ref{def:active-token-dependence})}, we seek a
transformer whose $i$th output token approximates $f_i(X)\in\R^d$ for all $i$.
Classical approximation theory provides shallow-network approximants to the
vector-valued map $f$. To transfer approximation to our transformer
architecture, we construct NN approximants in a form compatible with its
shared tokenwise feed-forward layer and readout: a family of networks $\mathcolor{black}{\Phi}$ sharing input
and output weights, with \textcolor{black}{affine positional} biases
(see also \cref{rem:tokenwise-output}).
{The arguments in Appendices~\ref{app:proofs-hornik} and~\ref{app:proofs-rates}
show that this restriction preserves universality and the stated rate exponents.}
We then realize
these families \textcolor{black}{on their visible inputs} exactly \textcolor{black}{via a transformer} $\mathcolor{black}{T}_{\mathcolor{black}{\Phi}}$, placing $\Phi_i(\vecop X)$ at token $i$
(\cref{thm:compiler}); the positional vectors supply the position
dependence internally.

\textcolor{black}{Let} $\mathcolor{black}{\rho}_{\mathcolor{black}{i}}\mathcolor{black}{\in\R}^{\mathcolor{black}{g}}$, $\mathcolor{black}{i=1,\ldots,n}$\textcolor{black}{, be positional codes (\cref{def:code}). The associated linear map} $\mathcolor{black}{E}_{\mathcolor{black}{i}}^{\mathcolor{black}{\mathbf M}}\mathcolor{black}{:\R}^{\mathcolor{black}{nd}}\mathcolor{black}{\to\R}^{\mathcolor{black}{nd}}$\textcolor{black}{, defined in Appendix}~\textcolor{black}{\ref{app:positional-codes} by \eqref{eq:visible-input}, encodes exactly the visible tokens: its value depends only on those tokens and determines them uniquely (recall \cref{lem:masked-recovery}). For full attention,} $\mathcolor{black}{E}_{\mathcolor{black}{i}}^{\mathcolor{black}{\mathbf M}}\mathcolor{black}{=I}_{\mathcolor{black}{nd}}$.

\begin{definition}[\textcolor{black}{Networks with shared affine positional biases}]
\label[definition]{def:shallow-families}
For a scalar activation
$\sigma:\R\to\R$, define the class of shallow network families with shared weights\footnote{Recall that $\sigma^\bullet$ applies $\sigma$ coordinatewise. See \cref{sec:spaces}.}
\begin{equation}\label{eq:mlpclass}
 \cS_{n,d}(\sigma):=\bigcup_{m\geq1}
 \left\{\boldsymbol\Phi=(\Phi_i)_{i=1}^n:
 \Phi_i(\xi)=C\sigma^\bullet(A\mathcolor{black}{E}_{\mathcolor{black}{i}}^{\mathcolor{black}{\mathbf M}}\xi+\mathcolor{black}{B\rho}_i+b)+c\right\},
\end{equation}
where $A\in\R^{m\times nd}$, $\mathcolor{black}{B\in\R}^{\mathcolor{black}{m\times g}}$,
$b\in\R^m$,
$C\in\R^{d\times m}$, and $c\in\R^d$ are shared across positions;
$m$ is the common hidden width. For $\boldsymbol\Phi\in\cS_{n,d}(\sigma)$,
write its matrix-valued evaluation as
\[
 \boldsymbol\Phi(\xi)
 :=\begin{pmatrix}\Phi_1(\xi)&\cdots&\Phi_n(\xi)\end{pmatrix}
 \in\R^{d\times n}.
\]
Equivalently, use the ordinary
network $\Phi(\xi,\eta)=C\sigma^\bullet(A\xi+\mathcolor{black}{B}\eta+b)+c$ on
$\R^{nd}\times\R^{\mathcolor{black}{g}}$ and set $\Phi_i(\xi)=\Phi(\mathcolor{black}{E}_{\mathcolor{black}{i}}^{\mathcolor{black}{\mathbf M}}\xi,\mathcolor{black}{\rho}_i)$.
\end{definition}

We briefly explain how the exact realization of \cref{thm:compiler}
works; Appendix~\ref{app:proofs-compiler} gives a more detailed explanation of
this idea and the full proof. We partition the hidden units of the shared network family $\mathcolor{black}{\boldsymbol\Phi}$ into groups.
\textcolor{black}{When several tokens are visible from position $i$ ($|M_{i}|>1$), softmax
assigns each a positive weight, so a single head cannot select any one of them by its
attention weights alone.
Instead, at token $i$, attention head $h$ computes the weighted sum
$\sum_{j=1}^{n} (SF_{i})_{hj}x_{j}$, where $S$ is an invertible mixing matrix (see \cref{def:code})
and $F_{i}$ defines the encoding $E_{i}^{\mathbf M}=F_{i}\otimes I_{d}$
of the tokens visible at position $i$ (see \eqref{eq:visible-input}).
From these sums we recover either the encoded visible input $E_{i}^{\mathbf M}\vecop(X)$ or the input-dependent terms in the current group's preactivations.
The feed-forward sublayer evaluates that group.
The head count $H$ and head dimension $t$ determine how many blocks are needed for the attention computations, while the working width $s_{w}$ and feed-forward width $q$ determine how many hidden units can be evaluated in each group.}
The following definition records the resulting effective depth
and width.
\begin{definition}[Effective resources]
\label[definition]{def:effective}
Let $g$ be the dimension of a positional encoding,\footnote{See \cref{def:code}; $g=n$ for the one-hot encoding, $g=2$ for the Vandermonde encoding \textcolor{black}{when $n\geq2$}, and $g=3$ for the Gaussian encoding. We call the last two \emph{compact}, since their dimension does not depend on $n$.} and let $L,q,H,t\geq1$ and $w\geq2d+g+1$ be the depth, feed-forward hidden width, number of heads, head dimension, and model width of an architecture. Its \emph{required head count} $H_*\coloneqq n\lceil d/t\rceil$ is the number of head evaluations used by the construction in the proof of \cref{thm:compiler} to \textcolor{black}{recover the visible-input representation;} its \emph{stage length} $G\coloneqq\lceil H_*/H\rceil$ is the number of blocks over which they are spread; its \emph{working width} is $s_w\coloneqq w-2d-g$; its \emph{effective width} is $q_*\coloneqq q$ if $s_w\geq nd$ and $q_*\coloneqq\min\{q,s_w\}$ otherwise; and its \emph{effective depth} is $L_*\coloneqq L-G+1$ if $s_w\geq nd$ and $L_*\coloneqq\lfloor L/G\rfloor$ otherwise.
\end{definition}
The proof of the following result is given in Appendix~\ref{app:proofs-compiler}.
\begin{theorem}[Exact realization]
\label{thm:compiler}
Fix \textcolor{black}{$n\in\N$}, $d\geq1$, and an arbitrary scalar function $\sigma:\R\to\R$.
Let $\boldsymbol\Phi\in\cS_{n,d}(\sigma)$ be represented with common
hidden width $m$, and let $L,q,H,t,w$ be as in \cref{def:effective}. If $L_*q_*\geq m$, there
exists $T_{\boldsymbol\Phi}\in\cT_{\mathfrak a\mathcolor{black}{,\mathbf M}}(\sigma)$, $\mathfrak a=(w,L,H,t,q)$, such that
\begin{equation}\label{eq:exact}
  T_{\boldsymbol\Phi}(X)=\begin{pmatrix}\Phi_1(\vecop X)&\cdots&\Phi_n(\vecop X)\end{pmatrix}
  \qquad\text{for every }X\in\R^{d\times n}.
\end{equation}
The input embedding, positional vectors, query, key, and value
projections, and readout can be chosen to depend only on $n,d,q$, $H$, $t$, $w$
and the \textcolor{black}{fixed mask and} positional encoding. For
fixed $m,L,q$, $H$, $t$, $w$, the attention output projections and the first
feed-forward matrices and biases depend affinely on the \textcolor{black}{source parameters} $A,\mathcolor{black}{B},b$
representing the family in \eqref{eq:mlpclass}, and the second feed-forward matrices and biases depend linearly
on $C,c$.
\end{theorem}
\begin{remark}[The condition $L_*q_*\geq m$]
\label[remark]{rem:effective-capacity}
The condition holds for sufficiently large $L$, with the other architecture
dimensions fixed. When $s_w\geq nd$ and $L\geq G$, it becomes
$(L-G+1)q\geq m$; increasing either $L$ or $q$ then suffices, so depth and
feed-forward width can be traded while preserving exact realization.
\end{remark}
\begin{remark}[Tokenwise output representation]
\label[remark]{rem:tokenwise-output}
The positional code identifies token $i$: the construction stores
$\Phi_i(\vecop X)$ in the last $d$ coordinates of token $i$, so the same
readout $R_d$ extracts the output at every position.
\end{remark}

\subsection{\texorpdfstring{Architectures $\mathcal A$ and parameter counts}{Architectures A and parameter counts}}\label{sec:architectures-A}
In \cref{sec:hornik,sec:rates,sec:lower} we use the architectures in which the construction of \cref{thm:compiler} applies ($L_*\geq1$), uses all feed-forward units ($q_*=q$), and has no heads or head coordinates beyond those it needs. For these architectures the total parameter count $P_{\mathfrak a}$ is proportional to $Lq$ (\cref{rem:parameter-counts}), so that rates in $Lq$ are rates in $P_{\mathfrak a}$. This leads us to the set $\mathcal A$ below.
\begin{definition}[The architectures $\mathcal A$]
\label[definition]{def:architectures}Fix $g\in\{1,\ldots,n\}$, the dimension of the positional encoding used in \cref{thm:compiler}
(\cref{def:code}). Let $\mathcal A$ be the set of architectures $\mathfrak a=(w,L,H,t,q)$ with
$t\leq d$, $H\leq H_*=n\lceil d/t\rceil$ (\cref{def:effective}), $L\geq G=\lceil H_*/H\rceil$ (that is,
$L_*\geq1$), and $w=2d+g+\min\{q,nd\}$ (so that $q_*=q$).
\end{definition}
For $\mathfrak a\in\mathcal A$, \cref{thm:compiler} realizes in $\cT_{\mathfrak a\mathcolor{black}{,\mathbf M}}(\sigma)$ every family
of hidden width $m\leq L_*q$.

\begin{remark}[Parameter counts]
\label[remark]{rem:parameter-counts}
Let $\mathfrak a\in\mathcal A$. Its total parameter count $P_{\mathfrak a}$ is given by
\eqref{eq:full-parameter-count} with $w=2d+g+\min\{q,nd\}$.
Since $L,q\geq1$, $2d+g+1\leq w\leq2d+n+nd$, and $Ht\leq n\lceil d/t\rceil t\leq2nd$, bounding the terms of \eqref{eq:full-parameter-count}
one by one gives\footnote{For the lower bound keep only $2Lqw\geq2(2d+g+1)Lq$. For the upper
bound, set $W\coloneqq2d+n+nd$. Keep the $Lq$ term and use the bounds $w(2d+n)\leq W(2d+n)Lq$,
$4LHtw\leq8ndW\,Lq$, $2Lqw\leq2W\,Lq$, and $Lw\leq W\,Lq$.}, for
$\overline{c}_{dn}\coloneqq2(2d+g+1)$ and $\overline{C}_{n,d}\coloneqq(2d+n+nd)(2d+n+8nd+3)+1$,
\begin{equation}\label{eq:budget-equivalence}
 \overline{c}_{dn}\,Lq\leq P_{\mathfrak a}\leq \overline{C}_{n,d}\,Lq.
\end{equation}

The construction in the proof of \cref{thm:compiler} is sparse. Its number of nonzero
entries is at most\footnote{Embedding, readout, positional vectors and the final bias contribute at most
$gn+3d$ entries. For $H=H_*$, each block contributes at most $nd+2gH_*$ query,
key and value entries, and $q(nd+d+g+2)$ feed-forward and attention-output
entries, plus at most $n^2d$ entries for the initial gathering when $q\geq nd$.
The same total bound holds when the heads are distributed over $G$ blocks.}
\begin{equation}\label{eq:nonzero-parameters}
 P_{\mathrm{nz}}(L,q)\coloneqq Lq\,(nd+d+g+2)+L\,(nd+2gH_*)+n^2d+gn+3d.
\end{equation}
Since $P_{\mathrm{nz}}(L,q)=O_{n,d}(Lq)$,
an approximation rate in $Lq$ has the same achievable exponent
when expressed in terms of either the total parameter count $P_{\mathfrak a}$ or $P_{\mathrm{nz}}(L,q)$.
\end{remark}

\section{Universal Approximation Theorems}
\label{sec:hornik}
We can now transfer Theorems~1--4 of
Hornik \cite{hornik1991capabilities} to our transformer architecture.
\textcolor{black}{Throughout this section, we take $\mathbf J=\mathbf M$ ($J_{i}=M_{i}$ for all $i$, in the notation of \cref{def:active-token-dependence}).
For each function space $\mathcal X$ in this section, we write $\mathcal X_{\mathbf M}$ for its subspace of mask-compatible functions and use the same convention for measure subscripts (see Appendix~\ref{app:function-spaces}).}\footnote{\textcolor{black}{For the spaces below, reduced norms on projected compact sets or under projected measures coincide with their ambient counterparts. See Appendix}~\textcolor{black}{\ref{app:function-spaces}}.}
By \cref{thm:compiler}, the approximants in each theorem below can be taken in
$\cT_{\mathfrak a\mathcolor{black}{,\mathbf M}}(\sigma)$ for every $\mathfrak a\in\mathcal A$ with $Lq$ large enough. In particular,
$H$ and $q$ may be fixed arbitrarily (hence also the model width $2d+g+\min\{q,nd\}$) and only the
depth $L$ grows, or $L=1$, $H=H_*$ and only $q$ grows; with a single head, a fixed $q$, and a
compact encoding, all block dimensions are independent of $n$.
The proofs of the following results are given in Appendix~\ref{app:proofs-hornik}.
\begin{theorem}[Compact-uniform universal approximation]
\label{thm:hornik2}
Suppose $\sigma$ is continuous and nonpolynomial. For every compact
$K\subset\R^{d\times n}$, the restrictions to $K$ of members of
$\cT^{\mathrm{PE}}_{n,d\mathcolor{black}{,\mathbf M}}(\sigma)$ are dense in
$C^0_{\mathcolor{black}{\mathbf M}}(K;\R^{d\times n})$ in the uniform norm. Equivalently, for every
$f\in C^0_{\mathcolor{black}{\mathbf M}}(K;\R^{d\times n})$ and $\varepsilon>0$, there exists $T\in\cT^{\mathrm{PE}}_{n,d\mathcolor{black}{,\mathbf M}}(\sigma)$ such that $\norm{f-T|_{K}}_{C^0_K}<\varepsilon$.
\end{theorem}

\begin{theorem}[Universal approximation in $L^p_\mu$]
\label{thm:hornik1}
Let $1\leq p<\infty$ and let $\mu$ be any finite Borel measure on
$\R^{d\times n}$. If $\sigma:\R\to\R$ is Borel measurable, bounded, and not almost everywhere
equal to a constant (with respect to Lebesgue measure), then
$\cT^{\mathrm{PE}}_{n,d\mathcolor{black}{,\mathbf M}}(\sigma)\cap L_\mu^p(\R^{d\times n};\R^{d\times n})$ is dense in
$L_{\mu\mathcolor{black}{,\mathbf M}}^p(\R^{d\times n};\R^{d\times n})$. Thus, for every $f\in L_{\mu\mathcolor{black}{,\mathbf M}}^p(\R^{d\times n};\R^{d\times n})$ and every
$\varepsilon>0$, there exists
$T\in\cT^{\mathrm{PE}}_{n,d\mathcolor{black}{,\mathbf M}}(\sigma)$ such that $\norm{f-T}_{L_\mu^p}<\varepsilon$.
\end{theorem}

\begin{theorem}[Compact-uniform $C^k$ universal approximation]
\label{thm:hornik3}
Let $k\in\N_0$ and suppose $\sigma\in C^k(\R;\R)$ is bounded and nonconstant.
Then:
\begin{enumerate}[(a)]
  \item $\cT^{\mathrm{PE}}_{n,d\mathcolor{black}{,\mathbf M}}(\sigma)$ is dense in
  $C^k_{\mathcolor{black}{\mathbf M}}(\R^{d\times n};\R^{d\times n})$ for the compact-open $C^k$ topology. Explicitly,
  for every $f\in C^k_{\mathcolor{black}{\mathbf M}}(\R^{d\times n};\R^{d\times n})$, compact $K$, and $\varepsilon>0$, there exists
  $T\in\cT^{\mathrm{PE}}_{n,d\mathcolor{black}{,\mathbf M}}(\sigma)$ such that $\norm{f-T}_{C^k_K}<\varepsilon$.
  \item If $1\leq p<\infty$ and $\mu$ is a finite Borel measure with compact
  support, then $\cT^{\mathrm{PE}}_{n,d\mathcolor{black}{,\mathbf M}}(\sigma)\cap C_\mu^{k,p}(\R^{d\times n};\R^{d\times n})$ is dense in
  $C_{\mu\mathcolor{black}{,\mathbf M}}^{k,p}(\R^{d\times n};\R^{d\times n})$ with respect to \eqref{eq:weighted}. Explicitly, for every
  $f\in C_{\mu\mathcolor{black}{,\mathbf M}}^{k,p}(\R^{d\times n};\R^{d\times n})$ and $\varepsilon>0$, there exists
  $T\in\cT^{\mathrm{PE}}_{n,d\mathcolor{black}{,\mathbf M}}(\sigma)\cap C_\mu^{k,p}(\R^{d\times n};\R^{d\times n})$
  such that $\norm{f-T}_{C_{\mu}^{k,p}}<\varepsilon$.
\end{enumerate}
\end{theorem}

\begin{theorem}[Universal approximation in weighted Sobolev norms]
\label{thm:hornik4}
Let $k\in\N_0$, $1\leq p<\infty$, and let $\mu$ be any finite Borel measure
on $\R^{d\times n}$. Suppose
$\sigma\in C^k(\R;\R)$ is nonconstant and
$\sigma^{(j)}\in L^\infty(\R;\R)$, $j=0,1,\ldots,k$.
Then $\cT^{\mathrm{PE}}_{n,d\mathcolor{black}{,\mathbf M}}(\sigma)\cap C_\mu^{k,p}(\R^{d\times n};\R^{d\times n})$
is dense in $C_{\mu\mathcolor{black}{,\mathbf M}}^{k,p}(\R^{d\times n};\R^{d\times n})$ with respect to the weighted derivative
seminorm \eqref{eq:weighted}. Explicitly, for every
  $f\in C_{\mu\mathcolor{black}{,\mathbf M}}^{k,p}(\R^{d\times n};\R^{d\times n})$ and $\varepsilon>0$, there exists
  $T\in\cT^{\mathrm{PE}}_{n,d\mathcolor{black}{,\mathbf M}}(\sigma)\cap C_\mu^{k,p}(\R^{d\times n};\R^{d\times n})$
  such that $\norm{f-T}_{C_{\mu}^{k,p}}<\varepsilon$.
\end{theorem}

\begin{remark}[Application to operator learning]
\label[remark]{rem:operator-learning}
Our UATs for transformers can be applied to encoder--transformer--decoder architectures
\cite{shih2025transformers} in operator learning thanks to
\cite{castro2023kolmogorov,cohen2026hilbertgalerkin,defeo2026operators,lanthaler2022deeponets,saini2026locallyconvex,ismailov2026tvs}.
For instance, \cref{thm:hornik2,thm:hornik3,thm:hornik4} verify
\cite[Assumptions~3.1 and~3.2]{defeo2026operators}.
Consequently, the operator UATs in
\cite{defeo2026operators} apply to
encoder--transformer--decoder architectures, yielding approximation of nonlinear operators
and their derivatives up to order $k$.
\end{remark}
\section{Approximation rates}
\label{sec:rates}
In this section, we transfer approximation rates. Throughout,
$\mathfrak a=(w,L,H,t,q)\in\mathcal A$ (\cref{def:architectures}).
\textcolor{black}{Throughout this section, take} $\mathcolor{black}{g=n}$ \textcolor{black}{in \cref{def:architectures}.} Let
$B_R\coloneqq\{X\in\R^{d\times n}:\norm X\leq R\}$ for fixed $R>0$. The constant $\overline{C}>0$ may depend on the fixed dimensions $n,d$, radius $R$, activation $\sigma$, and regularity and integrability indices $s,k,r,\alpha,p,\ell$, but not on $f$ and $\mathfrak a$; additional dependencies are indicated by subscripts.

\begin{VRevisionBlackBlock}
{
We recall the active token dependence framework, which includes locality and sparsity; see the \hyperref[par:local-dependence]{notation and norms for reduced components in Appendix~\ref{sec:spaces}}. We fix a pattern $\mathbf J$ of prescribed nonempty subsets $J_{i}\subseteq M_{i}$ (recall that $n_{\mathbf J}=\max_{i}|J_{i}|$).
The targets below satisfy \eqref{eq:token-dependence}.
In \cref{thm:barron-measure-rate} we take $\mathbf J=\mathbf M$ and use the stated Fourier assumption. The dimension-dependent exponents involve $d\,n_{\mathbf J}$, and full attention with all tokens active recovers the unrestricted results with exponents involving $dn$. The attention resources and parameter counts still concern all $n$ tokens.
We measure target regularity in the reduced $\mathbf J$-norm when it controls the corresponding ambient norm and the reverse bound can fail, and when the two norms are equivalent, we use the ambient norm (see Appendix~\ref{app:function-spaces}).\footnote{The $L^{p}$, $L^{\infty}$, and Sobolev rates measure target regularity in the reduced $\mathbf J$-norms.
These control the corresponding ambient norms by \cref{lem:reduced-sobolev-comparison} and \eqref{eq:reduced-fractional-comparison}.
For integer Sobolev orders and finite $p$, the reverse bound can fail.
The $C^{k}$ and spectral Barron rates use the ambient target norms by the equivalences in \eqref{eq:reduced-holder-comparison} and \eqref{eq:reduced-barron-comparison}, respectively.}
\par}
\end{VRevisionBlackBlock}

\paragraph{Quantitative transfer.}
By \eqref{eq:budget-equivalence}, the total parameter count $P_{\mathfrak a}$ of
$\mathfrak a\in\mathcal A$ is proportional to $Lq$, with constants depending
only on $n,d$. Hence every rate below, stated in $Lq$, has the same exponent
in $P_{\mathfrak a}$.

\subsection{\texorpdfstring{$L^p$, Sobolev, and $C^k$ rates}{Lp, Sobolev, and Ck rates}}

The \hyperref[par:sobolev-norms]{Sobolev} and
\hyperref[par:holder-norms]{H\"older} norms are defined in \cref{sec:spaces}. The proofs of the following results are given in Appendix~\ref{app:proofs-rates}.

\begin{theorem}[$L^p$ rate]\label{thm:relu-sobolev-rate}
Let $\ell\in\N_0$ and let $s$ be an integer with
$1\leq s\leq\ell+(d\,n_{\mathbf J}+1)/2$. Assume either
\begin{enumerate}[(i)]
\item $\sigma(u)=u_+^\ell$, $\ell\geq1$, and $2\leq p\mathrel{<}\infty$;
\item $p=2$ and $\sigma$ is continuous or piecewise continuous, with
$\lim_{u\to-\infty}\sigma(u)/u^\ell=0$ and
$\lim_{u\to+\infty}\sigma(u)/u^\ell=1$.
\end{enumerate}
There exists $\overline{C}>0$ such that, for every $f\in W_{\mathcolor{black}{\mathbf J}}^{s,p}(B_R;\R^{d\times n})$
and every $\mathfrak a\in\mathcal A$, there exists $T\in\cT_{\mathfrak a\mathcolor{black}{,\mathbf J}}(\sigma)$ satisfying
\[
 \norm{f-T}_{L^p}
 \mathcolor{black}{\leq \overline{C}\norm{f-T}_{L^p,\mathbf J}}
 \mathcolor{black}{\leq }\overline{C}^{\mathcolor{black}{2}}(Lq)^{-s/(d\,n_{\mathcolor{black}{\mathbf J}})}\norm{f}_{W^{s,p}\mathcolor{black}{,\mathbf J}}.
\]
\end{theorem}

\begin{theorem}[$L^\infty$ rate]\label{thm:relu-endpoint-uniform}
Let $\sigma(u)=u_+^\ell$, where $\ell\geq1$ is an integer, and put
$s=\ell+(d\,n_{\mathcolor{black}{\mathbf J}}+1)/2$. There exists $\overline{C}>0$ such that, for every
$f\in W_{\mathcolor{black}{\mathbf J}}^{s,2}(B_R;\R^{d\times n})$
and every $\mathfrak a\in\mathcal A$, there exists $T\in\cT_{\mathfrak a\mathcolor{black}{,\mathbf J}}(\sigma)$ satisfying
\[
 \norm{f-T}_{L^\infty}
 \leq \overline{C}(Lq)^{-s/(d\,n_{\mathcolor{black}{\mathbf J}})}\norm{f}_{W^{s,2}\mathcolor{black}{,\mathbf J}}
 =\overline{C}(Lq)^{-1\mathcolor{black}{/}2-(2\ell+1\mathcolor{black}{)/(}2d\,n_{\mathcolor{black}{\mathbf J}})}\norm{f}_{W^{s,2}\mathcolor{black}{,\mathbf J}}.
\]
\end{theorem}

\begin{theorem}[Sobolev rate]\label{thm:sobolev-rate}
Let $\sigma\in C^\infty(\R;\R)$ be nonpolynomial, let $s,k\in\N_0$ satisfy
$k<s$, and let $1<p<\infty$. There exists $\overline{C}>0$ such that, for every
$f\in W_{\mathcolor{black}{\mathbf J}}^{s,p}(B_R;\R^{d\times n})$
and every $\mathfrak a\in\mathcal A$, there exists $T\in\cT_{\mathfrak a\mathcolor{black}{,\mathbf J}}(\sigma)$ satisfying
\begin{equation*}
 \norm{f-T}_{W^{k,p}}
 \mathcolor{black}{\leq \overline{C}\norm{f-T}_{W^{k,p},\mathbf J}}
 \mathcolor{black}{\leq }\overline{C}^{\mathcolor{black}{2}}(Lq)^{-(s-k)/(d\,n_{\mathcolor{black}{\mathbf J}})}\norm{f}_{W^{s,p}\mathcolor{black}{,\mathbf J}}.
\end{equation*}
\end{theorem}

\begin{theorem}[$C^k$ rate]
\label{thm:holder-rate}
Let $\sigma\in C^\infty(\R;\R)$ be nonpolynomial, let $r\in\N_0$ and
$0<\alpha\leq1$, and let $k$ be an integer with $0\leq k\leq r$.
There exists $\overline{C}>0$ such that,
for every $f\in C_{\mathcolor{black}{\mathbf J}}^{r,\alpha}(\R^{d\times n};\R^{d\times n})$ and every $\mathfrak a\in\mathcal A$,
there exists $T\in\cT_{\mathfrak a\mathcolor{black}{,\mathbf J}}(\sigma)$ satisfying
\begin{equation*}
 \norm{f-T}_{C^k_{B_R}}
 \leq \overline{C}(Lq)^{-(r+\alpha-k)/(d\,n_{\mathcolor{black}{\mathbf J}})}\norm{f}_{C^{r,\alpha}}.
\end{equation*}
\end{theorem}

\subsection{Barron rates}

We also transfer Barron's rates. The proofs of the following results are given in Appendix~\ref{app:proofs-rates}.

\begin{theorem}[Barron $L_\mu^2$ rate]\label{thm:barron-measure-rate}
Let $\mu$ be a Borel probability measure on $B_R$, and let
$\sigma:\R\to\R$ be bounded and Borel measurable, with limits $0$ and $1$
at $-\infty$ and $+\infty$, respectively.
There is a constant $\overline{C}_{n,d,R}>0$ such that for every
$f\mathcolor{black}{\in C}_{\mathcolor{black}{\mathbf M}}^{\mathcolor{black}{0}}(B_R;\R^{d\times n})$ whose scalar entries $f_{a,i}$ satisfy
\begin{equation}\label{eq:barron-fourier-representation}
 f_{a,i}(x)-f_{a,i}(0)
 =\int_{\R^{d\times n}}(e^{\mathrm i\langle\omega,x\rangle_{\mathrm F}}-1)
       \,dF_{a,i}(\omega),
 \qquad
 \overline{C}_F:=\sum_{a=1}^{d}\sum_{i=1}^n
      \int\norm\omega\,d|F_{a,i}|(\omega)<\infty
\end{equation}
with complex measures $F_{a,i}$ and for every $\mathfrak a\in\mathcal A$,
there exists $T\in\cT_{\mathfrak a\mathcolor{black}{,\mathbf M}}(\sigma)$ with\footnote{The offsets $f_i(0)$ are included in the positional vectors and do not
enter the error bound.}
\[
 \norm{f-T}_{L_\mu^2}\leq \overline{C}_{n,d,R}\overline{C}_F(Lq)^{-1/2}.
\]
\end{theorem}
\begin{theorem}[Barron--Sobolev rate]\label{thm:barron-rate}
Let $k\in\N_0$ and $\sigma\in W_{\mathrm{loc}}^{k,\infty}(\R;\R)$.
Suppose that, for some $J\geq1$ and real coefficients $a_j,b_j,c_j$,
the function $\nu(u)=\sum_{j=1}^J a_j\sigma(b_ju+c_j)$ is not almost everywhere zero
and satisfies
$|\partial^\ell\nu(u)|\leq \overline{C}_0(1+|u|)^{-\zeta}$, $0\leq\ell\leq k$, a.e.~$u\in\R$,
for some $\overline{C}_0>0$ and $\zeta>1$, with derivatives understood weakly. There exists $\overline{C}_{\nu,\overline{C}_0,\zeta,J}>0$ such that, for every
$f\mathcolor{black}{\in\mathcal B}_{\mathcolor{black}{\mathbf J}}^{k+1}(B_R;\R^{d\times n})$ and every $\mathfrak a\in\mathcal A$,
there exists $T\in\cT_{\mathfrak a\mathcolor{black}{,\mathbf J}}(\sigma)$ satisfying
\begin{equation*}
  \norm{f-T}_{W^{k,2}}
  \mathcolor{black}{\leq \overline{C}\norm{f-T}_{W^{k,2},\mathbf J}}
  \mathcolor{black}{\leq }\overline{C}_{\nu,\overline{C}_0,\zeta,J}(Lq)^{-1/2}\norm{f}_{\mathcal B^{k+1}\mathcolor{black}{(B}_{\mathcolor{black}{R}})}.
\end{equation*}
\end{theorem}

\begin{theorem}[Sharper Barron--Sobolev rate]\label{thm:sharper-barron-rate}
Let $k,\sigma,\nu,\zeta,\overline{C}_0,J$ be as in \cref{thm:barron-rate},
and suppose that $\nu\in W^{k+1,\infty}_{\mathrm{loc}}(\R;\R)$ and
$|\partial^{k+1}\nu(u)|\leq \overline{C}_0(1+|u|)^{-\zeta}$ for a.e.\ $u\in\R$. Let $\varepsilon>0$ and put
$\mathcolor{black}{\theta}=\min\{\zeta-1,\varepsilon\}$. There exists
$\overline{C}_{\nu,\overline{C}_0,\zeta,J,\varepsilon}>0$ such that, for every
$f\mathcolor{black}{\in\mathcal B}_{\mathcolor{black}{\mathbf J}}^{k+1+\varepsilon}(B_R;\R^{d\times n})$ and every $\mathfrak a\in\mathcal A$,
there exists $T\in\cT_{\mathfrak a\mathcolor{black}{,\mathbf J}}(\sigma)$ satisfying
\[
 \norm{f-T}_{W^{k,2}}
 \mathcolor{black}{\leq \overline{C}\norm{f-T}_{W^{k,2},\mathbf J}}
 \mathcolor{black}{\leq }\overline{C}_{\nu,\overline{C}_0,\zeta,J,\varepsilon}\,
 (Lq)^{-1\mathcolor{black}{/}2-\mathcolor{black}{\theta/[}(2+\mathcolor{black}{\theta})(d\,n_{\mathcolor{black}{\mathbf J}}+1)]}
 \norm{f}_{\mathcal B^{k+1+\varepsilon}\mathcolor{black}{(B}_{\mathcolor{black}{R}})}.
\]
\end{theorem}

For cosine activation, higher spectral regularity gives a further family
of transferred rates.

\begin{theorem}[Sobolev rate with cosine activation]\label{thm:cosine-rate}
Let $\sigma(u)=\cos u$, let $k\in\N_0$, and let $s\geq k$.
There exists $\overline{C}>0$ such that, for every
$f\mathcolor{black}{\in\mathcal B}_{\mathcolor{black}{\mathbf J}}^{s}(B_R;\R^{d\times n})$ and every $\mathfrak a\in\mathcal A$,
there exists $T\in\cT_{\mathfrak a\mathcolor{black}{,\mathbf J}}(\sigma)$ satisfying
\[
 \norm{f-T}_{W^{k,2}}
 \mathcolor{black}{\leq \overline{C}\norm{f-T}_{W^{k,2},\mathbf J}}
 \mathcolor{black}{\leq }\overline{C}^{\mathcolor{black}{2}}(Lq)^{-1\mathcolor{black}{/}2-(s-k\mathcolor{black}{)/(}d\,n_{\mathcolor{black}{\mathbf J}})}
       \norm{f}_{\mathcal B^{s}\mathcolor{black}{(B}_{\mathcolor{black}{R}})}.
\]
\end{theorem}

\paragraph{Further quantitative transfers.}
The preceding results are representative applications of the exact transfer
principle. 
More generally, a shallow-network upper rate transfers to the
sequence-to-sequence class whenever the \textcolor{black}{source estimate is}
\textcolor{black}{compatible with the reduction and positional isolation arguments in}
\textcolor{black}{Appendix}~\textcolor{black}{\ref{app:proofs-rates} or, for unmasked attention and unrestricted}
\textcolor{black}{targets, with the translation argument in}
\textcolor{black}{Appendix}~\textcolor{black}{\ref{app:unmasked-rate-transfer}.} Further examples include the improved approximation rates on
variation spaces of Siegel and Xu \cite{siegel2024sharp}, and their
higher-order spectral Barron estimates for ReLU powers
\cite[Theorems~3--4]{siegel2022highorder}.

\section{Optimal Rates under Continuous Selection}
\label{sec:lower}

The transferred upper rates in \cref{sec:rates} assert the existence of
an approximant for each target. To establish optimality, we require an additional property: the approximating
parameters must be chosen continuously as the target varies in $L^p$.
\textcolor{black}{We transfer classical affine parameter selectors for $L^p$ approximation and combine
the resulting upper bound with the classical, architecture-free continuous-information lower bound
(Pinkus~\cite{pinkus1999approximation}; see also Mhaskar~\cite{mhaskar1996optimal})
to obtain matching rates governed by the active dimension $d\,n_{\mathbf J}$.}
The targets and reconstructions take values in $\R^{d\times n}$.
Throughout this section,
$B_R=\{X\in\R^{d\times n}:\norm X\leq R\}$ is the closed ball of fixed radius
$R>0$;
$s\geq1$ is an integer and $1\leq p<\infty$.
\textcolor{black}{We fix the token-dependence pattern} $\mathcolor{black}{\mathbf J}$ \textcolor{black}{of \eqref{eq:token-dependence} with} $\mathcolor{black}{J}_{\mathcolor{black}{i}}\mathcolor{black}{\subseteq M}_{\mathcolor{black}{i}}$ \textcolor{black}{(recall that} $\mathcolor{black}{n}_{\mathcolor{black}{\mathbf J}}\mathcolor{black}{=\max}_{\mathcolor{black}{i}}\mathcolor{black}{|J}_{\mathcolor{black}{i}}\mathcolor{black}{|}$).
Positive constants $c,\overline{C}$ and budget thresholds may depend on
$n,d,s,p,R,\sigma$, but never on $P$. In this section, we express rates in the total parameter budget $P$;
for $\mathfrak a\in\mathcal A$, $P_{\mathfrak a}\leq \overline{C}_{n,d}Lq$ uniformly in $\mathfrak a$ at fixed input
dimensions, by \eqref{eq:budget-equivalence}.

Recall from \cref{sec:architecture} the total parameter count $P_{\mathfrak a}$ of an
architecture $\mathfrak a$ and its realization map $\vartheta\mapsto T_{\mathfrak a}(\vartheta)$.
For a total parameter budget $P\in\N$, set
\begin{equation}\label{eq:continuous-error}
 \mathcal E_{P,\mathrm{cont}\mathcolor{black}{,\mathbf J}}^{s,p}(\sigma)=
 \inf_{\mathfrak a:\,P_{\mathfrak a}\leq P}\;
 \inf_{\substack{\mathsf S:\mathcolor{black}{B}_{\mathcolor{black}{R}}^{s,p\mathcolor{black}{,\mathbf J}}\to\R^{P_{\mathfrak a}}\\
                         \mathsf S\ \mathrm{continuous\ in}\ L^p}}
 \sup_{f\in \mathcolor{black}{B}_{\mathcolor{black}{R}}^{s,p\mathcolor{black}{,\mathbf J}}}
 \norm{f-T_{\mathfrak a}(\mathsf S(f))}_{L^p},
\end{equation}
Here $\mathcolor{black}{B_{R}^{s,p,\mathbf J}=\{f\in W^{s,p}_{\mathbf J}(B_R;\R^{d\times n}):\norm f_{W^{s,p},\mathbf J}\leq1\}}$. Thus, for a given \textcolor{black}{total parameter} budget $P$, one architecture $\mathfrak a$ with $P_{\mathfrak a}\leq P$ is used for all targets, and its weights and biases are chosen by a map $\mathsf S$ that depends continuously on the target; the outer infimum optimizes over the architecture and the inner one over the selector. The two function spaces play different roles: \textcolor{black}{the local} $W^{s,p}$ \textcolor{black}{norm} determines the class of targets, whereas $L^p$ measures the error and gives the topology on $\mathcolor{black}{B}_{\mathcolor{black}{R}}^{s,p\mathcolor{black}{,\mathbf J}}$ (the relative $L^p(B_R;\R^{d\times n})$ topology) in which $\mathsf S$ must be continuous, the parameter space $\R^{P_{\mathfrak a}}$ carrying the Euclidean topology.\footnote{Since \textcolor{black}{the relative} $\mathcolor{black}{L}^{\mathcolor{black}{p}}$ topology is coarser than the
$W^{s,p}$ \textcolor{black}{topology}, \textcolor{black}{requiring} $\mathcolor{black}{\mathsf S}$ \textcolor{black}{to be continuous in} $\mathcolor{black}{L}^{\mathcolor{black}{p}}$ is \textcolor{black}{stronger}
\textcolor{black}{than requiring} it \textcolor{black}{to be continuous} in $\mathcolor{black}{W}^{\mathcolor{black}{s,p}}$. This is the setting of
\cite[Section 6]{pinkus1999approximation} and \cite{devore1989optimal}.}

For $\mathcolor{black}{1<p<\infty}$, the main result combines the upper and lower bounds stated in
Appendices~\ref{sec:selection-upper} and~\ref{sec:continuous-lower}. The proof is given in Appendix~\ref{app:proofs-lower}.

\begin{theorem}[Optimal function-value rate under continuous selection]
\label{thm:optimal-sobolev}
Let $\sigma\in C^\infty(\R;\R)$ be nonpolynomial, let $s\geq1$ be an integer,
and let $1\mathcolor{black}{<}p<\infty$\textcolor{black}{. Assume} $\mathcolor{black}{d}\,\mathcolor{black}{n}_{\mathcolor{black}{j}}\mathcolor{black}{\geq2}$ \textcolor{black}{for every} $\mathcolor{black}{j}$.
There exist $c,\overline{C}>0$ and $P_0\in\N$ such that
\[
 cP^{-s/(d\,n_{\mathcolor{black}{\mathbf J}})}\leq\mathcal E_{P,\mathrm{cont}\mathcolor{black}{,\mathbf J}}^{s,p}(\sigma)\leq \overline{C}P^{-s/(d\,n_{\mathcolor{black}{\mathbf J}})},\qquad P\geq P_0,
\]
and the lower bound holds for every $P\geq1$. The upper bound is attained, with an affine $L^p$-continuous selector, by every $\mathfrak a\in\mathcal A$ with $\mathcolor{black}{g=n}$ and $P_{\mathfrak a}\leq P\leq 2\overline{C}_{n,d}Lq$ (\cref{prop:continuous-upper}). \textcolor{black}{For each target in} $\mathcolor{black}{B}_{\mathcolor{black}{R}}^{\mathcolor{black}{s,p,\mathbf J}}$\textcolor{black}{, the selected transformer belongs to} $\mathcolor{black}{\cT}_{\mathcolor{black}{\mathfrak a,\mathbf J}}\mathcolor{black}{(\sigma)}$. The lower bound holds for every method with continuously selected real parameters within the total parameter budget $P$ (\cref{prop:continuous-lower}).
\end{theorem}
In particular, a single block of growing feed-forward width ($H=H_*$) and blocks of fixed feed-forward width and growing depth (any $H\leq H_*$) attain the optimal exponent among all methods with continuous parameter selection within the total parameter budget $P$, including transformer variants beyond \cref{def:class-pe}.

\begin{VRevisionBlackBlock}
{
\begin{remark}
For the architectures and total parameter budgets $P$ in \cref{thm:optimal-sobolev}, the same selector also satisfies $\sup_{f\in B_{R}^{s,p,\mathbf J}}\norm{f-T_{\mathfrak a}(\mathsf S(f))}_{L^p,\mathbf J}\leq \overline{C}P^{-s/(d\,n_{\mathbf J})}$ for $P\geq P_{0}$.
The lower bound also applies to arbitrary ambient reconstructions.
\end{remark}
\par}

We conjecture that the optimality result of \cref{thm:optimal-sobolev} extends to the Sobolev and $C^{k}$ rates in \cref{thm:sobolev-rate,thm:holder-rate}. Proving it requires substantial additional work on continuous parameter selection and matching lower bounds. We leave the proof for future investigation.
\end{VRevisionBlackBlock}

\appendix
\crefalias{section}{appendix}

\section{Notations}
\label{sec:spaces}

\paragraph{Dimensions and basic conventions.}
Fix \textcolor{black}{$n,d\in\N$}. We represent vectors as columns by default. We write
$\N_0\coloneqq\{0,1,2,\ldots\}$ and use the zero-order conventions
$\mathrm D^0f\coloneqq f$ and $\sigma^{(0)}\coloneqq\sigma$. For $\sigma:\R\to\R$, $\sigma^\bullet$ denotes its entrywise application to vectors or matrices of any shape. The superscript $\top$ denotes transpose, and $\mathbf1_n\in\R^n$ is the column vector of $n$ ones.
\textcolor{black}{For matrices $A_1,\ldots,A_k$ with the same number of columns (including column vectors), $\operatorname{col}(A_1,\ldots,A_k)$ denotes the matrix formed by placing them one below the other in that order.}
Unless another norm is displayed,
vectors carry the Euclidean norm and matrices the Frobenius norm.
We write $I_a$ for the $a\times a$ identity matrix,
$0_{a\times b}$ for the $a\times b$ zero matrix, and
$0_a\coloneqq0_{a\times1}$ for the zero column vector.
\textcolor{black}{We usually denote by $\overline{C}>0$ a constant that may change from one occurrence to the next.}

\paragraph{Kronecker products.}
For matrices, $\otimes$ denotes the Kronecker product, the matrix
representation of the tensor product of linear maps. If
$M=(M_{ij})\in\R^{a_1\times a_2}$ and $K\in\R^{b_1\times b_2}$, then
$M\otimes K\coloneqq(M_{ij}K)_{1\leq i\leq a_1,\,1\leq j\leq a_2}
\in\R^{a_1b_1\times a_2b_2}$: each scalar entry $M_{ij}$ is replaced by the
block $M_{ij}K$. For matrices of compatible dimensions, the multiplication
rule is
\[
  (M_1\otimes K_1)(M_2\otimes K_2)=(M_1M_2)\otimes(K_1K_2).
\]

\paragraph{Shallow Networks.}
We recall the standard definition of a shallow network.

\begin{definition}[Shallow networks]
\label[definition]{def:shallow}
For integers $D,d\geq1$, $\cN_{D,d}(\sigma)$
denotes the set of maps $z\mapsto C\sigma^\bullet(\mathsf U z+b)+c$
from $\R^{D}$ to $\R^d$ with
$\mathsf U\in\R^{m\times D}$, $b\in\R^m$,
$C\in\R^{d\times m}$, and $c\in\R^d$ for some hidden width $m\geq1$.
\end{definition}

\subsection{Token Spaces and \textcolor{black}{Masks}}
\label{app:tokens-masks}

\paragraph{Token spaces and vectorization.}
We represent each token by a vector in $\R^{d}$.
These vectors may come from a vocabulary embedding for discrete tokens~\cite{bishop2024deep}.
Placing the vectors $x_{1},\ldots,x_{n}$ in sequence order as columns gives an input
matrix $X\in\R^{d\times n}$.
The matrix representation and its column-major vectorization are
\[
 X=\begin{pmatrix}x_1&\cdots&x_n\end{pmatrix}\in\R^{d\times n},
 \qquad
 \vecop(X)\coloneqq\begin{pmatrix}x_1\\\vdots\\x_n\end{pmatrix}\in\R^{nd}.
\]
The map $\vecop:\R^{d\times n}\to\R^{nd}$ is a linear isometric isomorphism
between the Frobenius norm and the Euclidean norm. Therefore, when convenient,
we identify $\R^{d\times n}$ with $\R^{nd}$ through $\vecop$.

\paragraph{Masks.}
Our transformer architecture (\cref{def:class-pe}) uses masked attention.

\begin{VRevisionBlackBlock}
\begin{definition}[Masks]\label[definition]{def:masks}\label[definition]{par:masks}
A mask is a fixed family $\mathbf M=(M_{i})_{i=1}^{n}$ of nonempty subsets of $\{1,\ldots,n\}$. Standard examples are:
\begin{itemize}[beginpenalty=10000,midpenalty=10000]
\item \emph{Unmasked case:} $M_{i}=\{1,\ldots,n\}$ for all $i\leq n$.
\item \emph{Causal case:} $M_{i}=\{1,\ldots,i\}$ for all $i\leq n$.
\item \emph{Local case:} $M_{i}=\{j\in\{1,\ldots,n\}:|j-i|\leq w\}$ for all $i\leq n$, with a fixed window radius $w\in\N_{0}$.
\item \emph{Sparse case:} the prescribed sets $M_{i}\subseteq\{1,\ldots,n\}$ satisfy $1\leq|M_{i}|\leq m$ for all $i\leq n$, with $m\ll n$.
\end{itemize}
\end{definition}

\par

\paragraph{Active token dependence for targets.}
We consider target functions $f$ for which each output component $f_{i}$
depends only on the input tokens indexed by a prescribed set $J_{i}$.
We call this property \emph{active token dependence}
(see \cite[Appendix~B.1]{edelman2022inductive} and
\cite[Section~3.1]{wang2024expressive} for related definitions).

\begin{definition}[Active token dependence]\label[definition]{def:active-token-dependence}\label[definition]{par:local-dependence}
We say that a family $\mathbf J=(J_{1},\ldots,J_{n})$ of nonempty subsets $J_{i}\subseteq\{1,\ldots,n\}$ is \textit{compatible with the mask} (see also \cref{rem:mask-compatibility}) if $$J_{i}\subseteq M_{i},\quad \forall i\leq n.$$
Define the cardinality $n_{i}$ of $J_{i}$ and the maximum active token count $n_{\mathbf J}$ by
{\[
 n_{i}=|J_{i}|,\qquad n_{\mathbf J}=\max_{1\leq i\leq n}n_{i}.
\]}
Then $\max_{1\leq i\leq n}d\,n_{i}=d\,n_{\mathbf J}$.
Let $P_{i}:\R^{nd}\to\R^{d\,n_{i}}$ select the token coordinates indexed by $J_{i}$ in increasing order, i.e., writing \textcolor{black}{$J_{i}=\{j_{i,1},\ldots,j_{i,n_{i}}\}$ with $j_{i,1}<\cdots<j_{i,n_{i}}$} and letting $e_{j}$ denote the $j$-th standard basis vector of $\R^{n}$, we have
{\[
 P_{i}=\begin{pmatrix}e_{\mathcolor{black}{j_{i,1}}}^{\top}\\\mathcolor{black}{\vdots}\\\mathcolor{black}{e}_{\mathcolor{black}{j_{i,n_{i}}}}^{\top}\end{pmatrix}\otimes I_{d}\in\R^{d\,n_{i}\times nd},\qquad P_{i}\vecop X=\begin{pmatrix}x_{\mathcolor{black}{j_{i,1}}}\\\mathcolor{black}{\vdots}\\\mathcolor{black}{x}_{\mathcolor{black}{j_{i,n_{i}}}}\end{pmatrix}\in\R^{d\,n_{i}}.
\]}
For a domain $\Omega\subseteq\R^{d\times n}$, put $\Omega_{i}=\{P_{i}\vecop X:X\in\Omega\}$.

A map $f:\Omega\to\R^{d\times n}$ has active token dependence $\mathbf J$ if there are $f_{i}^{\sharp}:\Omega_{i}\to\R^{d}$ such that
{\begin{equation}\label{eq:token-dependence}
 f_{i}(X)=f_{i}^{\sharp}(P_{i}\vecop(X))=f_{i}^{\sharp}\bigl(\mathcolor{black}{\operatorname{col}}(x_{\mathcolor{black}{j_{i,1}}},\ldots,x_{\mathcolor{black}{j_{i,n_{i}}}})\bigr),\qquad X\in\Omega,\quad i=1,\ldots,n.
\end{equation}}
We call the functions $f_{i}^{\sharp}$ the \emph{reduced components} of $f$.
We say that $f$ is \textit{compatible with the mask} if it has active token dependence $\mathbf M$.
\end{definition}

\par
 This framework allows us to include:
\begin{itemize}
\item \emph{Local targets:} each $J_{i}$ is contained in a neighbourhood of the output position $i$, such as a fixed-radius window, i.e.\ $J_{i}\subseteq\{j\in\{1,\ldots,n\}:|j-i|\leq w\}$ for all $i\leq n$, with a fixed radius $w\in\N_{0}$ satisfying $w<(n-1)/2$. In this case, $n_{\mathbf J}\leq 2w+1<n$.
\item \emph{Causal targets:} take $J_{i}=\{1,\ldots,i\}$ for every $i\leq n$, so each output component $f_{i}$ depends only on the current and preceding input tokens. Here $n_{\mathbf J}=n$.
\item \emph{Targets with sparse token dependence:} $n_{\mathbf J}\ll n$, with the selected tokens allowed to lie at arbitrary positions.
\item \emph{Unrestricted targets:} for unmasked attention, take $J_{i}=M_{i}=\{1,\ldots,n\}$ for all $i\leq n$. Then every target in the ambient function space is allowed. Here $n_{\mathbf J}=n$.
\end{itemize}

\par

\begin{remark}[Compatibility with the mask]\label[remark]{rem:mask-compatibility}
The mask $M_{i}$ specifies the positions available as keys and values to attention at position $i$, while $J_{i}$ specifies the input tokens on which the target component $f_{i}$ may depend.
The inclusion $J_{i}\subseteq M_{i}$ ensures that attention at position $i$ has direct access to every input token indexed by $J_{i}$.
For instance, for the causal attention mask $M_{i}=\{1,\ldots,i\}$, compatibility requires that $f_{i}$ depend only on present and past tokens: 
{\[
 f_{i}(X)=f_{i}^{\sharp}\bigl(\mathcolor{black}{\operatorname{col}}(x_{\mathcolor{black}{j_{i,1}}},\ldots,x_{\mathcolor{black}{j_{i,n_{i}}}})\bigr),\qquad J_{i}\subseteq\{1,\ldots,i\},\quad X\in\Omega,\quad i=1,\ldots,n.
\]}
\end{remark}
\end{VRevisionBlackBlock}

\subsection{\textcolor{black}{Function Spaces}}
\label{app:function-spaces}

\begin{VRevisionBlackBlock}
We will use the following notation.
\begin{notation}
Let $\mathbf J=(J_{1},\ldots,J_{n})$ be a mask-compatible family of nonempty
sets $J_{i}\subseteq\{1,\ldots,n\}$. For a function space $\mathcal X$ on $\Omega$,
we write $\mathcal X_{\mathbf J}$ for the subspace of $\mathcal X$ with active
token dependence prescribed by $\mathbf J$ (recall \cref{def:active-token-dependence}).
When $\mathbf J=\mathbf M$, we call the elements of $\mathcal X_{\mathbf M}$ mask-compatible.
We denote by $\norm{f}_{\mathcal X,\mathbf J}$ a norm or seminorm computed from the reduced components of $f$.
When such a reduced norm or seminorm is specified for $\mathcal X$, membership in $\mathcal X_{\mathbf J}$ also requires it to be finite (precise definitions case by case, below).
\end{notation}
\par

Compact-open norms and ambient norms under an input measure can be computed from the reduced components. Unweighted reduced Sobolev norms on $B_{R}$ control the corresponding ambient norms, as shown below.
\end{VRevisionBlackBlock}
\par

\paragraph{Function spaces and measures.}
Function spaces are defined on the token space, with derivatives and Lebesgue measure taken with respect to the matrix entries. A sequence target is a map $f:\R^{d\times n}\to\R^{d\times n}$; equivalently, it is a map
on $\R^{nd}$ via $f\circ\vecop^{-1}$.
Under this identification, we index the $nd$ scalar output components
$f_\ell$ column by column.
Auxiliary $\R^b$-valued functions use $b$ components.
\textcolor{black}{The same norm conventions apply to the reduced components $f_{i}^{\sharp}:\Omega_{i}\to\R^{d}$, using $d\,n_{i}$ input variables and $d$ output components. For $\Omega=B_{R}$, write $B_{R}^{d\,n_{i}}$ for the ball of radius $R>0$ in $\R^{d\,n_{i}}$, so that $\Omega_{i}=B_{R}^{d\,n_{i}}$.}
We display domains and codomains in function-space notation, but omit them from norm subscripts when unambiguous. For a Borel measure $\mu$ on a measurable domain $\Omega$, the space
$L_\mu^p(\Omega;\R^{d\times n})$ consists of measurable maps modulo equality
$\mu$-almost everywhere with finite norm
\[
 \norm{f}_{L_\mu^p}\coloneqq
 \begin{cases}
 \displaystyle\left(\sum_{\ell=1}^{nd}\int_\Omega|f_\ell(x)|^p\,d\mu(x)\right)^{1/p},
 &1\leq p<\infty,\\[0.4em]
 \displaystyle\max_{1\leq\ell\leq nd}\operatorname*{ess\,sup}_{x\in\Omega}|f_\ell(x)|,
 &p=\infty.
 \end{cases}
\]
The essential supremum is taken with respect to $\mu$.
These componentwise conventions agree with the Sobolev norms below at
order zero. \textcolor{black}{For ambient norms, when} $\mu$ is Lebesgue measure, we suppress its subscript
and write $L^p(\Omega;\R^{d\times n})$ and $\norm{f}_{L^p}$.

\begin{VRevisionBlackBlock}
We write $L_{\mu,\mathbf J}^{p}$ for the subspace of $L_{\mu}^{p}$ admitting measurable reduced components satisfying \eqref{eq:token-dependence} $\mu$-almost everywhere. Put $\mu_{i}=(P_{i}\circ\vecop)_{\#}\mu$. For $1\leq p<\infty$, pushforward integration gives\footnote{Here $(f_{i}^{\sharp})_{a}$ denotes the $a$th scalar output coordinate of the reduced map $f_{i}^{\sharp}:\Omega_{i}\to\R^{d}$. The measure $\mu_{i}$ is the pushforward of $\mu$ under the input projection $X\mapsto P_{i}\vecop X$.}
{\begin{equation}\label{eq:reduced-measure-norm}
\begin{aligned}
 \norm{f}_{L_{\mu}^{p}}
 &=\left(\sum_{i=1}^{n}\sum_{a=1}^{d}\int_{\Omega}
       |(f_{i}^{\sharp})_{a}(P_{i}\vecop X)|^{p}\,d\mu(X)\right)^{1/p}\\
 &=\left(\sum_{i=1}^{n}\sum_{a=1}^{d}\int_{\Omega_{i}}
       |(f_{i}^{\sharp})_{a}(z)|^{p}\,d\mu_{i}(z)\right)^{1/p}
 =\left(\sum_{i=1}^{n}\norm{f_{i}^{\sharp}}_{L_{\mu_{i}}^{p}}^{p}\right)^{1/p}.
\end{aligned}
\end{equation}}
For $p=\infty$, $\norm{f}_{L_{\mu}^{\infty}}=\max_{i}\norm{f_{i}^{\sharp}}_{L_{\mu_{i}}^{\infty}}$.

For reduced components on $B_{R}^{d\,n_{i}}$ satisfying \eqref{eq:token-dependence} Lebesgue-almost everywhere on $B_{R}$, define the unweighted reduced Lebesgue norm by
{\begin{equation}\label{eq:reduced-Lp-norm}
 \norm{f}_{L^p,\mathbf J}:=\left(\sum_{i=1}^{n}\norm{f_{i}^{\sharp}}_{L^{p}(B_{R}^{d\,n_{i}};\R^{d})}^{p}\right)^{1/p},\qquad 1\leq p<\infty,
\end{equation}}
with the maximum for $p=\infty$.
We denote by $L^{p}_{\mathbf J}(B_{R};\R^{d\times n})$ the space of maps with prescribed token dependence $\mathbf J$ and $\norm{f}_{L^p,\mathbf J}<\infty$.
We retain the measure subscript in $L_{\mu,\mathbf J}^{p}$ even when $\mu=dX|_{B_{R}}$: membership requires prescribed token dependence and finite ambient $L^{p}$ norm, whereas $L_{\mathbf J}^{p}$ additionally requires finite unweighted reduced norm. These spaces can differ for finite $p$.
Note that for $p=2$, $d=1$, $\Omega=[0,1]^{n}$, and $J_{i}=\{1,\ldots,i\}$,
the corresponding $L^{2}$ norm is the order-zero case of the
Sobolev norm used in \cite[Section~4.2]{wang2022minimax}
(see also \eqref{eq:local-norm} for the Sobolev case in our paper).

The proof of \cref{thm:barron-measure-rate} uses \eqref{eq:reduced-measure-norm} to compute the ambient error.
For finite $p$, \eqref{eq:reduced-Lp-norm} gives the reduced error in
\cref{thm:relu-sobolev-rate} and in \cref{thm:sobolev-rate} when $k=0$.
\end{VRevisionBlackBlock}

\begin{VRevisionBlackBlock}
\begin{remark}[Ambient and reduced Lebesgue norms]\label[remark]{rem:ambient-reduced-lebesgue}
Let $\mu=dX|_{B_{R}}$ be Lebesgue measure restricted to $B_{R}$,
and let $\mu_{i}=(P_{i}\circ\vecop)_{\#}\mu$.
\begin{enumerate}[label=(\roman*)]
\item For each $i$ and $1\leq p<\infty$, the linear lift operator
$\mathcal L_{i}\colon L^{p}(B_{R}^{d\,n_{i}};\R^{d})\to L^{p}(B_{R};\R^{d})$, defined by
$(\mathcal L_{i} g)(X)=g(P_{i}\vecop X)$, is bounded and injective.

Indeed, put $m_{i}=nd-d\,n_{i}$ and $\omega_{m}=|B_{1}^{m}|$, with $\omega_{0}=1$.
For a measurable function $u:B_{R}^{d\,n_{i}}\to\R^{d}$ and $1\leq p<\infty$, Fubini's theorem gives
{\begin{equation}\label{eq:reduced-fubini}
 \int_{B_{R}}\norm{u(P_{i}\vecop X)}_{\ell^{p}}^{p}\,dX=\int_{B_{R}^{d\,n_{i}}}\norm{u(z)}_{\ell^{p}}^{p}w_{i}(z)\,dz,\quad w_{i}(z)=\omega_{m_{i}}(R^{2}-|z|^{2})^{m_{i}/2}.
\end{equation}}
Taking $u=\mathbf{1}_{A} e_{1}$ in \eqref{eq:reduced-fubini} for any Borel set
$A\subseteq B_{R}^{d\,n_{i}}$ gives $d\mu_{i}(z)=w_{i}(z)\,dz$. The same identity gives boundedness
and injectivity of $\mathcal L_{i}$ from the boundedness and almost-everywhere
positivity of $w_{i}$\footnote{Indeed, if $\mathcal L_{i} g=0$
almost everywhere, then \eqref{eq:reduced-fubini} gives
$\int_{B_{R}^{d\,n_{i}}}\norm{g(z)}_{\ell^{p}}^{p} w_{i}(z)\,dz=0$. Since $w_{i}>0$
almost everywhere, this implies $g=0$ almost everywhere.}, respectively.

\item The component norms in \eqref{eq:reduced-measure-norm} use the
projected measures $\mu_{i}$. The unweighted reduced norm
$\norm{f}_{L^p,\mathbf J}$ in \eqref{eq:reduced-Lp-norm} uses ordinary
Lebesgue measure on each reduced ball $B_{R}^{d\,n_{i}}$.
By (i), each density $w_{i}$ is bounded. Thus, for
$1\leq p<\infty$, using \eqref{eq:reduced-measure-norm}, we have
{\[
\norm{f}_{L^{p}}\equiv\norm{f}_{L_{\mu}^{p}}\leq \overline{C}\norm{f}_{L^p,\mathbf J}.
\]}
For $1\leq p<\infty$, if $d\,n_{i}<nd$ for some $i$, there is no uniform reverse
bound (see \cref{lem:reduced-sobolev-comparison}). For $p=\infty$, the density
of each $\mu_{i}$ is positive for Lebesgue-a.e.\ $z\in B_{R}^{d\,n_{i}}$, so the norms coincide.
If $J_{i}=\{1,\ldots,n\}$ for every $i$, the norms coincide for every $p$.
\end{enumerate}
\end{remark}
\end{VRevisionBlackBlock}
\par

\paragraph{Derivatives and compact-open norms.}

For $D$ input coordinates, we use $\partial^\alpha f$ for the coordinate derivative
indexed by the multi-index $\alpha=(\alpha_{1},\ldots,\alpha_{D})\in\N_{0}^{D}$, with total order
$|\alpha|=\sum_{a=1}^{D}\alpha_{a}$. We use $\mathrm D^j f$ for the $j$th Fr\'echet derivative.
For a compact $K\subset\R^{d\times n}$, let $C^0(K;\R^{d\times n})$ be the
space of continuous maps on $K$, with
\[
 \norm{f}_{C^0_K}\coloneqq
 \max_{1\leq\ell\leq nd}\sup_{X\in K}|f_\ell(X)|.
\]
This agrees with the following $C^k$ seminorm when $k=0$.
If $f\in C^k(\R^{d\times n};\R^{d\times n})$, define
\begin{equation}\label{eq:Ckcompact}
  \norm{f}_{C^k_K}
  \coloneqq\max_{1\leq\ell\leq nd}\max_{|\alpha|\leq k}
    \sup_{X\in K}\abs{\partial^\alpha f_\ell(X)}.
\end{equation}
This is understood as a compact-open seminorm on the space of globally defined
$C^k$ functions.

\begin{VRevisionBlackBlock}
We write $C^{0}_{\mathbf J}$ and $C^{k}_{\mathbf J}$ for the subspaces admitting continuous and $C^{k}$ reduced components, respectively, satisfying \eqref{eq:token-dependence} pointwise. Put $K_{i}=P_{i}\vecop K$ and define
{\begin{equation}\label{eq:reduced-compact-norm}
 \norm{f}_{C^k_K,\mathbf J}:=\max_{1\leq i\leq n}\norm{f_{i}^{\sharp}}_{C^{k}_{K_{i}}}=\norm{f}_{C^{k}_{K}}.
\end{equation}}
For $k=0$, we require $f_{i}^{\sharp}\in C(K_{i};\R^{d})$ and the factorization \eqref{eq:token-dependence} on $K$. For $k\geq1$, we require $f_{i}^{\sharp}\in C^{k}(\R^{d\,n_{i}};\R^{d})$ and the factorization \eqref{eq:token-dependence} on all of $\R^{d\times n}$. To get the second equality in \eqref{eq:reduced-compact-norm}, we note that active-coordinate derivatives are the corresponding reduced derivatives, and inactive-coordinate derivatives vanish.
\end{VRevisionBlackBlock}
\par

\paragraph{\texorpdfstring{H\"older norms.}{Holder norms.}}\label{par:holder-norms}
For $r\in\N_0$ and $0<\alpha\leq1$, let
$C^{r,\alpha}(\R^{d\times n};\R^{d\times n})$ consist of matrix-valued $C^r$ functions with finite norm
\[
 \norm{f}_{C^{r,\alpha}}
 :=\sum_{|\beta|\leq r}\norm{\partial^\beta f}_{L^\infty}
   +\sum_{|\beta|=r}\sup_{\substack{x,y\in\R^{d\times n}\\x\ne y}}
      \frac{\norm{\partial^\beta f(x)-\partial^\beta f(y)}}{{\norm{x-y}}^\alpha}.
\]

\begin{VRevisionBlackBlock}
For globally defined reduced components $f_{i}^{\sharp}:\R^{d\,n_{i}}\to\R^{d}$ satisfying \eqref{eq:token-dependence} on all of $\R^{d\times n}$, set
{\[
 \norm{f}_{C^{r,\alpha},\mathbf J}:=\max_{1\leq i\leq n}\norm{f_{i}^{\sharp}}_{C^{r,\alpha}(\R^{d\,n_{i}};\R^{d})}.
\]}
For every $\mathbf J$, these global norms satisfy
{\begin{equation}\label{eq:reduced-holder-comparison}
 \overline{C}^{-1}\norm{f}_{C^{r,\alpha},\mathbf J}\leq\norm{f}_{C^{r,\alpha}}\leq \overline{C}\norm{f}_{C^{r,\alpha},\mathbf J}.
\end{equation}}
For the upper bound, derivatives of $f_{i}$ in the active coordinates are the corresponding derivatives of $f_{i}^{\sharp}$ composed with $P_{i}\circ\vecop$, and derivatives involving inactive coordinates vanish.
The supremum bounds carry over under composition, and $\norm{P_{i}\vecop(X-Y)}\leq\norm{X-Y}$ gives the corresponding H\"older bounds.
For the reverse bound, $f_{i}^{\sharp}=f_{i}\circ\vecop^{-1}\circ P_{i}^{\top}$.
Since $\norm{P_{i}^{\top}(z-w)}=\norm{z-w}$ for any two reduced inputs $z,w\in\R^{d\,n_{i}}$, the reduced derivatives inherit the ambient supremum and H\"older bounds.
The finite sums over components and derivatives change only the constant.
We denote by $C_{\mathbf J}^{r,\alpha}$ the subspace of $C^{r,\alpha}$ consisting of maps with prescribed token dependence $\mathbf J$.
\end{VRevisionBlackBlock}
\par
The endpoint $\alpha=1$ means Lipschitz continuity of the order-$r$
derivatives. The support is
$\supp f:=\overline{\{x\in\R^{d\times n}:f(x)\ne0\}}$; $f$ is compactly
supported when this set is compact. For a compact $K\subset\R^{d\times n}$,
we use $\norm{g}_{C^k_K}:=\max_{1\leq\ell\leq nd}\max_{|\beta|\leq k}\sup_{x\in K}|\partial^\beta g_\ell(x)|$
for globally $C^k$ matrix-valued functions, consistently with
\eqref{eq:Ckcompact}.

\paragraph{Weighted Sobolev seminorms.}
For a finite Borel measure $\mu$ on $\R^{d\times n}$ and
$1\leq p<\infty$, put
\begin{equation}\label{eq:weighted}
\begin{aligned}
  \norm{f}_{C_{\mu}^{k,p}}
  &\coloneqq\left(
      \sum_{\ell=1}^{nd}\sum_{|\alpha|\leq k}
      \int_{\R^{d\times n}}
      \abs{\partial^\alpha f_\ell(X)}^p\,d\mu(X)
    \right)^{1/p},\\[0.5em]
  C_{\mu}^{k,p}(\R^{d\times n};\R^{d\times n})
  &\coloneqq\left\{f\in C^k(\R^{d\times n};\R^{d\times n}):
               \norm{f}_{C_{\mu}^{k,p}}<\infty\right\}.
\end{aligned}
\end{equation}
As in \cite{hornik1991capabilities}, this is a class of globally classically differentiable
functions, not the completion defining a weak Sobolev space. For a general
measure $\mu$, \eqref{eq:weighted} can be only a seminorm. A class $\mathcal G\subset C_\mu^{k,p}(\R^{d\times n};\R^{d\times n})$ is
\emph{dense} in this space with respect to \eqref{eq:weighted} if, for every
$f\in C_\mu^{k,p}(\R^{d\times n};\R^{d\times n})$ and every $\varepsilon>0$,
there exists $g\in\mathcal G$ such that
$\norm{f-g}_{C_\mu^{k,p}}<\varepsilon.$
For approximation in Sobolev spaces with Lebesgue measure,
we use $W^{k,p}(\Omega;\R^{d\times n})$, defined below.

\begin{VRevisionBlackBlock}
We denote by $C_{\mu,\mathbf J}^{k,p}$ the subspace of $C_{\mu}^{k,p}$ with globally $C^{k}$ reduced components satisfying \eqref{eq:token-dependence} pointwise. With the projected measures $\mu_{i}$ above, we have
{\begin{equation}\label{eq:reduced-weighted-norm}
 \norm{f}_{C_{\mu}^{k,p}}=\left(\sum_{i=1}^{n}\norm{f_{i}^{\sharp}}_{C_{\mu_{i}}^{k,p}}^{p}\right)^{1/p}.
\end{equation}}
The equality follows by applying pushforward integration to the active derivatives; inactive derivatives vanish. It holds for every finite Borel measure, including singular measures.
\end{VRevisionBlackBlock}
\par

\paragraph{Sobolev norms.}\label{par:sobolev-norms}
On an open domain $\Omega\subset\R^{d\times n}$, write $W^{s,p}(\Omega;\R^{d\times n})$ for the
weak Sobolev space, with $s\in\N_0$ and $1\leq p\leq\infty$. Its norm is
\[
 \norm{f}_{W^{s,p}}\coloneqq
 \begin{cases}
 \displaystyle\left(\sum_{\ell=1}^{nd}\sum_{|\alpha|\leq s}
       \int_\Omega|\partial^\alpha f_\ell(x)|^p\,dx\right)^{1/p},
       &1\leq p<\infty,\\[0.5em]
 \displaystyle\max_{1\leq\ell\leq nd}\max_{|\alpha|\leq s}
       \operatorname*{ess\,sup}_{x\in\Omega}|\partial^\alpha f_\ell(x)|,
       &p=\infty,
 \end{cases}
\]
where derivatives are weak and $dx$ is Lebesgue measure.
In one dimension, $\partial^\ell g$ denotes the weak derivative
of order $\ell$, with $\partial^0g=g$.
For the closed ball $B_R$, the notation $W^{s,p}(B_R;\R^{d\times n})$
means the Sobolev space on its interior.
For \textcolor{black}{Sobolev targets, \eqref{eq:token-dependence} is understood Lebesgue-almost everywhere.}

\begin{VRevisionBlackBlock}
For the reduced components in \eqref{eq:token-dependence} on $B_{R}$, set
{\begin{equation}\label{eq:local-norm}
 \norm{f}_{W^{s,p},\mathbf J}:=\left(\sum_{i=1}^{n}\norm{f_{i}^{\sharp}}_{W^{s,p}(B_{R}^{d\,n_{i}};\R^{d})}^{p}\right)^{1/p},\qquad 1\leq p<\infty,
\end{equation}}
with the maximum when $p=\infty$.
We denote by $W^{s,p}_{\mathbf J}(B_{R};\R^{d\times n})$ the space of maps with prescribed token dependence $\mathbf J$ and $\norm{f}_{W^{s,p},\mathbf J}<\infty$.
\end{VRevisionBlackBlock}
\par

\begin{VRevisionBlackBlock}
At $s=0$, the reduced Sobolev norm \eqref{eq:local-norm} reduces to \eqref{eq:reduced-Lp-norm}.
Note that for $p=2$, $d=1$, $\Omega=[0,1]^{n}$, and $J_{i}=\{1,\ldots,i\}$,
the corresponding norm is used in \cite[Section~4.2]{wang2022minimax}.

The comparison in \cref{rem:ambient-reduced-lebesgue}(ii) extends to derivatives.
Let $\mu=dX|_{B_{R}}$, let $1\leq p<\infty$, and suppose $f$ is globally $C^{s}$
with prescribed dependence $\mathbf J$. Then
{\[
 \norm{f}_{W^{s,p}(B_{R})}=\norm{f}_{C_{\mu}^{s,p}}\leq \overline{C}\norm{f}_{W^{s,p},\mathbf J}.
\]}
The following lemma proves the inequality for weak Sobolev targets as well.

\begin{lemma}[Sobolev comparison]\label[lemma]{lem:reduced-sobolev-comparison}
For $s\in\N_{0}$ and $1\leq p\leq\infty$, we have
{\begin{equation}\label{eq:reduced-sobolev-comparison}
 \norm{f}_{W^{s,p}(B_{R})}\leq \overline{C}\norm{f}_{W^{s,p},\mathbf J},\qquad
 \norm{f}_{W^{s,\infty}(B_{R})}=\norm{f}_{W^{s,\infty},\mathbf J}.
\end{equation}}
The constant $\overline{C}\geq1$ depends only on $n,d,R,p,\mathbf J$, and one may take $\overline{C}=1$ for $p=\infty$ or full dependence. For $p<\infty$, there is no uniform reverse bound if some $d\,n_{i}<nd$.
\end{lemma}
\begin{proof}
Applying \eqref{eq:reduced-fubini} to each reduced weak derivative\footnote{In active and inactive coordinates $(z,y)$, the chain rule gives $\partial_{z}^{\alpha} f_{i}(z,y)=(\partial^{\alpha} f_{i}^{\sharp})(z)$ for smooth functions, and derivatives involving an inactive coordinate vanish. For weak derivatives, extend a compactly supported test function by zero outside the ball, integrate it over the inactive coordinates $y$, and apply weak integration by parts in the active coordinates $z$. The integral of a test-function derivative in an inactive direction is zero.}
$u=\partial^{\alpha} f_{i}^{\sharp}$, $|\alpha|\leq s$, and using $w_{i}\leq\omega_{m_{i}}R^{m_{i}}$ gives the first inequality
in \eqref{eq:reduced-sobolev-comparison}, with $\overline{C}=\max\{1,\max_{i}\omega_{m_{i}}R^{m_{i}}\}^{1/p}$ for $p<\infty$. Positivity of $w_{i}$ in the interior gives equality of essential suprema. For full dependence $w_{i}=1$, so the norms coincide for every $p$.

If $m_{i}>0$, take a smooth nonzero bump function supported in $R-\varepsilon<|z|<R$, for convenience, normalize its reduced $W^{s,p}$ norm to one, and put it in one scalar output entry at position $i$. Every derivative has support in $S_{\varepsilon}=\{z\in\R^{d\,n_{i}}:R-\varepsilon<|z|<R\}$, giving
{\[
 \norm{f_{\varepsilon}}_{W^{s,p},\mathbf J}=1,\qquad \norm{f_{\varepsilon}}_{W^{s,p}(B_{R})}\leq\omega_{m_{i}}^{1/p}(2R\varepsilon)^{m_{i}/(2p)}\leq\overline{C}\varepsilon^{m_{i}/(2p)}\longrightarrow0.
\]}
This excludes a uniform reverse bound for $p<\infty$.
\end{proof}
\end{VRevisionBlackBlock}

\begin{VRevisionBlackBlock}
\paragraph{\textcolor{black}{Fractional Sobolev norms.}}

Following \cite[Eq.~(1.7)]{mao2026radon}, for $g\in L^1(\R^{D})$, $D>0$, we set
\[
 \widehat g(\omega)\coloneqq\int_{\R^{D}}g(z)e^{\mathrm i z\cdot\omega}\,dz.
\]
If $\widehat g\in L^{1}(\R^{D})$, then
\[
 g(z)=(2\pi)^{-D}\int_{\R^{D}}\widehat g(\omega)e^{-\mathrm i z\cdot\omega}\,d\omega
 \qquad\text{for a.e. }z.
\]
\end{VRevisionBlackBlock}
Here $\mathrm i$ denotes the imaginary unit. We apply the transform
entrywise to vector- and matrix-valued functions. We use its Plancherel
extension on $L^2$ and its distributional extension when needed.
\par

For noninteger $s>0$, the matrix-valued space $W^{s,2}(B_R;\R^{d\times n})$ is the restriction to $B_R$ of the whole-space Bessel potential space
$H^s(\R^{d\times n};\R^{d\times n})$, equipped with the equivalent restriction norm below
\[
 \norm{f}_{W^{s,2}}
 \coloneqq\inf_{g|_{B_R}=f}
 \left(\int_{\R^{d\times n}}(1+\norm{\omega})^{2s}
                  \sum_{\ell=1}^{nd}|\widehat g_\ell(\omega)|^2\,d\omega\right)^{1/2}.
\]
Here $g\in L^2(\R^{d\times n};\R^{d\times n})$, and $g|_{B_{R}}=f$ is understood Lebesgue-almost everywhere.
For integer $s$, this restriction norm is equivalent to the
integer-order Sobolev norm defined above.

\begin{VRevisionBlackBlock}
As in \eqref{eq:local-norm}, for noninteger $s>0$ we define the reduced fractional norm by
{\[
 \norm{f}_{W^{s,2},\mathbf J}\coloneqq\left(\sum_{i=1}^{n}\norm{f_{i}^{\sharp}}_{W^{s,2}(B_{R}^{d\,n_{i}};\R^{d})}^{2}\right)^{1/2}.
\]}
We denote by $W_{\mathbf J}^{s,2}(B_{R};\R^{d\times n})$ the space of maps with prescribed token dependence $\mathbf J$ and finite reduced fractional restriction norm. As in \cref{lem:reduced-sobolev-comparison}, for every $f$ in this space we have
{\begin{equation}\label{eq:reduced-fractional-comparison}
 \norm{f}_{W^{s,2}(B_{R})}\leq \overline{C}\norm{f}_{W^{s,2},\mathbf J}.
\end{equation}}
To prove this, extend each $f_{i}^{\sharp}$ to $\widetilde f_{i}^{\sharp}$ on $\R^{d\,n_{i}}$ and set $m_{i}=nd-d\,n_{i}$. For $m_{i}>0$, choose a fixed $\chi_{i}\in C_{c}^{\infty}(\R^{m_{i}})$, equal to one on $B_{R}^{m_{i}}$. Write $z=P_{i}\vecop X$ and let $y$ consist of the remaining token coordinates in increasing order. Then $G_{i}(z,y)=\widetilde f_{i}^{\sharp}(z)\chi_{i}(y)$ extends $f_{i}$ from $B_{R}$, and $\widehat G_{i}(\xi,\eta)=\widehat{\widetilde f_{i}^{\sharp}}(\xi)\widehat\chi_{i}(\eta)$. The weight satisfies $(1+|(\xi,\eta)|)^{s}\leq(1+|\xi|)^{s}(1+|\eta|)^{s}$.
With $C_{i}=\norm{\chi_{i}}_{W^{s,2}(\R^{m_{i}})}$ for $m_{i}>0$ and the infima taken over all Sobolev extensions $\widetilde f_{i}^{\sharp}$ of $f_{i}^{\sharp}$, we have
{\[
 \norm{f_{i}}_{W^{s,2}(B_{R})}\leq\inf_{\widetilde f_{i}^{\sharp}}\norm{G_{i}}_{W^{s,2}(\R^{nd})}\leq C_{i}\inf_{\widetilde f_{i}^{\sharp}}\norm{\widetilde f_{i}^{\sharp}}_{W^{s,2}(\R^{d\,n_{i}})}=C_{i}\norm{f_{i}^{\sharp}}_{W^{s,2}(B_{R}^{d\,n_{i}})}.
\]}
When $m_{i}=0$, the estimate above holds with $G_{i}=\widetilde f_{i}^{\sharp}$ and $C_{i}=1$.
Then \eqref{eq:reduced-fractional-comparison} follows. For full dependence, the reduced and ambient restriction norms coincide.
\end{VRevisionBlackBlock}

\par

\begin{remark}[Sobolev and H\"older extensions]\label[remark]{rem:sobolev-extension}
For integer $s\geq0$ and $1\leq p\leq\infty$, the extension theorem
\cite[Chapter~VI, Theorem~5, p.~181]{stein1970singular} provides a linear
operator $E$ extending functions from $B_R$ to $\R^{nd}$, with
\[
 \norm{Ef}_{W^{s,p}(\R^{nd})}\leq \overline{C}\norm{f}_{W^{s,p}(B_R)}.
\]
The same operator is bounded for $s=0$, hence in $L^p$; this simultaneous
boundedness is used for continuous parameter selection.
H\"older extensions with controlled $C^{r,\alpha}$ norms follow from
\cite[Chapter~VI, Theorem~4, p.~177]{stein1970singular}\footnote{Stein's
notation $\operatorname{Lip}_\gamma$ (see
\cite[Chapter~VI, p.~176]{stein1970singular}), with $\gamma=r+\alpha$,
$r\in\N_0$ and $0<\alpha\leq1$, denotes H\"older regularity of order
$r+\alpha$: derivatives through order $r$ are bounded and those of
order $r$ are $\alpha$-H\"older continuous. On a closed set, the
definition is formulated in terms of derivative data satisfying the
corresponding Taylor remainder bounds.}.
For the noninteger $W^{s,2}$ restriction norm, the defining infimum
provides extensions with whole-space norm arbitrarily close to the norm
on $B_R$.
Multiplication by a fixed $\theta\in C_c^\infty(\R^{nd})$ equal to $1$
near $B_R$ gives a compactly supported extension with controlled norm:
for integer Sobolev and H\"older norms this follows from the product rule;
for fractional $W^{s,2}$ it follows from the Fourier product formula and
weighted convolution estimates. These constructions apply componentwise
to vector- and matrix-valued maps.
\end{remark}

\paragraph{Spectral Barron norms.}
For $s\geq0$ and $\Omega\subset\R^{d\times n}$ (e.g.\ $B_R$ or $\R^{d\times n}$), define the
spectral extension norm
\begin{equation*}
  \norm{f}_{\mathcal B^{s}}
  \coloneqq\inf_{g|_\Omega=f}
      \sum_{\ell=1}^{nd}\int_{\R^{d\times n}}
        (1+\norm{\omega})^{s}
        \abs{\widehat g_\ell(\omega)}\,d\omega.
\end{equation*}
The infimum runs over extensions whose function-valued distributional
Fourier transforms satisfy the displayed weighted integrability
and whose components are given by
\[
 g_\ell(x)=(2\pi)^{-nd}\int_{\R^{d\times n}}\widehat g_\ell(\omega)e^{-\mathrm i\langle x,\omega\rangle_{\mathrm F}}\,d\omega.
\]
\textcolor{black}{We denote by} $\mathcolor{black}{\mathcal B^{s}(\Omega;\R^{d\times n})}$ \textcolor{black}{the space of maps with finite spectral extension norm.}

\begin{VRevisionBlackBlock}
For the reduced components in \eqref{eq:token-dependence} on $B_{R}$, set
{\[
 \norm{f}_{\mathcal B^s,\mathbf J}:=\sum_{i=1}^{n}\norm{f_{i}^{\sharp}}_{\mathcal B^{s}(B_{R}^{d\,n_{i}};\R^{d})}.
\]}

On $B_{R}$, these extension norms satisfy
{\begin{equation}\label{eq:reduced-barron-comparison}
 \overline{C}^{-1}\norm{f}_{\mathcal B^s,\mathbf J}\leq\norm{f}_{\mathcal B^{s}(B_{R})}\leq \overline{C}\norm{f}_{\mathcal B^s,\mathbf J}.
\end{equation}}
For the upper bound, we proceed similarly to the proof of \eqref{eq:reduced-fractional-comparison}. For the reverse bound,
let $g:\R^{d\times n}\to\R^{d\times n}$ be an admissible ambient spectral extension of $f$, with output components $g_{i}$.
Define the reduced extension by $h_{i}(z)=g_{i}\bigl(\vecop^{-1}(P_{i}^{\top} z)\bigr)$ (recall the coordinate projection $P_{i}$ from Definition~\ref{def:active-token-dependence}). For $z\in B_{R}^{d\,n_{i}}$, we have $h_{i}(z)=f_{i}^{\sharp}(z)$. Set $m_{i}=nd-d\,n_{i}$. If $m_{i}=0$, then $h_{i}=g_{i}\circ\vecop^{-1}$ has the same  norm as $g_{i}$. For $m_{i}>0$, let $Q_{i}:\R^{nd}\to\R^{m_{i}}$ select the token coordinates outside $J_{i}$ in increasing order. In the coordinates $z=P_{i}\vecop X$ and $y=Q_{i}\vecop X$, set $\widetilde g_{i}(z,y)=g_{i}\bigl(\vecop^{-1}(P_{i}^{\top} z+Q_{i}^{\top} y)\bigr)$, so that $h_{i}(z)=\widetilde g_{i}(z,0)$. Then $\widehat h_{i}(\xi)=(2\pi)^{-m_{i}}\int_{\R^{m_{i}}}\widehat{\widetilde g_{i}}(\xi,\eta)\,d\eta$ for a.e.~$\xi$.
Since $|\xi|\leq|(\xi,\eta)|$, we have
{\[
 \begin{aligned}
 \norm{f_{i}^{\sharp}}_{\mathcal B^{s}(B_{R}^{d\,n_{i}})}
 &\leq\int_{\R^{d\,n_{i}}}(1+|\xi|)^{s}\sum_{a=1}^{d}\abs{(\widehat h_{i}(\xi))_{a}}\,d\xi\\
 &\leq(2\pi)^{-m_{i}}\int_{\R^{nd}}(1+|(\xi,\eta)|)^{s}\sum_{a=1}^{d}\abs{(\widehat{\widetilde g_{i}}(\xi,\eta))_{a}}\,d\xi\,d\eta
 =(2\pi)^{-m_{i}}\norm{g_{i}}_{\mathcal B^{s}(\R^{d\times n})}.
 \end{aligned}
\]}
This implies the reverse bound. For full dependence, the norms coincide.
We denote by $\mathcal B_{\mathbf J}^{s}(B_{R})$ the subspace of $\mathcal B^{s}(B_{R})$ consisting of maps with prescribed token dependence $\mathbf J$.
\end{VRevisionBlackBlock}
\par
\par

\begin{remark}[Spectral Barron extensions and cutoffs]\label[remark]{rem:barron-extension}
The restriction norm above is defined by minimizing over whole-space
extensions. Thus, for every $\varepsilon>0$, a map $f$ with finite
$\mathcal B^s(B_R)$ norm admits an extension $h$ satisfying
\[
 \norm{h}_{\mathcal B^s(\R^{nd})}\leq\norm{f}_{\mathcal B^s(B_R)}+\varepsilon.
\]
Let $\theta\in C_c^\infty(\R^{nd})$ equal $1$ near $B_R$.
Then $\theta h$ still extends $f$ and has compact support. The identities
$\widehat{\theta h}=(2\pi)^{-nd}\widehat\theta*\widehat h,
 (1+|u+v|)^s\leq(1+|u|)^s(1+|v|)^s$
and the triangle inequality for convolution give
\[
 \norm{\theta h}_{\mathcal B^s(\R^{nd})}\leq \overline{C}_{\theta,s}\norm{h}_{\mathcal B^s(\R^{nd})},\qquad
 \overline{C}_{\theta,s}:=(2\pi)^{-nd}\int_{\R^{nd}}(1+|u|)^s|\widehat\theta(u)|\,du<\infty.
\]
The constant is finite because $\widehat\theta$ decays faster than every
power. Translation multiplies the Fourier transform by a phase of modulus
one, so it preserves this norm; finite sums of translated cutoff extensions
are therefore bounded by the sum of their norms. This justifies the
spectral norm control in the translated-domain construction.
\end{remark}

\section{Proofs}
\label{app:proofs}

\subsection{Proofs for Section~\ref{sec:compiler}: Exact realization}
\label{app:proofs-compiler}
In this subsection, $\delta_{hj}$ denotes the Kronecker delta, $h,j\in\{1,\ldots,n\}$.

\subsubsection{Positional encodings and softmax mixing}
\label{app:positional-codes}
The construction requires linear functions of the positional encoding
that yield a constant (for the queries), the token label (for
the \textcolor{black}{translation argument in Appendix}~\textcolor{black}{\ref{app:unmasked-rate-transfer}}), and scores (for the keys) whose softmax weights
form an invertible matrix \textcolor{black}{before masking. The masked weights factor through that same matrix and the encoded visible input}. \Cref{def:code} states these requirements as
(C1)--(C3). The model width of the realization is
$2d+g+\min\{q,nd\}$ for $\mathfrak a\in\mathcal A$ and $w$ in general,
where $g$ is the dimension of the encoding.

\begin{definition}[Positional encoding and mixing matrix]
\label[definition]{def:code}
Let $g$ be an integer with $1\leq g\leq n$. A \emph{positional encoding of
dimension $g$} is a family of vectors $\rho_1,\ldots,\rho_n\in\R^g$ such
that
\begin{enumerate}[(C1)]
\item there is $a\in\R^g$ with $\langle a,\rho_i\rangle=1$ for
  $i=1,\ldots,n$;
\item there is $\lambda\in\R^g$ with $\langle \lambda,\rho_i\rangle=i$ for
  $i=1,\ldots,n$;
\item there are $k_1,\ldots,k_n\in\R^g$ such that the \emph{mixing
  matrix} $S\in\R^{n\times n}$ defined below is invertible:
  \begin{equation}\label{eq:mixing}
   S_{hj}\coloneqq\frac{\exp\langle k_h,\rho_j\rangle}
   {\sum_{l=1}^n\exp\langle k_h,\rho_l\rangle},
   \qquad h,j=1,\ldots,n.
  \end{equation}
\end{enumerate}
In the transformer of \cref{def:class-pe}, a positional encoding enters
through the positional vectors, $p_i=\bigl(0_d^{\mathcolor{black}{\top}},\rho_i^{\mathcolor{black}{\top}},0_{\mathcolor{black}{w-d-g}}^{\mathcolor{black}{\top}}\bigr)^{\mathcolor{black}{\top}}\in\R^w$ (see the proof
of \cref{thm:compiler}).
\end{definition}
By construction, $S$ has strictly positive entries and every row sums to
$1$. The condition $g\leq n$ holds for all encodings considered below; it
ensures that the model width $2d+g+\min\{q,nd\}$ of the architectures
in $\mathcal A$ is at most $2d+n+nd$, a bound used in
\cref{rem:parameter-counts}.

\begin{example}[Vandermonde encoding]
\label[example]{ex:vandermonde}
\textcolor{black}{For $n\geq2$, let} $g=2$ and $\rho_i\coloneqq(1,i)^\top$. Then (C1) holds with
$a=e_1$ and (C2) with $\lambda=e_2$ (the standard basis of $\R^2$). With
$k_h\coloneqq(0,h-1)^\top$ the scores are $\langle k_h,\rho_j\rangle=(h-1)j$,
so that, writing $x_j\coloneqq e^{j}$,
\[
 S_{hj}=\frac{x_j^{\,h-1}}{\sum_{l=1}^n x_l^{\,h-1}},
 \qquad\text{that is,}\qquad
 S=\Delta^{-1}V,\quad V_{hj}\coloneqq x_j^{\,h-1},\quad
 \Delta\coloneqq\operatorname{diag}(V\mathbf1_n).
\]
Here $V$ is the Vandermonde matrix of the distinct nodes $e^1,\ldots,e^n$,
hence invertible, and $\Delta$ is diagonal with positive entries; thus
(C3) holds.
\end{example}
The condition number of $S$ grows rapidly with $n$, but the exact
realization and approximation results proved here require only
invertibility. The following two examples give well-conditioned
alternatives.

\begin{example}[One-hot encoding]
\label[example]{ex:onehot}
Take $g=n$ and define the one-hot code by $\rho_i\mathcolor{black}{=e}_i$ for $\mathcolor{black}{i=1,\ldots,n}$, where $\mathcolor{black}{e}_{\mathcolor{black}{i}}$ is the $\mathcolor{black}{i}$th standard basis vector of $\R^n$.
Then (C1) holds with
$a=\mathbf1_n$, since the coordinates of $\mathcolor{black}{\rho}_i$ sum to $1$; (C2) holds
with $\lambda=(1,\ldots,n)^\top$, since
$\lambda^\top\mathcolor{black}{\rho}_i=i$; and with $k_h\coloneqq\log(n+1)\,\mathcolor{black}{\rho}_h$,
the scores are $\langle k_h,\rho_j\rangle=\delta_{hj}\log(n+1)$. We claim that (C3) holds with the matrix
\begin{equation}
 S\coloneqq\frac12I_n+\frac1{2n}\mathbf1_n\mathbf1_n^\top
 \in\R^{n\times n},
 \qquad
 S_{hj}=\frac12\delta_{hj}+\frac1{2n}.
 \label{eq:stable-mixing}
\end{equation}
This $S$ has strictly positive entries, every row sums to $1$, and
\[
 S_{hj}=\frac{\exp(\delta_{hj}\log(n+1))}
 {\sum_{l=1}^n\exp(\delta_{hl}\log(n+1))}.
\]
Moreover, $S$ is invertible with
\[
 S^{-1}=2I_n-\frac1n\mathbf1_n\mathbf1_n^\top.
\]

Indeed, each entry is positive and, for every $h$,
$\sum_{j=1}^n S_{hj}=\frac12\sum_{j=1}^n\delta_{hj}
+\frac1{2n}\sum_{j=1}^n1=1$.
For each $h$, precisely one score equals $\log(n+1)$ and the remaining
$n-1$ scores equal $0$. Thus the softmax denominator is
\[
\begin{aligned}
 \sum_{l=1}^n\exp(\delta_{hl}\log(n+1))
 &=\exp(\delta_{hh}\log(n+1))
 +\sum_{\substack{l=1\\l\ne h}}^n\exp(\delta_{hl}\log(n+1))\\
 &=\exp(\log(n+1))+(n-1)=(n+1)+(n-1)=2n.
\end{aligned}
\]
The numerator is $n+1$ when $j=h$ and $1$ otherwise. Consequently,
\[
 \frac{\exp(\delta_{hj}\log(n+1))}
 {\sum_{l=1}^n\exp(\delta_{hl}\log(n+1))}
 =\frac{1+n\delta_{hj}}{2n}
 =\frac12\delta_{hj}+\frac1{2n}=S_{hj}.
\]

Put $J\coloneqq n^{-1}\mathbf1_n\mathbf1_n^\top$. Since
$\mathbf1_n^\top\mathbf1_n=n$, we have
$J^2=\frac1{n^2}\mathbf1_n
(\mathbf1_n^\top\mathbf1_n)\mathbf1_n^\top=J$.
Thus $S=(I_n+J)/2$ and
\[S(2I_n-J)=\frac12(I_n+J)(2I_n-J)
=\frac12(2I_n+J-J^2)=I_n,\]
which proves the inverse formula.

\textcolor{black}{For full attention,} head $h$ thus averages its designated
token with the mean of all tokens: since
$S_{hj}=\tfrac12\delta_{hj}+\tfrac1{2n}$, we have
$\sum_{j=1}^n S_{hj}x_j=\tfrac12x_h+\tfrac12\bigl(\tfrac1n\sum_{j=1}^n
x_j\bigr)$, independently of the receiving position.

\end{example}

\begin{example}[Gaussian encoding]
\label[example]{ex:gaussian}
Let $n\geq3$, $g=3$, $\rho_i\coloneqq(1,i,i^2)^\top$, and $\gamma\coloneqq\log16$.
Then (C1) holds with $a=e_1$ and (C2) with $\lambda=e_2$. With
$k_h\coloneqq(0,2\gamma h,-\gamma)^\top$ the scores are
$\langle k_h,\rho_j\rangle=2\gamma hj-\gamma j^2$, and multiplying
numerator and denominator of \eqref{eq:mixing} by $e^{-\gamma h^2}$ gives
\[
 S_{hj}=\frac{e^{-\gamma(h-j)^2}}{\sum_{l=1}^n e^{-\gamma(h-l)^2}},
 \qquad\text{that is,}\qquad
 S=\Delta^{-1}\widetilde S,\quad \widetilde S_{hj}\coloneqq16^{-(h-j)^2},\quad
 \Delta\coloneqq\operatorname{diag}(\widetilde S\mathbf1_n).
\]
The diagonal entries of $\widetilde S$ equal $1$, while
$\sum_{j\ne h}\widetilde S_{hj}\le2\sum_{k=1}^\infty16^{-k^2}
\le2\sum_{k=1}^\infty16^{-k}=\frac2{15}<1$.
Thus $\widetilde S$ is strictly diagonally dominant, hence invertible by the
L\'evy--Desplanques theorem, and so is
$S$; thus (C3) holds.
\end{example}

\begin{VRevisionBlackBlock}
At each position $i$, we define a linear encoding map $E_{i}^{\mathbf M}$ whose output depends only on the visible input tokens and determines them exactly.
In \cref{lem:masked-recovery}, we derive a formula for the masked attention weights $\Pi^{(h)}_{ij}$ in terms of the mixing matrix $S$ and the matrix $F_{i}$ defining the encoding.
Let $S$ be the mixing matrix of \cref{def:code} and $\mathbf M=(M_{i})_{i=1}^{n}$ a mask. Let $\mathbf1_{M_{i}}\in\R^{n}$ be the indicator of $M_{i}$ and set
{\[
 D_{M_{i}}:=\operatorname{diag}(\mathbf1_{M_{i}}),\qquad \Lambda_{i}:=\operatorname{diag}(S\mathbf1_{M_{i}}).
\]}
The $j$th diagonal entry of $D_{M_{i}}$ is $1$ if $j\in M_{i}$ and $0$ otherwise.
Notice that $\Lambda_{i}$ is invertible\footnote{The diagonal matrix $\Lambda_{i}$ is invertible, since, for each row index $h=1,\ldots,n$, the definition of $\Lambda_{i}$ gives
$(\Lambda_{i})_{hh}=(S\mathbf1_{M_{i}})_{h}=\sum_{j=1}^{n} S_{hj}(\mathbf1_{M_{i}})_{j}=\sum_{j\in M_{i}}S_{hj}$.
This sum contains at least one term because $M_{i}\ne\varnothing$, and every term is positive because $S$ has strictly positive entries, proving the claim.}.
Define the linear encoding map $E_{i}^{\mathbf M}$ for the tokens visible at position $i$ by
{\begin{equation}\label{eq:visible-input}
 E_{i}^{\mathbf M}\coloneqq F_{i}\otimes I_{d}=\bigl((S^{-1}\Lambda_{i}^{-1}S)\otimes I_{d}\bigr)(D_{M_{i}}\otimes I_{d}),
 \quad\text{where }F_{i}\coloneqq S^{-1}\Lambda_{i}^{-1}SD_{M_{i}}.
\end{equation}}
The factorization of $E_{i}^{\mathbf M}$ follows from the Kronecker product rule. Note that $E_{i}^{\mathbf M}$ depends on the mixing matrix $S$ of \cref{def:code}. We suppress this dependence in the notation for simplicity.

\begin{lemma}[Recovery of visible tokens]\label[lemma]{lem:masked-recovery}\label[lemma]{par:masked-recovery}
For every $i$, the following hold.
\begin{enumerate}[(i)]
\item \emph{Dependence on visible tokens.} The encoded input $E_{i}^{\mathbf M}\vecop X$ depends only on the tokens indexed by $M_{i}$, i.e., for any $X=(x_{1},\ldots,x_{n})$, $X'=(x'_{1},\ldots,x'_{n})$, if $x_{j}=x'_{j}$ for all $j\in M_{i}$, then $E_{i}^{\mathbf M}\vecop X=E_{i}^{\mathbf M}\vecop X'$.

\item \emph{Exact recovery.} For any nonempty $J_{i}\subseteq M_{i}$,
let $P_{i}$ be the associated coordinate projection
(recall Definition~\ref{def:active-token-dependence}). Then
{\begin{equation}\label{eq:profile-reconstruction}
 L_{i}\coloneqq P_{i}\bigl((S^{-1}\Lambda_{i}S)\otimes I_{d}\bigr),\qquad L_{i}E_{i}^{\mathbf M}=P_{i}.
\end{equation}}
Taking $J_{i}=M_{i}$ recovers all visible tokens.
For full attention, $E_{i}^{\mathbf M}=I_{nd}$.

\item \emph{Attention weights.} Let
$\widetilde Z=(\widetilde z_{1},\ldots,\widetilde z_{n})\in\R^{w\times n}$ be
the input state of an attention sublayer with $n$ heads. Suppose that
$\langle W_Q^h\widetilde z_i,W_K^h\widetilde z_j\rangle
=\langle k_h,\rho_j\rangle$ for every head $h$, receiving position $i$, and
$j\in M_{i}$. Then the masked attention weights of \cref{def:class-pe} satisfy
{\begin{equation}\label{eq:masked-mixing}
 \Pi^{(h)}_{ij}(\widetilde Z)=(SF_{i})_{hj}.
\end{equation}}
\end{enumerate}
\end{lemma}

\begin{proof}
(i) The rightmost factor $D_{M_{i}}\otimes I_{d}$ in
\eqref{eq:visible-input} retains the visible token blocks and zeros all
others, so $E_{i}^{\mathbf M}\vecop X$ depends only on the visible tokens.

(ii) By \eqref{eq:visible-input}, $(S^{-1}\Lambda_{i}S)F_{i}=D_{M_{i}}$.
Then, the Kronecker product rule gives
{\[
 L_{i}E_{i}^{\mathbf M}=P_{i}(D_{M_{i}}\otimes I_{d})=P_{i}.
\]}
The last equality uses the compatibility condition $J_{i}\subseteq M_{i}$.
Indeed, $D_{M_{i}}\otimes I_{d}$ leaves every token block selected by $P_{i}$ unchanged.\footnote{If $J_{i}\not\subseteq M_{i}$, choose a token position $j\in J_{i}\setminus M_{i}$.
When $D_{M_{i}}\otimes I_{d}$ acts on the stacked input, it replaces the token vector $x_{j}$ by the zero vector in $\R^{d}$.
Applying $P_{i}$ after the mask therefore returns a zero vector in the slot for token $j$.
Applying $P_{i}$ directly to the original input returns $x_{j}$ in that slot.
Hence $L_{i}E_{i}^{\mathbf M}=P_{i}(D_{M_{i}}\otimes I_{d})\ne P_{i}$.
Two inputs that differ only at token $j$ thus have the same encoding at position $i$, making exact recovery of $x_{j}$ from that encoding impossible.}
Taking $P_{i}$ to select all tokens in $M_{i}$ gives unique recovery of the visible tokens. For full attention, $D_{M_{i}}=\Lambda_{i}=I_{n}$, because $S\mathbf1_{n}=\mathbf1_{n}$, and hence $E_{i}^{\mathbf M}=I_{nd}$.

(iii) By hypothesis, $\langle W_Q^h\widetilde z_i,W_K^h\widetilde z_j\rangle
=\langle k_h,\rho_j\rangle$ for $j\in M_{i}$. Let $z=\sum_{\ell=1}^{n}\exp\langle k_{h},\rho_{\ell}\rangle$. Substituting these scores into
the masked softmax and using the definition of $S$ in \eqref{eq:mixing},
we obtain
{\[
 \Pi^{(h)}_{ij}(\widetilde Z)
 =\frac{\mathbf1_{\{j\in M_{i}\}}\exp\langle k_{h},\rho_{j}\rangle}{\sum_{\ell\in M_{i}}\exp\langle k_{h},\rho_{\ell}\rangle}
 =\frac{\mathbf1_{\{j\in M_{i}\}}zS_{hj}}{z\sum_{\ell\in M_{i}}S_{h\ell}}
 =\frac{\mathbf1_{\{j\in M_{i}\}}S_{hj}}{\sum_{\ell\in M_{i}}S_{h\ell}}
 =(\Lambda_{i}^{-1}SD_{M_{i}})_{hj}=(SF_{i})_{hj}.
\]}
The last two equalities follow from the definitions of
$\Lambda_{i}$, $D_{M_{i}}$, and $F_{i}$.
\par
\end{proof}
\par
\end{VRevisionBlackBlock}

\subsubsection{Proof of the exact realization theorem}
\label{app:proof-compiler}

\begin{proof}[Proof of \cref{thm:compiler}]
We prove the theorem first in the \emph{base case} $m=Lq$, $t=d$, $H=H_*=n$, and $w=2d+g+\min\{q,nd\}$, in which $G=1$, $q_*=q$, and $L_*=L$; the general case is reduced to it at the end of the proof.
We first explain the main idea. We partition the $m=Lq$ hidden units into $L$ groups of $q$ units. Constant queries and positional keys produce fixed
weighted token averages at every query position. Softmax weights with
finite scores are strictly positive, so \textcolor{black}{when} $\mathcolor{black}{|M}_{\mathcolor{black}{i}}\mathcolor{black}{|>1}$ no head can select a single \textcolor{black}{visible} token:
the one-hot weights $\Pi^{(h)}_{ij}=\delta_{hj}$, for $\mathcolor{black}{h\in M}_{\mathcolor{black}{i}}$, for which
$[\operatorname{head}_h(Z(X))]_{:,i}=\sum_{j=1}^n\delta_{hj}x_j=x_h$,
would need infinite scores. Instead, head $h$ has the weights
$\Pi^{(h)}_{ij}=(S\mathcolor{black}{F}_{\mathcolor{black}{i}})_{hj}$, the $h$th row of $S\mathcolor{black}{F}_{\mathcolor{black}{i}}$ \textcolor{black}{from \eqref{eq:masked-mixing}}; since $S$ is invertible, the output projection reverses
the mixing of the $n$ heads exactly, through the factor $S^{-1}\otimes I_d$ \textcolor{black}{by \cref{lem:masked-recovery}.}
\textcolor{black}{The identity \eqref{eq:masked-mixing} gives} $\mathcolor{black}{(S\otimes I}_{\mathcolor{black}{d}}\mathcolor{black}{)E}_{\mathcolor{black}{i}}^{\mathcolor{black}{\mathbf M}}\mathcolor{black}{\vecop(X)}$ \textcolor{black}{at each position} $\mathcolor{black}{i}$\textcolor{black}{, although the actual attention weights may depend on} $\mathcolor{black}{i}$\textcolor{black}{. For full attention,} $\mathcolor{black}{E}_{\mathcolor{black}{i}}^{\mathcolor{black}{\mathbf M}}\mathcolor{black}{=I}_{\mathcolor{black}{nd}}$.
These weighted averages determine the \textcolor{black}{encoded visible} input $\mathcolor{black}{E}_{\mathcolor{black}{i}}^{\mathcolor{black}{\mathbf M}}\vecop(X)$.
In each token, we store a linear image of this input in a working block:
the input itself $\mathcolor{black}{E}_{\mathcolor{black}{i}}^{\mathcolor{black}{\mathbf M}}\mathcolor{black}{\vecop(X)}$ when $q\geq nd$, and the input-dependent terms
$A_{(u)}\mathcolor{black}{E}_{\mathcolor{black}{i}}^{\mathcolor{black}{\mathbf M}}\vecop(X)$ for group $u$ otherwise. The feed-forward sublayer of
block $u$ evaluates $q$ hidden units of the source network,
and the residual connection adds their
contribution to the sum accumulated in the output block
across the $L$ blocks. Summing the contributions of the $L$ groups and
adding the output bias $c$ once gives $\Phi_i(\vecop(X))$, which the readout
extracts.

\textbf{Partition of the hidden units and factorization.}
Write the given family $\boldsymbol\Phi=(\Phi_i)_{i=1}^n$ as
\[
 \Phi_i(\xi)=C\sigma^\bullet(A\mathcolor{black}{E}_{\mathcolor{black}{i}}^{\mathcolor{black}{\mathbf M}}\xi+\mathcolor{black}{B\rho}_i+b)+c,\quad
 A\in\R^{m\times nd},\ \mathcolor{black}{B}\in\R^{m\mathcolor{black}{\times g}},\ b\in\R^{m},\ C\in\R^{d\times m},\ c\in\R^{d}.
\]
Since $m=Lq$, partition the hidden units into $L$ consecutive groups of size $q$,
\[
 A=\begin{pmatrix}A_{(1)}\\\vdots\\A_{(L)}\end{pmatrix},\quad
 \mathcolor{black}{B}=\begin{pmatrix}\mathcolor{black}{B}_{(1)}\\\vdots\\\mathcolor{black}{B}_{(L)}\end{pmatrix},\quad
 b=\begin{pmatrix}b_{(1)}\\\vdots\\b_{(L)}\end{pmatrix},\quad
 C=\begin{pmatrix}C_{(1)}&\cdots&C_{(L)}\end{pmatrix},
\]
with $A_{(u)}\in\R^{q\times nd}$, $\mathcolor{black}{B}_{(u)}\mathcolor{black}{\in\R}^{\mathcolor{black}{q\times g}}$, $b_{(u)}\in\R^q$, and
$C_{(u)}\in\R^{d\times q}$. Then
\begin{equation}\label{eq:phi-chunks}
 \Phi_i(\xi)=\sum_{u=1}^{L}C_{(u)}\sigma^\bullet\bigl(A_{(u)}\mathcolor{black}{E}_{\mathcolor{black}{i}}^{\mathcolor{black}{\mathbf M}}\xi+\mathcolor{black}{B}_{(u)}\mathcolor{black}{\rho}_i+b_{(u)}\bigr)+c
 \qquad\text{for every }\xi\in\R^{nd}.
\end{equation}
Put $s\coloneqq\min\{q,nd\}$ and factor each chunk through dimension $s$:
for $u=1,\ldots,L$ choose $M_{(u)}\in\R^{s\times nd}$ and
$\Gamma_{(u)}\in\R^{q\times s}$ with $\Gamma_{(u)}M_{(u)}=A_{(u)}$, namely
\[
 M_{(u)}\coloneqq I_{nd},\quad \Gamma_{(u)}\coloneqq A_{(u)}\quad\text{if }q\geq nd,
 \qquad\qquad
 M_{(u)}\coloneqq A_{(u)},\quad \Gamma_{(u)}\coloneqq I_{q}\quad\text{if }q<nd,
\]
and put $M_{(0)}\coloneqq0\in\R^{s\times nd}$.
After the attention update and residual addition in block $u$, the
working block equals $M_{(u)}\mathcolor{black}{E}_{\mathcolor{black}{i}}^{\mathcolor{black}{\mathbf M}}\vecop(X)$. Applying $\Gamma_{(u)}$ gives
$A_{(u)}\mathcolor{black}{E}_{\mathcolor{black}{i}}^{\mathcolor{black}{\mathbf M}}\vecop(X)$, since $\Gamma_{(u)}M_{(u)}=A_{(u)}$.
We use $s$ working coordinates to store the shorter of the two vectors:
$\mathcolor{black}{E}_{\mathcolor{black}{i}}^{\mathcolor{black}{\mathbf M}}\vecop(X)$, with $nd$ coordinates, when $q\geq nd$, and
$A_{(u)}\mathcolor{black}{E}_{\mathcolor{black}{i}}^{\mathcolor{black}{\mathbf M}}\vecop(X)$, with $q$ coordinates, when $q<nd$.
Thus $s=\min\{q,nd\}\geq\operatorname{rank}A_{(u)}$ for every target.
The convention $M_{(0)}=0$ matches the initially zero working block.

\textbf{Architecture.}
Fix a positional encoding $g,\rho_1,\ldots,\rho_n,a,k_1,\ldots,k_n$
as in \cref{def:code}, with mixing matrix $S$ from \eqref{eq:mixing}.
We use $L$ blocks with $w=2d+g+s$, $H=n$, $t=d$, and feed-forward
hidden width $q$. The four coordinate blocks of a token, of sizes
$d,g,s,d$, hold the input token, its positional encoding, the working
block $M_{(u)}\mathcolor{black}{E}_{\mathcolor{black}{i}}^{\mathcolor{black}{\mathbf M}}\vecop(X)$, and the accumulated output: the first two are
never modified, the third is written by the attention sublayers, and the
fourth receives one summand of \eqref{eq:phi-chunks} from the feed-forward
sublayer of every block. Larger dimensions are treated in the general case below.

\textbf{Embedding.}
Choose
\[
 E_{\mathrm{in}}\coloneqq\begin{pmatrix}I_d\\0_{g\times d}\\0_{s\times d}\\0_{d\times d}\end{pmatrix},\quad
 p_i\coloneqq\begin{pmatrix}0_d\\\rho_i\\0_s\\0_d\end{pmatrix};\quad
 \textit{hence:}\quad z_i(X)\coloneqq[Z(X)]_{:,i}=E_{\mathrm{in}}x_i+p_i
 =\begin{pmatrix}x_i\\\rho_i\\0_s\\0_d\end{pmatrix}.
\]
The positional encoding $\rho_i$ provides the constant
$\langle a,\rho_i\rangle=1$, the key scores
$\langle k_h,\rho_i\rangle$, and the \textcolor{black}{positional term}
$\mathcolor{black}{B}_{\mathcolor{black}{(u)}}\rho_i$ \textcolor{black}{in block} $\mathcolor{black}{u}$.

\textbf{Attention.}
Let $e_1=(1,0,\ldots,0)^\top\in \R^d$. In every block
and for $h=1,\ldots,n$, set (with $e_1a^\top,e_1k_h^\top\in\R^{d\times g}$)
\[
\begin{aligned}
 W_Q^h&\coloneqq
 \begin{pmatrix}0_{d\times d}&e_1a^\top&0_{d\times s}&0_{d\times d}\end{pmatrix}\in \R^{d\times w},\\
 W_K^h&\coloneqq
 \begin{pmatrix}0_{d\times d}&e_1k_h^\top&0_{d\times s}&0_{d\times d}\end{pmatrix}\in \R^{d\times w},\\
 W_V^h&\coloneqq
 \begin{pmatrix}I_d&0_{d\times g}&0_{d\times s}&0_{d\times d}\end{pmatrix}\in \R^{d\times w}.
\end{aligned}
\]
The query matrix reads the constant $1$ of (C1), the key matrix of head $h$
reads the score $\langle k_h,\cdot\rangle$ of (C3), and the value matrix
reads the original content. These matrices read only the first two
coordinate blocks. For a fixed input $X$, let $\widetilde Z\in\R^{w\times n}$ be any state whose columns
$\widetilde z_i$ have the same first two coordinate blocks as $z_i(X)$, that is,
$\widetilde z_i=\bigl(x_i^{\mathcolor{black}{\top}},\rho_i^{\mathcolor{black}{\top}},\ast,\ast\bigr)^{\mathcolor{black}{\top}}$.
We first compute attention for such a state $\widetilde Z$; in the induction below,
we will take $\widetilde Z=Z_{(u-1)}(X)$. Then
\[
 W_Q^h\widetilde z_i=e_1\langle a,\rho_i\rangle=e_1,\qquad
 W_K^h\widetilde z_j=\langle k_h,\rho_j\rangle e_1,\qquad
 W_V^h\widetilde z_j=x_j,
\]
and the attention score is
$\langle W_Q^h\widetilde z_i,W_K^h\widetilde z_j\rangle
 =\langle k_h,\rho_j\rangle\langle e_1,e_1\rangle
 =\langle k_h,\rho_j\rangle.$
Here $h$ indexes heads, $i$ the receiving token, and $j$ the token being
averaged. By \textcolor{black}{\cref{lem:masked-recovery}(iii)},
$\Pi^{(h)}_{ij}(\widetilde Z)=\mathcolor{black}{(SF}_{\mathcolor{black}{i}})_{hj}$\textcolor{black}{, so}
\[
 [\operatorname{head}_h(\widetilde Z)]_{:,i}
 =\sum_{j=1}^n\mathcolor{black}{\Pi}^{\mathcolor{black}{(h)}}_{\mathcolor{black}{ij}}\mathcolor{black}{(\widetilde Z)x}_{\mathcolor{black}{j}}
 \mathcolor{black}{=\sum}_{\mathcolor{black}{j=1}}^{\mathcolor{black}{n}}(S\mathcolor{black}{F}_{\mathcolor{black}{i}})_{hj}x_j.
\]

Stacking the $n$ head outputs (with $S\otimes I_d\in\R^{nd\times nd}$) gives
\[
 \begin{aligned}
 \begin{pmatrix}
 [\operatorname{head}_1(\widetilde Z)]_{:,i}\\\vdots\\
 [\operatorname{head}_n(\widetilde Z)]_{:,i}
 \end{pmatrix}
 &=\begin{pmatrix}
 (S\mathcolor{black}{F}_{\mathcolor{black}{i}})_{11}I_d&\cdots&(S\mathcolor{black}{F}_{\mathcolor{black}{i}})_{1n}I_d\\
 \vdots&\ddots&\vdots\\
 (S\mathcolor{black}{F}_{\mathcolor{black}{i}})_{n1}I_d&\cdots&(S\mathcolor{black}{F}_{\mathcolor{black}{i}})_{nn}I_d
 \end{pmatrix}
 \begin{pmatrix}x_1\\\vdots\\x_n\end{pmatrix}
 =(S\mathcolor{black}{F}_{\mathcolor{black}{i}}\otimes I_d)\vecop(X)\\
 &\mathcolor{black}{=}(S\otimes I_d)(\mathcolor{black}{F}_{\mathcolor{black}{i}}\otimes I_d)\mathcolor{black}{\vecop(X)}
 =\mathcolor{black}{(S\otimes} I_d\mathcolor{black}{)E}_{\mathcolor{black}{i}}^{\mathcolor{black}{\mathbf M}}\mathcolor{black}{\vecop(X)}.
 \end{aligned}
\]
\textcolor{black}{Here, the block matrix is} $\mathcolor{black}{(SF}_{\mathcolor{black}{i}}\mathcolor{black}{)\otimes I}_{\mathcolor{black}{d}}$ \textcolor{black}{by the definition of the Kronecker product;}
\textcolor{black}{the last two equalities use the Kronecker product multiplication rule and  \eqref{eq:visible-input}, respectively.}
\par
\textcolor{black}{These weights are independent of the input values and of the target, but may depend on the receiving token} $\mathcolor{black}{i}$\textcolor{black}{. Thus each block applies its own output projection} $\mathcolor{black}{W}_{\mathcolor{black}{O,(u)}}$ \textcolor{black}{to the same stacked head output at position} $\mathcolor{black}{i}$.
In block $u\in\{1,\ldots,L\}$ choose the output projection
\[
 W_{O,(u)}\coloneqq
 \begin{pmatrix}
 0_{d\times nd}\\ 0_{g\times nd}\\ (M_{(u)}-M_{(u-1)})(S^{-1}\otimes I_d)\\ 0_{d\times nd}
 \end{pmatrix}\in\R^{w\times nd}.
\]
\textcolor{black}{In particular, we have made this choice since (C3) makes} $\mathcolor{black}{S}$ \textcolor{black}{invertible} and the Kronecker product multiplication rule gives $(S^{-1}\otimes I_d)(S\otimes I_d)=(S^{-1}S)\otimes(I_dI_d)=I_{nd}$.
The concatenation of the $n$ head outputs has dimension $Ht=nd$. The
third block row of $W_{O,(u)}$ reverses the mixing and supplies
$(M_{(u)}-M_{(u-1)})\mathcolor{black}{E}_{\mathcolor{black}{i}}^{\mathcolor{black}{\mathbf M}}\vecop(X)$, which the residual connection adds to the
previous working block. Its other block rows are zero. In particular, if $q\geq nd$, then $M_{(u)}=I_{nd}$ for every $u\geq1$.
The third block row of $W_{O,(1)}$ is $S^{-1}\otimes I_d$, which
inverts the mixing and does not depend on the target, and
$W_{O,(u)}=0$ for $u\geq2$. If $q<nd$, the third block row of
$W_{O,(u)}$ is $(A_{(u)}-A_{(u-1)})(S^{-1}\otimes I_d)$, with
$A_{(0)}=0$, so the attention output projections depend on $A$. Consequently, for $\widetilde Z$ as above and every token $i$,
\begin{equation}\label{eq:mha-chunk}
\begin{aligned}
 [\MHA(\widetilde Z)]_{\mathcolor{black}{:,i}}
 &\!\mathcolor{black}{=}\!\begin{pmatrix}\mathcolor{black}{0}_{\mathcolor{black}{d}}\\\mathcolor{black}{0}_{\mathcolor{black}{g}}\\(M_{(u)}-M_{(u-1)})(S^{-1}\otimes I_d)\mathcolor{black}{(S\otimes I}_{\mathcolor{black}{d}}\mathcolor{black}{)E}_{\mathcolor{black}{i}}^{\mathcolor{black}{\mathbf M}}\mathcolor{black}{\vecop(X)}\\\mathcolor{black}{0}_{\mathcolor{black}{d}}\end{pmatrix}\\
 &\!\mathcolor{black}{=}\!\begin{pmatrix}\mathcolor{black}{0}_{\mathcolor{black}{d}}\\\mathcolor{black}{0}_{\mathcolor{black}{g}}\\\mathcolor{black}{(M}_{\mathcolor{black}{(u)}}\mathcolor{black}{-M}_{\mathcolor{black}{(u-1)}}\mathcolor{black}{)E}_{\mathcolor{black}{i}}^{\mathcolor{black}{\mathbf M}}\mathcolor{black}{\vecop(X)}\\\mathcolor{black}{0}_{\mathcolor{black}{d}}\end{pmatrix}.
\end{aligned}
\end{equation}
If $q\geq nd$, the working block of every token equals $\mathcolor{black}{E}_{\mathcolor{black}{i}}^{\mathcolor{black}{\mathbf M}}\vecop(X)$ after
the first block and remains unchanged, since $W_{O,(u)}=0$ for $u\geq2$.
If $q<nd$, the working block after block $u$ equals
$A_{(u)}\mathcolor{black}{E}_{\mathcolor{black}{i}}^{\mathcolor{black}{\mathbf M}}\vecop(X)$.

\textbf{Feed-forward sublayers and readout.}
In block $u$ choose
\begin{equation}\label{eq:compiler-first-ff}
 B_{1,(u)}\coloneqq
 \begin{pmatrix}0_{q\times d}&\mathcolor{black}{B}_{(u)}&\Gamma_{(u)}&0_{q\times d}\end{pmatrix}\in\R^{q\times w},
 \qquad b_{1,(u)}\coloneqq b_{(u)}\in\R^q,
\end{equation}
\[
 B_{2,(u)}\coloneqq\begin{pmatrix}0_{d\times q}\\0_{g\times q}\\0_{s\times q}\\C_{(u)}\end{pmatrix}\in\R^{w\times q},
 \qquad b_{2,(u)}\coloneqq\begin{pmatrix}0_d\\0_{g}\\0_s\\\mathbf 1_{\{u=L\}}\,c\end{pmatrix}\in\R^w.
\]
Thus $B_{1,(u)}\widetilde z_i$ depends only on the \textcolor{black}{positional code} $\rho_i$ and the working block of $\widetilde z_i$,
$B_{2,(u)}$ maps into the output block, and $c$ appears only in the last
bias $b_{2,(L)}$. Finally, take
\[
 R_d\coloneqq
 \begin{pmatrix}0_{d\times d}&0_{d\times g}&0_{d\times s}&I_d\end{pmatrix}.
\]

\textbf{Induction.}
Denote by $Z_{(u)}(X)\coloneqq\mathcal B_{(u)}\circ\cdots\circ\mathcal B_{(1)}(Z(X))$
the state after $u$ blocks, with $Z_{(0)}(X)=Z(X)$. We show by
induction on $u\in\{0,\ldots,L\}$ that, for every token $i$,
\begin{equation}\label{eq:depth-induction}
 [Z_{(u)}(X)]_{:,i}
 =\begin{pmatrix}x_i\\\rho_i\\M_{(u)}\mathcolor{black}{E}_{\mathcolor{black}{i}}^{\mathcolor{black}{\mathbf M}}\vecop(X)\\
 \sum_{u'=1}^{u}C_{(u')}\sigma^\bullet\bigl(A_{(u')}\mathcolor{black}{E}_{\mathcolor{black}{i}}^{\mathcolor{black}{\mathbf M}}\vecop(X)+\mathcolor{black}{B}_{(u')}\mathcolor{black}{\rho}_i+b_{(u')}\bigr)
 +\mathbf 1_{\{u=L\}}\,c\end{pmatrix}.
\end{equation}
For $u=0$ the right-hand side is $z_i(X)$, since $M_{(0)}=0$. Assume
\eqref{eq:depth-induction} for $u-1$ and consider block $u$. By the
induction hypothesis, the first two coordinate blocks of
$Z_{(u-1)}(X)$ are those of $Z(X)$, so \eqref{eq:mha-chunk} applies
with $\widetilde Z=Z_{(u-1)}(X)$, and the first residual connection gives{\footnotemark}
\[
 [U(Z_{(u-1)}(X))]_{:,i}
 =\begin{pmatrix}x_i\\\rho_i\\M_{(u)}\mathcolor{black}{E}_{\mathcolor{black}{i}}^{\mathcolor{black}{\mathbf M}}\vecop(X)\\
 \sum_{u'=1}^{u-1}C_{(u')}\sigma^\bullet\bigl(A_{(u')}\mathcolor{black}{E}_{\mathcolor{black}{i}}^{\mathcolor{black}{\mathbf M}}\vecop(X)+\mathcolor{black}{B}_{(u')}\mathcolor{black}{\rho}_i+b_{(u')}\bigr)\end{pmatrix}.
\]
\footnotetext{\textcolor{black}{The sum in the final} $\mathcolor{black}{d}$ \textcolor{black}{coordinates stores the contributions of the preceding blocks. It is not read by the current feed-forward sublayer, since the corresponding block of} $\mathcolor{black}{B}_{\mathcolor{black}{1,(u)}}$ \textcolor{black}{is zero. The second residual connection below adds the current block's contribution to this stored sum.}}
Since $\Gamma_{(u)}M_{(u)}=A_{(u)}$, we have
$B_{1,(u)}[U(Z_{(u-1)}(X))]_{:,i}+b_{1,(u)}=A_{(u)}\mathcolor{black}{E}_{\mathcolor{black}{i}}^{\mathcolor{black}{\mathbf M}}\vecop(X)+\mathcolor{black}{B}_{(u)}\mathcolor{black}{\rho}_i+b_{(u)},$
the preactivation of the $u$-th group of hidden units of $\Phi_i$ at
$\xi=\vecop X$. After the activation is applied, the second matrix and
bias place the group's contribution in the final $d$ coordinates:
\[
 \bigl[\FF(U(Z_{(u-1)}(X)))\bigr]_{:,i}
 =\begin{pmatrix}0_d\\0_{g}\\0_s\\
 C_{(u)}\sigma^\bullet\bigl(A_{(u)}\mathcolor{black}{E}_{\mathcolor{black}{i}}^{\mathcolor{black}{\mathbf M}}\vecop(X)+\mathcolor{black}{B}_{(u)}\mathcolor{black}{\rho}_i+b_{(u)}\bigr)+\mathbf 1_{\{u=L\}}\,c\end{pmatrix}.
\]
The second residual connection,
\[
 [Z_{(u)}(X)]_{:,i}=[U(Z_{(u-1)}(X))]_{:,i}+\bigl[\FF(U(Z_{(u-1)}(X)))\bigr]_{:,i},
\]
yields
\eqref{eq:depth-induction} for $u$, completing the induction.

\textbf{Conclusion.}
For $u=L$, the fourth block of \eqref{eq:depth-induction} equals
$\Phi_i(\vecop(X))$ by \eqref{eq:phi-chunks}. Denote by
$T_{\boldsymbol\Phi}$ the transformer defined by these parameters and the
shared tokenwise readout. Then
\[
 T_{\boldsymbol\Phi}(X)=R_dZ_{(L)}(X),\qquad
 [T_{\boldsymbol\Phi}(X)]_{:,i}=\Phi_i(\vecop(X)),\quad 1\leq i\leq n.
\]
The identity holds for every $X\in\R^{d\times n}$ and every scalar
activation $\sigma$. Both residual connections are present in every
block, each block has $n$ heads of dimension $d$ and feed-forward hidden
width exactly $q$, the model width is $2d+g+\min\{q,nd\}$, and the depth
is $L$. The input embedding, positional vectors, query, key, and value
matrices, and readout depend only on $n,d,q$ and the \textcolor{black}{fixed mask and} positional encoding. At fixed $m,L,q$: if
$q\geq nd$, the output projections are independent of the target and
$B_{1,(u)}$ depends linearly on $(A_{(u)},\mathcolor{black}{B}_{(u)})$; if $q<nd$,
$W_{O,(u)}$ depends linearly on $A$ and $B_{1,(u)}$ depends affinely on
$\mathcolor{black}{B}_{(u)}$, its constant part $(0\;0\;I_q\;0)$ being independent of the
target. In both cases $b_{1,(u)}$ depends linearly on $b$, $B_{2,(u)}$
on $C$, and $b_{2,(L)}$ on $c$. This proves the base case of \cref{thm:compiler}.

\textbf{General parameters.} We now adapt the preceding construction to the prescribed architecture. Step (a) \textcolor{black}{pads the source network to hidden width} $\mathcolor{black}{L}_{\mathcolor{black}{*}}\mathcolor{black}{q}_{\mathcolor{black}{*}}$\textcolor{black}{. Step (b}) constructs $L_*$ blocks, each evaluating a group of $q_*$ hidden units, within the available model width. Step (\textcolor{black}{c}) implements each attention update using $H_*=n\lceil d/t\rceil$ heads of dimension $t$. Step (\textcolor{black}{d}) distributes these heads over $G=\lceil H_*/H\rceil$ consecutive blocks. This expansion is needed for every block when $s_w<nd$, and only for the first block when $s_w\geq nd$, because the \textcolor{black}{encoded visible} input is then stored for all subsequent blocks. Steps (\textcolor{black}{e}) and (\textcolor{black}{f}) complete the construction to the prescribed depth and dimensions.

\emph{(a) \textcolor{black}{The case} $\mathcolor{black}{m\leq L}_{\mathcolor{black}{*}}\mathcolor{black}{q}_{\mathcolor{black}{*}}$.} \textcolor{black}{Since} $\mathcolor{black}{m\leq L}_{\mathcolor{black}{*}}\mathcolor{black}{q}_{\mathcolor{black}{*}}$ \textcolor{black}{by hypothesis (so} $\mathcolor{black}{L}_{\mathcolor{black}{*}}\mathcolor{black}{\geq1}$\textcolor{black}{), we first pad} $\mathcolor{black}{A}$, $\mathcolor{black}{B}$\textcolor{black}{, and} $\mathcolor{black}{b}$ \textcolor{black}{with} $\mathcolor{black}{L}_{\mathcolor{black}{*}}\mathcolor{black}{q}_{\mathcolor{black}{*}}\mathcolor{black}{-m}$ \textcolor{black}{zero rows and} $\mathcolor{black}{C}$ \textcolor{black}{with the same number of zero columns. This leaves} $\mathcolor{black}{\boldsymbol\Phi}$ \textcolor{black}{unchanged, because every added hidden unit has zero output coefficient.}

\emph{\textcolor{black}{(b}) Model width and feed-forward width.} The base case stores in the working block either $\mathcolor{black}{E}_{\mathcolor{black}{i}}^{\mathcolor{black}{\mathbf M}}\vecop(X)$ or the input-dependent terms $A_{(u)}\mathcolor{black}{E}_{\mathcolor{black}{i}}^{\mathcolor{black}{\mathbf M}}\vecop(X)$ for the current group, whichever is shorter; a given model width leaves only $s_w=w-2d-g$ coordinates for it. If $s_w\geq nd$, the working block holds $\mathcolor{black}{E}_{\mathcolor{black}{i}}^{\mathcolor{black}{\mathbf M}}\vecop(X)$ and every block evaluates $q$ hidden units; if $s_w<nd$, it holds at most $s_w$ input-dependent terms, so every block evaluates only $q_*=\min\{q,s_w\}$ hidden units and the remaining $q-q_*$ units are set to zero. Precisely, we take
\[
 s\coloneqq\begin{cases}nd,&s_w\geq nd,\\ q_*,&s_w<nd,\end{cases}\qquad
 (M_{(u)},\Gamma_{(u)})\coloneqq\begin{cases}(I_{nd},\,A_{(u)}),&s_w\geq nd,\\ (A_{(u)},\,I_{q_*}),&s_w<nd,\end{cases}
\]
where the \textcolor{black}{padded} hidden units are partitioned into $L_*$ groups of $q_*$ units, with $A_{(u)}\in\R^{q_*\times nd}$, $\mathcolor{black}{B}_{(u)}\mathcolor{black}{\in\R}^{\mathcolor{black}{q}_{\mathcolor{black}{*}}\mathcolor{black}{\times g}}$, $b_{(u)}\in\R^{q_*}$, and $C_{(u)}\in\R^{d\times q_*}$. All parameters are those of the base case, with $L_*$ blocks in place of $L$, $s$ in place of $\min\{q,nd\}$, $q_*$ in place of $q$, and $(M_{(u)},\Gamma_{(u)})$ as above; in particular, $\Gamma_{(u)}M_{(u)}=A_{(u)}$, and $b_{2,(u)}$ contains $c$ only for $u=L_*$. If $s_w\geq nd$, then $q_*=q$, and the working block equals $\mathcolor{black}{E}_{\mathcolor{black}{i}}^{\mathcolor{black}{\mathbf M}}\vecop(X)$
after the first block even when $q<nd$. Since no later block changes
the working block, only block $1$ requires replacement by a stage in
(\textcolor{black}{d}) when $H<H_*$. If $q_*<q$ (which requires $s_w<nd$), the feed-forward sublayers are padded with $q-q_*$ additional hidden units with zero output weights:
\[
 \begin{gathered}
 B_{1,(u)}=\begin{pmatrix}0_{q_*\times d}&\mathcolor{black}{B}_{(u)}&\Gamma_{(u)}&0_{q_*\times d}\\0&0&0&0\end{pmatrix},\qquad
 b_{1,(u)}=\begin{pmatrix}b_{(u)}\\0_{q-q_*}\end{pmatrix},\\
 B_{2,(u)}=\begin{pmatrix}0_{(d+g+s)\times q_*}&0\\C_{(u)}&0_{d\times(q-q_*)}\end{pmatrix},
 \end{gathered}
\]
while $b_{2,(u)}$ is unchanged. The padded hidden units contribute nothing because their columns in $B_{2,(u)}$ are zero. In both cases, $L_*$ blocks with $n$ heads of dimension $d$ and model width $w_0\coloneqq2d+g+s\leq w$ realize every family of hidden width $L_*q_*$.

\emph{(\textcolor{black}{c}) Head dimension.} A head of dimension $t<d$ cannot output the $d$-dimensional average $\sum_j(S\mathcolor{black}{F}_{\mathcolor{black}{i}})_{hj}x_j$ of the base case. We therefore split each of the $n$ averages into $\lceil d/t\rceil$ slices of at most $t$ coordinates, $H_*=n\lceil d/t\rceil$ slices in total, let each slice be computed by a separate head with the same attention weights, and regroup the slices in the output projection. Precisely, let $p\coloneqq\lceil d/t\rceil$ and $I_\ell\coloneqq\{(\ell-1)t+1,\ldots,\min\{\ell t,d\}\}$, $\ell=1,\ldots,p$, so that $|I_\ell|=t$ for $\ell<p$ and $1\leq|I_p|\leq t$. Head $h$ of (\textcolor{black}{b}) is replaced by $p$ heads $(h,1),\ldots,(h,p)$ of dimension $t$ with
\[
 \begin{gathered}
 W_Q^{(h,\ell)}\coloneqq\begin{pmatrix}0_{t\times d}&e_1a^\top&0_{t\times s}&0_{t\times d}\end{pmatrix},\qquad
 W_K^{(h,\ell)}\coloneqq\begin{pmatrix}0_{t\times d}&e_1k_h^\top&0_{t\times s}&0_{t\times d}\end{pmatrix},\\
 W_V^{(h,\ell)}\coloneqq\begin{pmatrix}E_\ell&0_{t\times g}&0_{t\times s}&0_{t\times d}\end{pmatrix},
 \end{gathered}
\]
where now $e_1\in\R^t$, and $E_\ell\in\R^{t\times d}$ has the rows $e_i^\top\in\R^{1\times d}$, $i\in I_\ell$, followed by $t-|I_\ell|$ zero rows. The scores $\langle W_Q^{(h,\ell)}\widetilde z_i,W_K^{(h,\ell)}\widetilde z_j\rangle=\langle k_h,\rho_j\rangle$ are those of head $h$, so $\Pi^{(h,\ell)}_{ij}(\widetilde Z)=\Pi^{(h)}_{ij}(\widetilde Z)$, and, since a head output is linear in its values, head $(h,\ell)$ outputs
\[
 \sum_{j=1}^n\mathcolor{black}{\Pi}^{\mathcolor{black}{(h)}}_{\mathcolor{black}{i}j}\mathcolor{black}{(\widetilde Z)}E_\ell x_j
 =E_\ell\sum_{j=1}^n\mathcolor{black}{\Pi}^{\mathcolor{black}{(h)}}_{\mathcolor{black}{ij}}\mathcolor{black}{(\widetilde Z)x}_{\mathcolor{black}{j}}
 \mathcolor{black}{=E}_{\mathcolor{black}{\ell}}\mathcolor{black}{\sum}_{\mathcolor{black}{j=1}}^{\mathcolor{black}{n}}(S\mathcolor{black}{F}_{\mathcolor{black}{i}})_{hj}x_j,
\]
i.e.\ the coordinates $I_\ell$ of $\sum_{j=1}^n(S\mathcolor{black}{F}_{\mathcolor{black}{i}})_{hj}x_j$ followed by $t-|I_\ell|$ zeros. With $E\coloneqq\mathcolor{black}{\operatorname{col}}(E_1,\ldots,E_p)\in\R^{pt\times d}$ we have $E^\top E=I_d$. Ordering the heads as $(1,1),\ldots,(1,p),\allowbreak(2,1),\ldots,(n,p)$, the concatenated head outputs \textcolor{black}{form the vector}\footnote{For fixed $h$, the $p$ heads $(h,1),\ldots,(h,p)$ output $E_1\sum_j(S\mathcolor{black}{F}_{\mathcolor{black}{i}})_{hj}x_j,\ldots,E_p\sum_j(S\mathcolor{black}{F}_{\mathcolor{black}{i}})_{hj}x_j$, which together form $E\sum_j(S\mathcolor{black}{F}_{\mathcolor{black}{i}})_{hj}x_j$. The vector $(S\otimes I_d)\mathcolor{black}{E}_{\mathcolor{black}{i}}^{\mathcolor{black}{\mathbf M}}\vecop(X)$ consists of the $n$ blocks $\sum_j(S\mathcolor{black}{F}_{\mathcolor{black}{i}})_{hj}x_j$, $h=1,\ldots,n$, and applying $E$ to each block is multiplication by the block-diagonal matrix $I_n\otimes E$.}
$\mathcolor{black}{(I}_{\mathcolor{black}{n}}\mathcolor{black}{\otimes E)(S\otimes I}_{\mathcolor{black}{d}}\mathcolor{black}{)E}_{\mathcolor{black}{i}}^{\mathcolor{black}{\mathbf M}}\mathcolor{black}{\vecop(X)}$, and we take the output projections
\[
 \widehat W_{O,(u)}\coloneqq W_{O,(u)}(I_n\otimes E^\top)\in\R^{w_0\times npt},\quad\text{so that}\quad
 \widehat W_{O,(u)}(I_n\otimes E)=W_{O,(u)},
\]
by the Kronecker multiplication rule and $E^\top E=I_d$; applied to $(S\otimes I_d)\mathcolor{black}{E}_{\mathcolor{black}{i}}^{\mathcolor{black}{\mathbf M}}\vecop(X)$, this gives the base-case attention output, now with $H_*=n\lceil d/t\rceil$ heads of dimension $t$. For $t>d$ we have $p=1$, $I_1=\{1,\ldots,d\}$, and $E_1=\mathcolor{black}{\operatorname{col}}(I_d,0_{(t-d)\times d})$, so the same formulas complete each head by $t-d$ zero coordinates, and $H_*=n$. For $t=d$, step (\textcolor{black}{c}) changes nothing ($E=I_d$).

\emph{(\textcolor{black}{d}) Number of heads.} In the base case, $H=H_*=n$. After (\textcolor{black}{c}), each attention sublayer uses $H_*=n\lceil d/t\rceil$ heads of dimension $t$ ($H_*=n$ if $t\geq d$), and a transformer with $H<H_*$ heads cannot compute all of them in one block. Since these head outputs depend only on coordinates that remain
unchanged, they can be computed in any block. We distribute their
contributions over $G=\lceil H_*/H\rceil$ consecutive blocks and sum
them in the working block through residual additions. Within each
stage, the feed-forward output is set to zero in the first $G-1$
blocks. The original feed-forward sublayer is applied in the last
block, after all head contributions have been accumulated. Precisely, number these heads as $\kappa=1,\ldots,H_*$ in the order of (\textcolor{black}{c}), with matrices $W_Q^\kappa,W_K^\kappa,W_V^\kappa$, and write $\widehat W_{O,(u)}=(W^{[1]}_{O,(u)}\;\cdots\;W^{[H_*]}_{O,(u)})$ with $W^{[\kappa]}_{O,(u)}\in\R^{w_0\times t}$, so that block $u$ adds $\sum_{\kappa=1}^{H_*}W^{[\kappa]}_{O,(u)}[\operatorname{head}_\kappa(\widetilde Z)]_{:,i}$ to token $i$. When $H<H_*$, a block $u$ can be replaced by a stage of $G$ blocks $(u,1),\ldots,(u,G)$. Block $(u,j)$ computes the heads $\kappa\in\mathcolor{black}{\mathcal H_j}\coloneqq\{(j-1)H+1,\ldots,\min\{jH,H_*\}\}$, so that $|\mathcolor{black}{\mathcal H_j}|=H$ for $j<G$ and $1\leq|\mathcolor{black}{\mathcal H_G}|\leq H$.
\textcolor{black}{Its first $|\mathcal H_j|$ heads use the matrices $W_Q^\kappa,W_K^\kappa,W_V^\kappa$ in increasing order of $\kappa\in\mathcal H_j$, and its remaining heads are zero. Using the same order for the column blocks of $W_{O,(u,j)}$, we set}
\[
 W_{O,(u,j)}\coloneqq\bigl(\,(W^{[\kappa]}_{O,(u)})_{\kappa\in\mathcolor{black}{\mathcal H_j}}\;\;0_{w_0\times(H-|\mathcolor{black}{\mathcal H_j}|)t}\bigr),\qquad
 \bigl(B_{2},b_{2}\bigr)_{(u,j)}\coloneqq\begin{cases}(0,0),&j<G,\\ (B_{2,(u)},b_{2,(u)}),&j=G,\end{cases}
\]
with $B_{1},b_{1}$ of block $(u,j)$ equal to those of block $u$. As noted, $[\operatorname{head}_\kappa(\widetilde Z)]_{:,i}$ is the same in every block of the stage, and the blocks $(u,j)$, $j<G$, have zero feed-forward output. Hence, before its last feed-forward sublayer, the stage adds
\[
 \sum_{j=1}^G\sum_{\kappa\in\mathcolor{black}{\mathcal H_j}}W^{[\kappa]}_{O,(u)}[\operatorname{head}_\kappa(\widetilde Z)]_{:,i}
 =\sum_{\kappa=1}^{H_*}W^{[\kappa]}_{O,(u)}[\operatorname{head}_\kappa(\widetilde Z)]_{:,i},
\]
which is what block $u$ adds, so the state \eqref{eq:depth-induction}, with the changes of (\textcolor{black}{b}), is reached after each stage. Only blocks whose attention sublayer writes to the working block need the $H_*$ heads, and which blocks these are depends only on the architecture. If $s_w<nd$, every block writes the input-dependent terms $A_{(u)}\mathcolor{black}{E}_{\mathcolor{black}{i}}^{\mathcolor{black}{\mathbf M}}\vecop(X)$ for its group ($M_{(u)}=A_{(u)}$) and is replaced by a stage. If $s_w\geq nd$, only block $1$ writes (it stores $\mathcolor{black}{E}_{\mathcolor{black}{i}}^{\mathcolor{black}{\mathbf M}}\vecop(X)$, $M_{(u)}=I_{nd}$), so $\widehat W_{O,(u)}=0$ for $u\geq2$; only block $1$ is replaced, and blocks $u\geq2$ remain single blocks, with $H$ zero heads and their feed-forward sublayers unchanged. Queries, keys, and values are those of (\textcolor{black}{c}), and the output projections are made of columns of $\widehat W_{O,(u)}$, so the parameter dependence stated in the theorem is unchanged. If $H\geq H_*$, then $G=1$ and (\textcolor{black}{d}) changes nothing; extra heads are handled in (\textcolor{black}{f}).

\emph{(\textcolor{black}{e}) Depth.} By (\textcolor{black}{d}), the construction has $GL_*$ blocks if $s_w<nd$ and $G-1+L_*$ blocks if $s_w\geq nd$, in the order of the blocks of (\textcolor{black}{b}). By \cref{def:effective}, $GL_*=G\lfloor L/G\rfloor\leq L$ if $s_w<nd$ and $G-1+L_*=L$ if $s_w\geq nd$, so the construction fits into the $L$ given blocks. If $s_w<nd$, the remaining $L-GL_*<G$ blocks are appended with $W_O=0$, $B_2=0$, and $b_2=0$; they act as the identity and leave the output block unchanged.

\emph{(\textcolor{black}{f}) Unused dimensions.} The given architecture may have a larger model width than $w_0$ and more heads than $H_*$, which the construction does not use. They receive zero weights, so that they stay zero and do not affect the other coordinates. Precisely, if $w>w_0$, every token receives $w-w_0$ additional coordinates, which we place last, and we replace the matrices as follows:
\[
 W\mapsto\begin{pmatrix}W&0\end{pmatrix}\ \ \bigl(W\in\{W_Q^\kappa,W_K^\kappa,W_V^\kappa,B_1,R_d\}\bigr),\quad
 W\mapsto\begin{pmatrix}W\\0\end{pmatrix}\ \ \bigl(W\in\{E_{\mathrm{in}},p_i,W_O,B_2,b_2\}\bigr),
\]
with $w-w_0$ zero columns, respectively rows. Heads beyond $H_*$ have $W_Q=W_K=W_V=0$, and the corresponding columns of $W_O$ are zero. The additional token coordinates therefore stay zero in every block, and the additional heads contribute nothing to the output projection. The resulting transformer has $L$ blocks, model width $w$, $H$ heads of dimension $t$, and feed-forward hidden width $q$.

By (a)--(f), the output at token $i$ is $\Phi_i(\vecop X)$. \textcolor{black}{By \eqref{eq:mlpclass} and \cref{lem:masked-recovery}(i), this output depends only on the tokens indexed by} $\mathcolor{black}{M}_{\mathcolor{black}{i}}$\textcolor{black}{, so} $\mathcolor{black}{T}_{\mathcolor{black}{\boldsymbol\Phi}}\mathcolor{black}{\in\cT}_{\mathcolor{black}{\mathfrak a,\mathbf M}}\mathcolor{black}{(\sigma})$. This proves \cref{thm:compiler}.
\end{proof}

\begin{remark}[Scope of fixed attention weights]
\label[remark]{rem:fixed-attention}
The construction in the proof of \cref{thm:compiler} uses attention weights $\mathcolor{black}{\Pi}^{\mathcolor{black}{(h)}}_{\mathcolor{black}{ij}}\mathcolor{black}{(Z)}$ that are
independent of the input content and the target function.
This construction
suffices to transfer the universal approximation theorems and
upper approximation rates for shallow NNs presented in
\cref{sec:hornik,sec:rates}.
Potential efficiency gains from
input-dependent attention lie beyond this construction.
\textcolor{black}{However, this construction already attains the optimal worst-case} $\mathcolor{black}{L}^{\mathcolor{black}{p}}$ \textcolor{black}{approximation exponent of \cref{thm:optimal-sobolev} among all methods with continuously selected real parameters within the total parameter budget} $\mathcolor{black}{P}$\textcolor{black}{, including transformers with input-dependent attention}.
\end{remark}

\begin{corollary}[Exact preservation of derivatives]
\label[corollary]{cor:derivatives}
Suppose $\sigma\in C^k(\R;\R)$ and
$\boldsymbol\Phi\in\cS_{n,d}(\sigma)$. Each transformer $T_{\boldsymbol\Phi}$ of
\cref{thm:compiler} belongs to $C^k(\R^{d\times n};\R^{d\times n})$,
satisfies \eqref{eq:exact}, and for $1\leq j\leq k$ and directions
$\Xi_1,\ldots,\Xi_j\in\R^{d\times n}$ satisfies, for every $i=1,\ldots,n$,
\begin{equation*}
  \mathrm D^j[T_{\boldsymbol\Phi}]_{:,i}(X)[\Xi_1,\ldots,\Xi_j]
  =\mathrm D^j\Phi_i(\vecop X)
     [\vecop\Xi_1,\ldots,\vecop\Xi_j].
\end{equation*}
\end{corollary}

\begin{proof}[Proof of \cref{cor:derivatives}]
Equation \eqref{eq:exact} is an identity on the whole Euclidean space and
$\vecop$ is linear. Differentiate the identity $j$ times. The positional
vectors $p_i$ are fixed parameters.
\end{proof}

\begin{corollary}[Density transfer principle]
\label[corollary]{cor:density-transfer}
Let $\mathcal F$ be a class of maps $\R^{d\times n}\to\R^{d\times n}$ equipped with a
topology (e.g.\ induced by a metric or by seminorms). If
$\{X\mapsto\boldsymbol\Phi(\vecop X):\boldsymbol\Phi\in\cS_{n,d}(\sigma)\}\subseteq\mathcal F$ is dense in $\mathcal F$,
then
$\cT^{\mathrm{PE}}_{n,d\mathcolor{black}{,\mathbf M}}(\sigma)\cap\mathcal F$
is dense in $\mathcal F$ in that topology.
\end{corollary}

\begin{proof}[Proof of \cref{cor:density-transfer}]
By \cref{thm:compiler}, the dense shallow-network subclass is contained in
$\cT^{\mathrm{PE}}_{n,d\mathcolor{black}{,\mathbf M}}(\sigma)\cap\mathcal F$.
\end{proof}

\begin{VRevisionBlackBlock}
\begin{remark}[Linear attention]
\label[remark]{rem:linear-attention}
{
Other formulations of attention are possible, including linear
attention~\cite{katharopoulos2020linear}. We believe that our framework can
be extended to this setting and leave the extension for future work.
\par}
\end{remark}
\end{VRevisionBlackBlock}

\subsection{Proofs for Section~\ref{sec:hornik}: Universal Approximation Theorems}
\label{app:proofs-hornik}

In this subsection we prove the universal approximation theorems in \cref{sec:hornik}.
\textcolor{black}{In this subsection, take $\mathbf J=\mathbf M$, so $P_{i}$ selects all visible tokens, indexed by $M_{i}$.
We proceed as follows.}

\textcolor{black}{Let $f=(f_{1},\ldots,f_{n}):\R^{d\times n}\to\R^{d\times n}$ be a target with active token dependence prescribed by $\mathbf J=\mathbf M$ (Definition~\ref{def:active-token-dependence}), so that $f_{i}(X)=f_{i}^{\sharp}(P_{i}\vecop X)$.
Recall also \eqref{eq:profile-reconstruction}.}
We first
construct an auxiliary map $\widetilde f$ whose restriction to each positional slice
recovers the corresponding component $f_i$:
\[
\widetilde f:\R^{nd}\times\R^{\mathcolor{black}{g}}\to\R^d, \quad \widetilde f(\mathcolor{black}{y},\eta):=\sum_{i=1}^n\chi_i(\eta)f_i^{\mathcolor{black}{\sharp}}(\mathcolor{black}{L}_{\mathcolor{black}{i}} \mathcolor{black}{y}),
\qquad \widetilde f(\mathcolor{black}{E}_{\mathcolor{black}{i}}^{\mathcolor{black}{\mathbf M}}\vecop X,\mathcolor{black}{\rho}_i)=f_i(X),
\]
where the smooth cutoffs $\chi_i\mathcolor{black}{\in C}_{\mathcolor{black}{c}}^{\mathcolor{black}{\infty}}(\R^{\mathcolor{black}{g}})$ have
disjoint supports and equal $1$ near $\mathcolor{black}{\rho}_i$.
For a finite Borel measure $\mu$, put
$\widetilde\mu:=\sum_{i=1}^n\mathcolor{black}{((E}_{\mathcolor{black}{i}}^{\mathcolor{black}{\mathbf M}}\mathcolor{black}{\circ\vecop)}_{\mathcolor{black}{\#}}\mathcolor{black}{\mu)\otimes}\delta_{\mathcolor{black}{\rho}_i}.$
For a shallow approximant $\Phi\in\cN_{nd+\mathcolor{black}{g},d}(\sigma)$ to $\mathcolor{black}{\widetilde f}$, set
$\Phi_i(\xi):=\Phi(\mathcolor{black}{E}_{\mathcolor{black}{i}}^{\mathcolor{black}{\mathbf M}}\xi,\mathcolor{black}{\rho}_i)$
\textcolor{black}{(see Definition}~\textcolor{black}{\ref{def:shallow} for} $\mathcolor{black}{\cN}_{\mathcolor{black}{nd+g,d}}\mathcolor{black}{(\sigma)}$).
For a compact set $K$, \textcolor{black}{denote
$\widetilde K=\bigcup_{i=1}^{n}\bigl((E_{i}^{\mathbf M}\vecop K)\times\{\rho_{i}\}\bigr)$.}
For $1\leq p<\infty$ and $\alpha\in\N_0^{nd}$ (including $\alpha=0$), whenever the derivatives exist,
\textcolor{black}{the chain rule gives the following bounds for some constants $\overline{C}_{\alpha},\overline{C}_{\alpha,p}>0$ depending only on the fixed maps $E_{i}^{\mathbf M}$ and the indicated indices.}\footnote{\textcolor{black}{For a general mask, the chain rule expresses each} $\mathcolor{black}{X}$\textcolor{black}{-derivative of the error as a linear combination of} $\mathcolor{black}{y}$\textcolor{black}{-derivatives of the same order. The constants arise when we bound this combination by the maximum of the derivative errors in the uniform estimate, or by the sum of their} $\mathcolor{black}{p}$\textcolor{black}{th powers in the weighted estimate. These are the quantities controlled by the shallow-network approximation theorem.}}

\[
 \max_i\sup_{X\in K}\bigl\|\partial_X^\alpha[\Phi_i(\vecop X)-f_i(X)]\bigr\|
 \mathcolor{black}{\leq }\overline{C}_{\mathcolor{black}{\alpha}}\max_{\mathcolor{black}{|\beta|=|\alpha|}}\sup_{\mathcolor{black}{(y,\eta)}\in\mathcolor{black}{\widetilde K}}\bigl\|\partial_{\mathcolor{black}{y}}^{\mathcolor{black}{\beta}}(\Phi-\widetilde f)(\mathcolor{black}{y},\mathcolor{black}{\eta})\bigr\|,
\]
\[
 \sum_i\int\bigl\|\partial_X^\alpha[\Phi_i(\vecop X)-f_i(X)]\bigr\|^p\,d\mu(X)
 \mathcolor{black}{\leq }\overline{C}_{\mathcolor{black}{\alpha,p}}\mathcolor{black}{\sum}_{\mathcolor{black}{|\beta|}=\mathcolor{black}{|\alpha|}}\int\bigl\|\partial_{\mathcolor{black}{y}}^{\mathcolor{black}{\beta}}(\Phi-\widetilde f)\bigr\|^p\,d\widetilde\mu.
\]
\par
\textcolor{black}{In particular, note that, in the derivative cases, approximation of all partial derivatives in} $\mathcolor{black}{(y,\eta)}$ \textcolor{black}{through order} $\mathcolor{black}{k}$\textcolor{black}{, uniformly on} $\mathcolor{black}{\widetilde K}$ \textcolor{black}{in the compact-uniform case and in} $\mathcolor{black}{L}^{\mathcolor{black}{p}}_{\mathcolor{black}{\widetilde\mu}}$ \textcolor{black}{in the weighted cases, controls the pure} $\mathcolor{black}{y}$\textcolor{black}{-derivatives on the right-hand sides above.}

Applying the corresponding classical approximation theorem from
\cite{hornik1991capabilities,pinkus1999approximation} (detailed below) to each
output coordinate of $\widetilde f$ and concatenating the resulting hidden
units gives a single vector-valued shallow network
$\Phi(\mathcolor{black}{y},\eta)=C\sigma^\bullet(\mathcolor{black}{Ay+}B\eta+b)+c$
with the displayed errors sufficiently small. The restrictions to the
positional slices satisfy
\[
\Phi_i(\xi)=\Phi(\mathcolor{black}{E}_{\mathcolor{black}{i}}^{\mathcolor{black}{\mathbf M}}\xi,\mathcolor{black}{\rho}_i)=C\sigma^\bullet(A\mathcolor{black}{E}_{\mathcolor{black}{i}}^{\mathcolor{black}{\mathbf M}}\xi+\mathcolor{black}{B\rho}_i+b)+c.
\]
Thus $\boldsymbol\Phi=(\Phi_i)_{i=1}^n$ belongs
to the shared-family class $\cS_{n,d}(\sigma)$ in \eqref{eq:mlpclass} and is realized exactly by
\cref{thm:compiler} as a transformer $T_{\boldsymbol\Phi}\mathcolor{black}{\in\cT}^{\mathcolor{black}{\mathrm{PE}}}_{\mathcolor{black}{n,d,\mathbf M}}\mathcolor{black}{(\sigma)}$. For the derivative statements, $\widetilde f$ is globally $C^k$ whenever $f$ is. 
\begin{VRevisionBlackBlock}
\textcolor{black}{Near the positional code} $\mathcolor{black}{\rho}_{\mathcolor{black}{i}}$, the cutoffs \textcolor{black}{give} $\mathcolor{black}{\widetilde f(y,\eta)=f}_i^{\mathcolor{black}{\sharp}}(\mathcolor{black}{L}_{\mathcolor{black}{i}} \mathcolor{black}{y})$, so \textcolor{black}{every derivative involving} $\mathcolor{black}{\eta}$ \textcolor{black}{vanishes there.}
{\textcolor{black}{Since} $\mathcolor{black}{P}_{\mathcolor{black}{i}}\mathcolor{black}{P}_{\mathcolor{black}{i}}^{\mathcolor{black}{\top}}\mathcolor{black}{=I}_{\mathcolor{black}{d}\,\mathcolor{black}{n}_{\mathcolor{black}{i}}}$\textcolor{black}{, we have}
$\mathcolor{black}{f}_{\mathcolor{black}{i}}^{\mathcolor{black}{\sharp}}\mathcolor{black}{=f}_{\mathcolor{black}{i}}\mathcolor{black}{\circ\vecop}^{\mathcolor{black}{-1}}\mathcolor{black}{\circ P}_{\mathcolor{black}{i}}^{\mathcolor{black}{\top}}$\textcolor{black}{. The chain rule and} $\mathcolor{black}{L}_{\mathcolor{black}{i}}\mathcolor{black}{E}_{\mathcolor{black}{i}}^{\mathcolor{black}{\mathbf M}}\mathcolor{black}{=P}_{\mathcolor{black}{i}}$
\textcolor{black}{give, for} $\mathcolor{black}{\xi=\vecop X}$, $\mathcolor{black}{1\le r\le k}$ \textcolor{black}{and} $\mathcolor{black}{v}_{\mathcolor{black}{1}}\mathcolor{black}{,\ldots,v}_{\mathcolor{black}{r}}\mathcolor{black}{\in\R}^{\mathcolor{black}{nd}}$,
\[
 \mathcolor{black}{D}_{\mathcolor{black}{y}}^{\mathcolor{black}{r}}\mathcolor{black}{\widetilde f(E}_{\mathcolor{black}{i}}^{\mathcolor{black}{\mathbf M}}\mathcolor{black}{\xi,\rho}_{\mathcolor{black}{i}}\mathcolor{black}{)[v}_{\mathcolor{black}{1}}\mathcolor{black}{,\ldots,v}_{\mathcolor{black}{r}}]
 \mathcolor{black}{=D}^{\mathcolor{black}{r}}\mathcolor{black}{(f}_{\mathcolor{black}{i}}\mathcolor{black}{\circ\vecop}^{\mathcolor{black}{-1}})(\xi\mathcolor{black}{)[P}_{\mathcolor{black}{i}}^{\mathcolor{black}{\top}} \mathcolor{black}{L}_{\mathcolor{black}{i}} \mathcolor{black}{v}_{\mathcolor{black}{1}},\mathcolor{black}{\ldots,P}_{\mathcolor{black}{i}}^{\mathcolor{black}{\top}} \mathcolor{black}{L}_{\mathcolor{black}{i}} \mathcolor{black}{v}_{\mathcolor{black}{r}}].
\]}
\textcolor{black}{By the definition of the pushforward measure} $\mathcolor{black}{\widetilde\mu}$\textcolor{black}{, these derivatives are} $\mathcolor{black}{p}$\textcolor{black}{-integrable against} $\mathcolor{black}{\widetilde\mu}$ \textcolor{black}{whenever the corresponding derivatives of} $\mathcolor{black}{f}$ \textcolor{black}{are} $\mathcolor{black}{p}$\textcolor{black}{-integrable against} $\mathcolor{black}{\mu}$.
\textcolor{black}{Thus} $\mathcolor{black}{f\in C}_{\mathcolor{black}{\mu,\mathbf M}}^{\mathcolor{black}{k,p}}$ \textcolor{black}{implies} $\mathcolor{black}{\widetilde f\in C}_{\mathcolor{black}{\widetilde\mu}}^{\mathcolor{black}{k,p}}$.
\end{VRevisionBlackBlock}

\begin{proof}[Proof of \cref{thm:hornik2}]
\textcolor{black}{For} $\mathcolor{black}{f\in C}^{\mathcolor{black}{0}}_{\mathcolor{black}{\mathbf M}}\mathcolor{black}{(K;\R}^{\mathcolor{black}{d\times n}})$\textcolor{black}{, each reduced component} $\mathcolor{black}{f}_{\mathcolor{black}{i}}^{\mathcolor{black}{\sharp}}$ \textcolor{black}{is continuous on the compact set} $\mathcolor{black}{P}_{\mathcolor{black}{i}}\mathcolor{black}{\vecop K}$\textcolor{black}{. By the Tietze extension theorem  applied coordinatewise, extend each} $\mathcolor{black}{f}_{\mathcolor{black}{i}}^{\mathcolor{black}{\sharp}}$ \textcolor{black}{continuously to} $\mathcolor{black}{\R}^{\mathcolor{black}{d}\,\mathcolor{black}{n}_{\mathcolor{black}{i}}}$\textcolor{black}{. Composing these extensions with} $\mathcolor{black}{P}_{\mathcolor{black}{i}}\mathcolor{black}{\circ\vecop}$ \textcolor{black}{gives a continuous extension of} $\mathcolor{black}{f}$ \textcolor{black}{with the prescribed token dependence, to which we apply the construction above.}

Pinkus's Theorem~3.1 \cite{pinkus1999approximation} provides the
approximation of $\widetilde f$ required in the positional-slice
construction above.
Exact realization of the resulting shared family via \cref{thm:compiler}
yields the stated transformer density.
\end{proof}

\begin{proof}[Proof of \cref{thm:hornik1}]
Hornik's Theorem~1 \cite{hornik1991capabilities} provides the
approximation of $\widetilde f$ required in the positional-slice
construction above.
Exact realization of the resulting shared family via \cref{thm:compiler}
yields the stated transformer density.
Since $\sigma$ is bounded, the shallow approximants are bounded;
exact realization preserves this property, so the resulting transformers
belong to $L_\mu^p(\R^{d\times n};\R^{d\times n})$ for every finite
measure $\mu$.
\end{proof}

\begin{proof}[Proof of \cref{thm:hornik3}]
Both conclusions of Hornik's Theorem~3 \cite{hornik1991capabilities},
applied in dimension $nd+\mathcolor{black}{g}$, provide the approximation of $\widetilde f$
required in the positional-slice construction above.
Exact realization of the resulting shared family via \cref{thm:compiler}
yields the stated transformer density.
By \cref{cor:derivatives}, realization changes neither the function nor
any derivative through order $k$.
\end{proof}

\begin{proof}[Proof of \cref{thm:hornik4}]
Hornik's Theorem~4 \cite{hornik1991capabilities}, applied in dimension
$nd+\mathcolor{black}{g}$ with the measure $\widetilde\mu$, provides the approximation of
$\widetilde f$ required in the positional-slice construction above.
Exact realization of the resulting shared family via \cref{thm:compiler}
yields the stated transformer density.
The shallow approximants and their derivatives through order $k$ are
bounded, hence integrable to the power $p$ against the finite measure.
Exact realization and \cref{cor:derivatives} preserve every term in
\eqref{eq:weighted}; in particular, every realized approximant belongs
to the displayed intersection.
\end{proof}

\subsection{Proofs for Section~\ref{sec:rates}: Rates}
\label{app:proofs-rates}

\textcolor{black}{Subsection}~\textcolor{black}{\ref{app:general-transfer-scheme} gives a general scheme for transferring}
\textcolor{black}{approximation rates using the exact realization theorem (\cref{thm:compiler}).}
\textcolor{black}{Subsection}~\textcolor{black}{\ref{app:transfer-lemmas} provides the technical lemmas used in the scheme.}
\textcolor{black}{In Subsection}~\textcolor{black}{\ref{app:individual-rate-proofs}}, \textcolor{black}{we adapt the scheme to prove each approximation bound.}

\textcolor{black}{Throughout this subsection, we use the one-hot positional encoding}
$\mathcolor{black}{\rho}_{\mathcolor{black}{i}}\mathcolor{black}{=e}_{\mathcolor{black}{i}}$ \textcolor{black}{with} $\mathcolor{black}{g=n}$ \textcolor{black}{from \cref{ex:onehot}. The mixing matrix} $\mathcolor{black}{S}$ \textcolor{black}{can be}
\textcolor{black}{any matrix supplied by this code under \cref{def:code}.}

\begin{VRevisionBlackBlock}
\subsubsection{\textcolor{black}{General transfer scheme}}
\label{app:general-transfer-scheme}

We transfer classical shallow-network approximation rates to transformers
with the fixed mask $\mathbf M$ and prescribed dependence $\mathbf J$ of
\cref{sec:rates}. The universal approximation proofs in
Appendix~\ref{app:proofs-hornik} introduce $g$ additional
input coordinates for position. Applying the source estimates in that higher dimension
could worsen the dimension-dependent rate exponents.
We therefore approximate each localized component in its reduced dimension
$d\,n_{i}$.

The argument has four steps.

{
\noindent\textbf{Step~1.} \textit{Reduce and localize the target components.}
Write $f_{i}(X)=f_{i}^{\sharp}(P_{i}\vecop X)$, where
$P_{i}:\R^{nd}\to\R^{d\,n_{i}}$ is the coordinate projection associated with $J_{i}$,
and put $R'=3R$. For each $i$, let $\overline f_{i}$ be an extension of $f_{i}^{\sharp}$
from $B_{R}^{d\,n_{i}}$ to $\R^{d\,n_{i}}$, compactly supported in $\operatorname{int} B_{2R}^{d\,n_{i}}$,
with the norm control of Remarks~\ref{rem:sobolev-extension} and~\ref{rem:barron-extension}.
Since $P_{i}(B_{R})=B_{R}^{d\,n_{i}}$, we have
\[
 \overline f_{i}(P_{i}\xi)=f_{i}^{\sharp}(P_{i}\xi)=f_{i}(\vecop^{-1}\xi),\qquad \xi\in B_{R}.
\]
The same identity holds for all derivatives available on the interior of $B_{R}$.

\noindent\textbf{Step~2.} \textit{Approximate the reduced components separately.}
The classical scalar rate estimates give scalar networks
$\psi_{j,a}$, $j=1,\ldots,n$, $a=1,\ldots,d$. To use the
exact realization theorem (\cref{thm:compiler}), we need to assemble these approximants into a single shared family $\Phi$. Since the same hidden layer and readout are applied at each output token, we must arrange for the units assigned to each approximant to contribute only at its intended output token.
In Step~3,
\cref{lem:positional-isolation} addresses this naturally via \textit{positional isolation}
for approximants with finite-difference activation functions of the form
$(\Delta_{\delta}\sigma)(u)=\sigma(u)-\sigma(u-\delta)$ (or related forms). We therefore prepare
the approximants $\phi_{j,a}$ in this form in Step~2.
\begin{itemize}
\item For the smooth Sobolev and $C^{k}$ rates,
\cref{lem:activation-differences} supplies the activation before
the scalar estimate has been applied.
\item \Cref{lem:relu-conversion} provides (asymptotic) convergence
for possibly nonsmooth activation functions.
\item The individual proofs describe the remaining cases.
\end{itemize}

Let $\kappa_{0}$ be the value given by
\cref{lem:positional-isolation} for the activation used in the scalar approximants.
We specify its value in each case below.
For sufficiently large $L_{*}q$, allocate
$\overline m\coloneqq\lfloor L_*q/(2\kappa_{0}nd)\rfloor$ source neurons to each
of the $nd$ scalar functions $\overline f_{j,a}\coloneqq(\overline f_{j})_{a}$, $j=1,\ldots,n$, $a=1,\ldots,d$.
Stacking the $d$ scalar networks $\phi_{j,a}$ ($1\leq a\leq d$) at position\footnote{For scalar networks with a common activation, stack their input weight matrices and hidden bias vectors, combine their output rows in a block-diagonal matrix, and stack their output biases into a vector. The resulting network $\phi_{j}$ has scalar entries $\phi_{j,a}$.} $j$
gives a vector-valued approximant $\phi_{j}$ with at most $d\overline m$
source neurons.
The shared network uses at most\footnote{The $nd$ scalar networks use at most $nd\overline m$ source neurons. At each output position, the $d$ scalar biases form a single vector bias, realized by one constant feature with a vector output weight. Each source neuron and each constant feature costs at most $\kappa_{0}$ original $\sigma$-units. By the definition of $\overline m$, we have $\kappa_{0}nd\overline m\leq L_{*}q/2$. The assumption $L_{*}q\geq 2\kappa_{0}nd$ also gives $\kappa_{0}n\leq L_{*}q/2$, so the total fits within $L_{*}q$.} $\kappa_{0}(nd\overline m+n)\leq L_{*}q$ hidden units, including those needed to implement one output bias vector per position.

The extension and cutoff bounds in
Remarks~\ref{rem:sobolev-extension} and~\ref{rem:barron-extension} control the sum of the
norms of $\overline f_{j}$ by the corresponding norm of the reduced components of $f$,
with constants independent of $f$ and $\mathfrak a$.
Define the sequence map $T$ by $[T(X)]_{:,j}=\phi_{j}(P_{j}\vecop X)$ for all $X\in\R^{d\times n}$ and $1\leq j\leq n$.
For example, under the assumptions of \cref{thm:sobolev-rate} and
\cref{thm:holder-rate}, respectively
(we use the ambient norm in the final bound whenever it controls the reduced target norm, as in the H\"older estimate below by \eqref{eq:reduced-holder-comparison}, and retain the reduced target norm otherwise), we obtain
\[
\begin{aligned}
 \norm{f-T}_{W^{k,p},\mathbf J}
 &=\left(\sum_{j}\norm{f_{j}^{\sharp}-\phi_{j}}_{W^{k,p}(B_{R}^{d\,n_{j}})}^{p}\right)^{1/p}
 \leq \overline{C}\sum_{j}\overline m^{-(s-k)/(d\,n_{j})}\norm{\overline f_{j}}_{W^{s,p}(B_{R'}^{d\,n_{j}})}\\
 &\leq \overline{C}(Lq)^{-(s-k)/(d\,n_{\mathbf J})}\norm{f}_{W^{s,p},\mathbf J},
\end{aligned}
\]
\[
\begin{aligned}
 \norm{f-T}_{C^k_{B_R},\mathbf J}
 &=\max_{j}\norm{f_{j}^{\sharp}-\phi_{j}}_{C^{k}_{B_{R}^{d\,n_{j}}}}
 \leq \overline{C}\sum_{j}\overline m^{-(r+\alpha-k)/(d\,n_{j})}\norm{\overline f_{j}}_{C^{r,\alpha}(\R^{d\,n_{j}})}\\
 &\leq \overline{C}(Lq)^{-(r+\alpha-k)/(d\,n_{\mathbf J})}\norm{f}_{C^{r,\alpha},\mathbf J}
 \leq \overline{C}(Lq)^{-(r+\alpha-k)/(d\,n_{\mathbf J})}\norm{f}_{C^{r,\alpha}}.
\end{aligned}
\]
Since $\overline f_{j}=f_{j}^{\sharp}$ on $B_{R}^{d\,n_{j}}$, restriction of the classical scalar rate estimates on $B_{R'}^{d\,n_{j}}$ gives the first inequalities. For the second inequality in each display, use the extension and cutoff
bounds in Remark~\ref{rem:sobolev-extension}, $d\,n_{j}\leq d\,n_{\mathbf J}$, and
the width bound\footnote{We have $L_*\geq L/(2nd)$. Indeed, $L\geq G\geq1$ and $(L-G+1)G-L=(L-G)(G-1)\geq0$, so in both cases of Definition~\ref{def:effective}, $L_{*}\geq\lfloor L/G\rfloor\geq L/(2G)\geq L/(2nd)$. Here $\lfloor x\rfloor\geq x/2$ for $x\geq1$ and $G=\lceil H_{*}/H\rceil\leq n\lceil d/t\rceil\leq nd$. Applying the same floor bound gives $\overline m\geq L_{*}q/(4\kappa_{0}nd)\geq Lq/(8\kappa_{0}n^{2}d^{2})$.}
$\overline m\geq Lq/(8\kappa_{0}n^{2}d^{2})$ whenever
$L_{*}q\geq2\kappa_{0}nd$.
Thus the width conversion changes only the constant in each scalar rate.
These constants depend only on the fixed dimensions, radius, activation,
norm indices, and source theorem, and not on $f$ or $\mathfrak a$.
The same conversion applies to all rates below.

If $L_{*}q<2\kappa_{0}nd$, take $T=0$ and, if needed, enlarge the constant using the embeddings that control the reduced error norm by the reduced source norm. For instance, in the Sobolev case, we have $\norm{f-T}_{W^{k,p},\mathbf J}=\norm{f}_{W^{k,p},\mathbf J}\leq\norm{f}_{W^{s,p},\mathbf J}$.

\noindent\textbf{Step~3.} \textit{Assemble the shared family and realize it.}
Recall the reconstruction identity $L_{i}E_{i}^{\mathbf M}=P_{i}$ from
\eqref{eq:profile-reconstruction}. The construction in
\cref{lem:positional-isolation},
with the activation conversions specified in the individual proofs,
provides shared parameters such that
{
\[
 \Phi_{i}(\xi)=C\sigma^{\bullet}(AE_{i}^{\mathbf M}\xi+B\rho_{i}+b)+c=\phi_{i}(P_{i}\xi).
\]
}
Here $\rho_{i}=e_{i}$, $B\in\R^{m\times n}$, and $m$ is
the common hidden width. By Step~2, $m\leq L_{*}q$, so \cref{thm:compiler}
realizes $T$ exactly. The identity $\Phi_{i}=\phi_{i}\circ P_{i}$ gives
$T\in\cT_{\mathfrak a,\mathbf J}(\sigma)$.
The depth is $L$, the feed-forward hidden width is $q$, the number of
heads is $H$, the head dimension is $t$, and the model width is
$2d+n+\min\{q,nd\}$.

\noindent\textbf{Step~4.} \textit{Transfer the reduced error to the ambient norm.}

For $k\in\N_{0}$ and $1\leq p<\infty$, \cref{lem:reduced-sobolev-comparison} and \eqref{eq:reduced-compact-norm} give
{\begin{equation}\label{eq:rate-transfer}
 \begin{aligned}
  \norm{f-T}_{W^{k,p}(B_R)}&\leq \overline{C}\norm{f-T}_{W^{k,p},\mathbf J},\\
  \norm{f-T}_{C^k_{B_R}}&=\norm{f-T}_{C^k_{B_R},\mathbf J}.
 \end{aligned}
\end{equation}}
}
For $p=\infty$, the ambient and reduced Sobolev norms coincide whenever the reduced norm is finite. The identities hold whenever the functions belong to the indicated spaces. Combining \eqref{eq:rate-transfer} with Step~2 gives both error bounds, with the dimension-dependent exponents governed by $d\,n_{\mathbf J}$.
This concludes the rate transfer.

\subsubsection{\textcolor{black}{Technical lemmas}}
\label{app:transfer-lemmas}

In Step~3, \cref{lem:positional-isolation} assembles the reduced
approximants into a shared family via positional isolation once their activations
are in finite-difference form. The next two lemmas give ways to obtain this form in Step~2:
\Cref{lem:activation-differences} provides a smooth nonpolynomial activation
before the scalar rate estimate is applied.
\Cref{lem:relu-conversion} provides (asymptotic) convergence
for possibly nonsmooth activation functions.

In the following lemma, retain the one-hot code $\rho_{i}=e_{i}$ of
\cref{ex:onehot}. Fix a mask $\mathbf M$ (Appendix~\ref{app:tokens-masks})
and an active token dependence pattern $\mathbf J$ with $J_{i}\subseteq M_{i}$
(\cref{def:active-token-dependence}).

\begin{notation}
For a scalar function $h:\R\to\R$, define $(\Delta_{\delta} h)(u)=h(u)-h(u-\delta)$.
\end{notation}

\begin{lemma}[Shallow network family via positional isolation]\label[lemma]{lem:positional-isolation}

{
Let $\sigma:\R\to\R$.
\begin{enumerate}[(i)]
\item Fix $\delta\in\R$ such that $\Delta_{\delta}\sigma\neq 0$.
Let $\psi_{i}:\R^{d\,n_{i}}\to\R^{d}$ be a shallow network with activation $\Delta_{\delta}\sigma$
and $m_{i}$ hidden units. There is a shared family $\boldsymbol\Phi$ of the
form \eqref{eq:mlpclass} with at most $\kappa_{0}\sum_{i}(m_{i}+1)$
hidden units, where $\kappa_{0}=2$, such that
\[
 \Phi_{i}(\xi)=C\sigma^{\bullet}(AE_{i}^{\mathbf M}\xi+B\rho_{i}+b)+c=\psi_{i}(P_{i}\xi),
 \qquad \xi\in\R^{nd},\quad i=1,\ldots,n.
\]
At each $i$, the construction uses at most $\kappa_{0}$ units per
source neuron and at most $\kappa_{0}$ units for the output bias.
For fixed $\delta,m_{1},\ldots,m_{n}$, the
parameters $A,B,b,C,c$ depend affinely on the input weights, hidden
biases, output weights, and output biases of the networks $\psi_{i}$.
If the source input weights and hidden biases are fixed,
only $C$ depends on the source output coefficients and constants, linearly.

\item If $\nu(u)=\sum_{\ell=1}^{J}\gamma_{\ell}\sigma(\alpha_{\ell} u+\beta_{\ell})$
for coefficients $\alpha_{\ell},\beta_{\ell},\gamma_{\ell}$, the conclusions of (i)
hold for activation $\Delta_{\delta}\nu\neq 0$, with $\kappa_{0}=2J$.
\end{enumerate}
}
\end{lemma}

\begin{proof}
\noindent\textit{(i)} Write the source network as
\[
 \psi_{i}(z)=\sum_{h=1}^{m_{i}}v_{i,h}(\Delta_{\delta}\sigma)(a_{i,h}z+b_{i,h})+c_{i},\qquad z\in\R^{d\,n_{i}},
\]
where $v_{i,h}\in\R^{d}$, $a_{i,h}\in\R^{1\times d\,n_{i}}$, $b_{i,h}\in\R$, and $c_{i}\in\R^{d}$.
For the constant output $c_{i}$ of $\psi_{i}$, set
$a_{i,0}=0$, $b_{i,0}=b_{0}$, and $v_{i,0}=c_{i}/(\Delta_{\delta}\sigma)(b_{0})$,
where $b_{0}$ is fixed with $(\Delta_{\delta}\sigma)(b_{0})\ne0$.
This constant unit contributes $v_{j,0}(\Delta_{\delta}\sigma)(b_{0})=c_{j}$.
With shared output bias $c=0$ and the shared parameters specified below, we have
{
\begin{equation}\label{eq:positional-isolation-identity}
 \begin{aligned}
 \psi_{j}(P_{j}\xi)&=\sum_{h=0}^{m_{j}}v_{j,h}(\Delta_{\delta}\sigma)(a_{j,h}P_{j}\xi+b_{j,h})
 =\sum_{i=1}^{n}\sum_{h=0}^{m_{i}}v_{i,h}(e_{i}^{\top}\rho_{j})\,(\Delta_{\delta}\sigma)(a_{i,h}L_{i}E_{j}^{\mathbf M}\xi+b_{i,h})\\
 &=C\sigma^{\bullet}(AE_{j}^{\mathbf M}\xi+B\rho_{j}+b)+c\eqqcolon\Phi_{j}(\xi),
 \end{aligned}
\end{equation}}
{
where we have used the following observations:
\begin{itemize}
\item For the second equality, recall from Example~\ref{ex:onehot} that $\rho_{j}=e_{j}$.
If $i\ne j$, then $e_{i}^{\top}\rho_{j}=0$, so
$v_{i,h}(e_{i}^{\top}\rho_{j})\,(\Delta_{\delta}\sigma)(a_{i,h}L_{i}E_{j}^{\mathbf M}\xi+b_{i,h})=0$.
If $i=j$, then $e_{j}^{\top}\rho_{j}=1$ and $L_{j}E_{j}^{\mathbf M}=P_{j}$, so
$v_{j,h}(e_{j}^{\top}\rho_{j})\,(\Delta_{\delta}\sigma)(a_{j,h}L_{j}E_{j}^{\mathbf M}\xi+b_{j,h})
=v_{j,h}(\Delta_{\delta}\sigma)(a_{j,h}P_{j}\xi+b_{j,h})$
(recall the reconstruction identity \eqref{eq:profile-reconstruction}).
\item For the third equality, for $1\le i\le n$ and $0\le h\le m_{i}$, let
$r_{i,h}=2\sum_{k=1}^{i-1}(m_{k}+1)+2h+1$ and define $A$ by
$A_{r_{i,h},:}=A_{r_{i,h}+1,:}=a_{i,h}L_{i}$ and $b_{r_{i,h}}=b_{r_{i,h}+1}=b_{i,h}$,
$B_{r_{i,h},:}=0$, $B_{r_{i,h}+1,:}=-\delta e_{i}^{\top}$,
$C_{:,r_{i,h}}=v_{i,h}$, and $C_{:,r_{i,h}+1}=-v_{i,h}$.
Then, we have
\[
 \begin{aligned}
 &\begin{pmatrix}C_{:,r_{i,h}}&C_{:,r_{i,h}+1}\end{pmatrix}
 \begin{pmatrix}
 \sigma\bigl(a_{i,h}L_{i}E_{j}^{\mathbf M}\xi+b_{i,h}\bigr)\\
 \sigma\bigl(a_{i,h}L_{i}E_{j}^{\mathbf M}\xi+b_{i,h}-\delta e_{i}^{\top}\rho_{j}\bigr)
 \end{pmatrix}\\
 &\qquad=v_{i,h}\Bigl[\sigma\bigl(a_{i,h}L_{i}E_{j}^{\mathbf M}\xi+b_{i,h}\bigr)
 -\sigma\bigl(a_{i,h}L_{i}E_{j}^{\mathbf M}\xi+b_{i,h}-\delta e_{i}^{\top}\rho_{j}\bigr)\Bigr]\\
 &\qquad=v_{i,h}(e_{i}^{\top}\rho_{j})\,(\Delta_{\delta}\sigma)\bigl(a_{i,h}L_{i}E_{j}^{\mathbf M}\xi+b_{i,h}\bigr).
 \end{aligned}
\]
The last equality follows from the two possible values of $e_{i}^{\top}\rho_{j}$:
when $j=i$, this value is $1$, so the difference in brackets is $\Delta_{\delta}\sigma$ evaluated
at $a_{i,h}L_{i}E_{j}^{\mathbf M}\xi+b_{i,h}$. When $j\ne i$, the value is $0$, so the two
activation values coincide and their contributions cancel (\textit{positional isolation}, a technique inspired by
\cite[proof of Lemma~4.1]{aliev2020ridge}), giving the displayed equality above.
Therefore, we have
\[
 \begin{aligned}
 C\sigma^{\bullet}(AE_{j}^{\mathbf M}\xi+B\rho_{j}+b)
 &=\sum_{k=1}^{m} C_{:,k}
 \bigl[\sigma^{\bullet}(AE_{j}^{\mathbf M}\xi+B\rho_{j}+b)\bigr]_{k}\\
 &=\sum_{i=1}^{n}\sum_{h=0}^{m_{i}}
 \begin{pmatrix}C_{:,r_{i,h}}&C_{:,r_{i,h}+1}\end{pmatrix}
 \begin{pmatrix}
 \sigma(a_{i,h}L_{i}E_{j}^{\mathbf M}\xi+b_{i,h})\\
 \sigma(a_{i,h}L_{i}E_{j}^{\mathbf M}\xi+b_{i,h}-\delta e_{i}^{\top}\rho_{j})
 \end{pmatrix}\\
 &=\sum_{i=1}^{n}\sum_{h=0}^{m_{i}}
 v_{i,h}(e_{i}^{\top}\rho_{j})\,(\Delta_{\delta}\sigma)(a_{i,h}L_{i}E_{j}^{\mathbf M}\xi+b_{i,h}),
 \end{aligned}
\]
concluding the proof of~\eqref{eq:positional-isolation-identity}.
\end{itemize}
}
Finally we note that each position $i$ contributes one pair for each of the $m_{i}$
hidden units of $\psi_{i}$ and one pair for its output bias $c_{i}$ (the term
with $h=0$). Each pair contains two $\sigma$-units, giving total width
$2\sum_{i=1}^{n}(m_{i}+1)$. Since $L_{i}$, $\delta$ and $b_{0}$ are fixed,
the displayed parameters are affine in the source parameters, and only
$C$ varies when the source input weights and hidden biases are fixed.

\noindent\textit{(ii)} Apply (i) with $\nu$ in place of $\sigma$,
using two $\nu$-units for each term of the double sum. Replace each $\nu$-unit of
preactivation $u$ and output column $v$ by $J$ units with preactivations
$\alpha_{\ell} u+\beta_{\ell}$ and output columns $\gamma_{\ell} v$. This preserves
the stated parameter dependence and gives width at most $2J\sum_{i}(m_{i}+1)$.
\end{proof}
\par

\begin{lemma}[Difference conversion for smooth activations]\label[lemma]{lem:activation-differences}
Let $\sigma:\R\to\R$ be continuous and nonpolynomial.
For some $\delta\in\R$, $\Delta_{\delta}\sigma$ is nonpolynomial. We have
$\Delta_{\delta}\sigma\in C^{k}$ whenever $\sigma\in C^{k}$, including for
$k=\infty$.
\end{lemma}

\begin{proof}
{
Suppose, for contradiction, that $\Delta_{\delta}\sigma(u)=\sigma(u)-\sigma(u-\delta)$
is a polynomial in $u$ for every $\delta\in\R$. Then the forward difference
\[
 \sigma(u+\delta)-\sigma(u)=\Delta_{\delta}\sigma(u+\delta)
\]
is also a polynomial in $u$ for every $\delta$. By de Bruijn's difference
property for the class $C_{4}$ of all polynomials
\cite[p.~203]{debruijn1951differences}, we can write
\[
 \sigma=P+H,
\]
where $P$ is a polynomial and $H$ is additive, i.e., $H(x+y)=H(x)+H(y)$
for all $x,y\in\R$.

Since $H=\sigma-P$, it is continuous. Additivity gives $H(q)=qH(1)$ for
every rational $q$ \cite[Theorem~5.2.1]{kuczma2009functional}, and
continuity extends the identity to every real argument. Thus $H$ is linear,
so $\sigma=P+H$ is a polynomial, contradicting
the hypothesis. Therefore $\Delta_{\delta}\sigma$ is nonpolynomial for some
$\delta\in\R$.

If $\sigma\in C^{k}$, then for every nonnegative integer $r\le k$,
\[
 (\Delta_{\delta}\sigma)^{(r)}(u)=\sigma^{(r)}(u)-\sigma^{(r)}(u-\delta).
\]
These functions are continuous, so $\Delta_{\delta}\sigma\in C^{k}$.
}
\end{proof}
\par

\begin{lemma}[Exact and asymptotic difference conversion]\label[lemma]{lem:relu-conversion}
In (i)--(ii) below, set
$h_{0}(u)=\mathbf1_{\{u>0\}}$ and $h_{\ell}(u)=u_{+}^{\ell}$ for integers $\ell\geq1$
and fix $R_{0}>0$ and $\delta>R_{0}+1$.

{
\begin{enumerate}[(i)]
\item \emph{Exact conversion.} We have $\Delta_{\delta} h_{\ell}(u)=h_{\ell}(u)$
for all $|u|\leq R_{0}+1$ and $\Delta_{\delta} h_{\ell}\not\equiv0$.

\item \emph{Asymptotic conversion for piecewise continuous activations.}
Let $\sigma$ be continuous or piecewise continuous.
Assume $\sigma(u)/u^{\ell}\to0$ as $u\to-\infty$ and $\sigma(u)/u^{\ell}\to1$
as $u\to+\infty$. Put $\sigma_{\alpha}(u)=\alpha^{-\ell}\sigma(\alpha u)$ for
$\alpha>0$. Fix a compact $K\subset\R^{D}$ and a scalar shallow network
$\psi(x)=c+\sum_{r=1}^{m} v_{r} h_{\ell}(u_{r}(x))$, with $u_{r}(x)=a_{r}^{\top} x+b_{r}$
and $|u_{r}|\leq R_{0}$ on $K$ for every $r$. Put $c'=c+\sum_{r:a_{r}=0}v_{r} h_{\ell}(b_{r})$ and define
$\psi_{\alpha}(x)=c'+\sum_{r:a_{r}\ne0}v_{r}(\Delta_{\delta}\sigma_{\alpha})(u_{r}(x))$.
Then
\[
 \norm{\psi_{\alpha}-\psi}_{L^{2}(K)}\xrightarrow{\alpha\to\infty}0.
\]
Moreover, $\Delta_{\delta}\sigma_{\alpha}\not\equiv0$
for all sufficiently large $\alpha$.

{
\item \emph{Asymptotic conversion for activations vanishing at $-\infty$.}
Let $\sigma:\R\to\R$ be bounded and Borel measurable, with $\sigma\not\equiv0$
and $\sigma(v)\to0$ as $v\to-\infty$. Fix a compact $K\subset\R^{D}$ and a scalar
shallow network $\psi(z)=c+\sum_{r=1}^{m} c_{r}\sigma(u_{r}(z))$, where the
$u_{r}:\R^{D}\to\R$ are affine functions.
For each $\tau>0$, let $\psi_{\tau}$ be the network obtained by replacing
$\sigma$ by $\Delta_{\tau}\sigma$ in $\psi$.
Then $\Delta_{\tau}\sigma\not\equiv0$ for every $\tau>0$, and
$\psi_{\tau}\to\psi$ uniformly on $K$ as $\tau\to+\infty$.
\par}
\end{enumerate}
}
\end{lemma}

\begin{proof}
{
\noindent\textit{(i)} For $|u|\leq R_{0}+1$, we have $u-\delta\leq R_{0}+1-\delta<0$.
Thus $h_{\ell}(u-\delta)=0$ and $\Delta_{\delta} h_{\ell}(u)=h_{\ell}(u)$.
Since $h_{\ell}$ is positive on $(0,R_{0})$, the difference is nonzero.

\noindent\textit{(ii)} Pinkus \cite[p.~178]{pinkus1999approximation}
gives, by rescaling, $\sigma_{\alpha}\xrightarrow{\alpha\to\infty}h_{\ell}$
in $L^{2}(I)$ and $L^{2}(I-\delta)$, where $I=[-R_{0},R_{0}]$.
Since $h_{\ell}(u-\delta)=0$ on $I$,
the triangle inequality gives
\[
 \norm{\Delta_{\delta}\sigma_{\alpha}-h_{\ell}}_{L^{2}(I)}
 \leq \norm{\sigma_{\alpha}-h_{\ell}}_{L^{2}(I)}+\norm{\sigma_{\alpha}-h_{\ell}}_{L^{2}(I-\delta)}
 \xrightarrow{\alpha\to\infty}0.
\]
Since the pushforward of
Lebesgue measure on $K$ under $u_{r}$ has a bounded density, for each $r$ with $a_{r}\ne0$, we have
$$\norm{(\Delta_{\delta}\sigma_{\alpha}-h_{\ell})\circ u_{r}}_{L^{2}(K)}\to0.$$

Since $h_{\ell}$ is positive on $(0,R_{0})$, this
gives $\Delta_{\delta}\sigma_{\alpha}\not\equiv0$ for all sufficiently large $\alpha$.
}

{
\noindent\textit{(iii)} By compactness of $K$ and continuity of $u_{1},\ldots,u_{m}$, there is $U\in\R$
such that $u_{r}(z)\leq U$ for all $z\in K$ and $r=1,\ldots,m$.
By the definition of $\Delta_{\tau}\sigma$, for $z\in K$ we have
$\psi_{\tau}(z)-\psi(z)=-\sum_{r=1}^{m} c_{r}\sigma(u_{r}(z)-\tau)$.
Since $u_{r}(z)-\tau\leq U-\tau$, the triangle inequality gives
{\postdisplaypenalty=10000
\[
 \sup_{z\in K}|\psi_{\tau}(z)-\psi(z)|\leq\sum_{r=1}^{m} |c_{r}|\sup_{z\in K}|\sigma(u_{r}(z)-\tau)|\leq\overline C\sup_{v\leq U-\tau}|\sigma(v)|\xrightarrow{\tau\to+\infty}0,
\]
}
where $\overline C=m\max_{1\leq r\leq m}|c_{r}|$.
The limit follows from $\sigma(v)\to0$ as $v\to-\infty$.
Moreover, $\Delta_{\tau}\sigma\not\equiv0$, since otherwise $\sigma$ would be
$\tau$-periodic.\footnote{Indeed, if $\Delta_{\tau}\sigma\equiv0$
for some $\tau>0$, then $\sigma(u)=\sigma(u-k\tau)$ for every positive integer $k$.
Letting $k\to\infty$ gives $\sigma(u)=0$ for every $u$, which contradicts $\sigma\not\equiv0$.}
\par}
\end{proof}

\end{VRevisionBlackBlock}
\subsubsection{\textcolor{black}{Individual proofs}}
\label{app:individual-rate-proofs}

\textcolor{black}{In the individual proofs below we refer to Steps}~\textcolor{black}{1--4 in Subsection}~\textcolor{black}{\ref{app:general-transfer-scheme}}.

\begin{VRevisionBlackBlock}
\begin{proof}[Proof of \cref{thm:relu-sobolev-rate}]

\textcolor{black}{For the reduced dimension} $\mathcolor{black}{d}\,\mathcolor{black}{n}_{\mathcolor{black}{j}}$\textcolor{black}{, put} $\mathcolor{black}{s}_{\mathcolor{black}{j}}^{\mathcolor{black}{*}}\mathcolor{black}{=\ell+(d}\,\mathcolor{black}{n}_{\mathcolor{black}{j}}\mathcolor{black}{+1)/2}$.
\textcolor{black}{When} $\mathcolor{black}{s\leq s}_{\mathcolor{black}{j}}^{\mathcolor{black}{*}}$, Mao, Siegel, and Xu \cite[Corollary~1.3]{mao2026radon}
\textcolor{black}{give the scalar} $\mathcolor{black}{L}^{\mathcolor{black}{p}}$ \textcolor{black}{rate} $\mathcolor{black}{\overline m}^{\mathcolor{black}{-s/(d}\,\mathcolor{black}{n}_{\mathcolor{black}{j}})}$ \textcolor{black}{with activation} $\mathcolor{black}{h}_{\mathcolor{black}{\ell}}$
in \textcolor{black}{Step}~\textcolor{black}{2. When} $\mathcolor{black}{s>s}_{\mathcolor{black}{j}}^{\mathcolor{black}{*}}$\textcolor{black}{, use their uniform endpoint rate}
$\mathcolor{black}{\overline m}^{\mathcolor{black}{-s}_{\mathcolor{black}{j}}^{\mathcolor{black}{*}}\mathcolor{black}{/(d}\,\mathcolor{black}{n}_{\mathcolor{black}{j}})}$ \VRevisionPartialCite{mao2026radon}[\textcolor{black}{Corollary~1.2}]{mao2026radon}
\textcolor{black}{(it can be applied thanks to the embedding}
$\mathcolor{black}{W}^{\mathcolor{black}{s,p}}\mathcolor{black}{(B}_{\mathcolor{black}{R}'}^{\mathcolor{black}{d}\,\mathcolor{black}{n}_{\mathcolor{black}{j}}}\mathcolor{black}{)\hookrightarrow W}^{\mathcolor{black}{s}_{\mathcolor{black}{j}}^{\mathcolor{black}{*}}\mathcolor{black}{,2}}\mathcolor{black}{(B}_{\mathcolor{black}{R}'}^{\mathcolor{black}{d}\,\mathcolor{black}{n}_{\mathcolor{black}{j}}})$ \textcolor{black}{for}
$\mathcolor{black}{p\geq2}$\textcolor{black}{). Since}
$\mathcolor{black}{d}\,\mathcolor{black}{n}_{\mathcolor{black}{j}}\mathcolor{black}{\leq d}\,\mathcolor{black}{n}_{\mathcolor{black}{\mathbf J}}$ \textcolor{black}{and} $\mathcolor{black}{s\leq\ell+(d}\,\mathcolor{black}{n}_{\mathcolor{black}{\mathbf J}}\mathcolor{black}{+1)/2}$\textcolor{black}{, we have}
$\frac{\mathcolor{black}{\min\{s,s}_{\mathcolor{black}{j}}^{\mathcolor{black}{*}}\}}{\mathcolor{black}{d}\,\mathcolor{black}{n}_{\mathcolor{black}{j}}}\mathcolor{black}{\geq}\frac{\mathcolor{black}{s}}{\mathcolor{black}{d}\,\mathcolor{black}{n}_{\mathcolor{black}{\mathbf J}}}$.
\textcolor{black}{Distinguishing statements} (i) and (ii), \textcolor{black}{we have:}
\begin{enumerate}[(i)]
\item \textcolor{black}{Use} the \textcolor{black}{exact conversion of \cref{lem:relu-conversion} with}
\textcolor{black}{base activation} $\mathcolor{black}{\sigma=h}_{\mathcolor{black}{\ell}}$.

\item {
\textcolor{black}{Fix} $\mathcolor{black}{\overline m}$ \textcolor{black}{and consider a nonzero} scalar \textcolor{black}{component}
$\mathcolor{black}{\overline f}_{\mathcolor{black}{j,a}}$\textcolor{black}{. Write} $\mathcolor{black}{\gamma}_{\mathcolor{black}{j}}\mathcolor{black}{=\min\{s,s}_{\mathcolor{black}{j}}^{\mathcolor{black}{*}}\mathcolor{black}{\}/(d}\,\mathcolor{black}{n}_{\mathcolor{black}{j}})$ \textcolor{black}{and take all}
\textcolor{black}{norms on} $\mathcolor{black}{B}_{\mathcolor{black}{R}'}^{\mathcolor{black}{d}\,\mathcolor{black}{n}_{\mathcolor{black}{j}}}$.
\textcolor{black}{The scalar estimate gives a ReLU-power network} $\mathcolor{black}{\psi}_{\mathcolor{black}{j,a}}$ \textcolor{black}{with}
\[
 \norm{\mathcolor{black}{\overline f}_{\mathcolor{black}{j,a}}\mathcolor{black}{-\psi}_{\mathcolor{black}{j,a}}}_{\mathcolor{black}{L}^{\mathcolor{black}{2}}}\mathcolor{black}{\leq}\overline C\,\mathcolor{black}{\overline m}^{\mathcolor{black}{-\gamma}_{\mathcolor{black}{j}}}\norm{\mathcolor{black}{\overline f}_{\mathcolor{black}{j,a}}}_{\mathcolor{black}{W}^{\mathcolor{black}{s,2}}}.
\]
\textcolor{black}{Choose} $\mathcolor{black}{R}_{\mathcolor{black}{0}}\mathcolor{black}{>0}$ \textcolor{black}{such that} $\mathcolor{black}{\sup}_{\mathcolor{black}{z\in B}_{\mathcolor{black}{R}'}^{\mathcolor{black}{d}\,\mathcolor{black}{n}_{\mathcolor{black}{j}}}}\mathcolor{black}{|u}_{\mathcolor{black}{r}}\mathcolor{black}{(z)|\leq R}_{\mathcolor{black}{0}}$ \textcolor{black}{for}
\textcolor{black}{the preactivation} $\mathcolor{black}{u}_{\mathcolor{black}{r}}\mathcolor{black}{(z)=w}_{\mathcolor{black}{r}}^{\mathcolor{black}{\top}} \mathcolor{black}{z+b}_{\mathcolor{black}{r}}$ \textcolor{black}{of each hidden neuron} $\mathcolor{black}{r}$ in \textcolor{black}{each}
\textcolor{black}{network for a nonzero component}.
\textcolor{black}{Fix} $\mathcolor{black}{\delta>R}_{\mathcolor{black}{0}}\mathcolor{black}{+1}$\textcolor{black}{. By \cref{lem:relu-conversion}(ii),}
\textcolor{black}{the converted network} $\mathcolor{black}{\psi}_{\mathcolor{black}{j,a,\alpha}}$ \textcolor{black}{with}
\textcolor{black}{activation} $\mathcolor{black}{\Delta}_{\mathcolor{black}{\delta}}\mathcolor{black}{\sigma}_{\mathcolor{black}{\alpha}}$ \textcolor{black}{satisfies}
$\norm{\mathcolor{black}{\psi}_{\mathcolor{black}{j,a}}\mathcolor{black}{-\psi}_{\mathcolor{black}{j,a,\alpha}}}_{\mathcolor{black}{L}^{\mathcolor{black}{2}}}\mathcolor{black}{\to0}$ \textcolor{black}{as} $\mathcolor{black}{\alpha\to\infty}$\textcolor{black}{. Since there are}
\textcolor{black}{at most} $\mathcolor{black}{nd}$ \textcolor{black}{scalar networks, one sufficiently large}\footnote{\textcolor{black}{The rescaling gives}
$\mathcolor{black}{\Delta}_{\mathcolor{black}{\delta}}\mathcolor{black}{\sigma}_{\mathcolor{black}{\alpha}}\mathcolor{black}{(u)=\alpha}^{\mathcolor{black}{-\ell}}\mathcolor{black}{\Delta}_{\mathcolor{black}{\alpha\delta}}\mathcolor{black}{\sigma(\alpha u)=\alpha}^{\mathcolor{black}{-\ell}}\bigl[\mathcolor{black}{\sigma(\alpha u)-\sigma(\alpha u-\alpha\delta)}\bigr]$.
\textcolor{black}{Thus each first-difference term is a linear combination of two} $\mathcolor{black}{\sigma}$\textcolor{black}{-units.}} $\mathcolor{black}{\alpha}$ \textcolor{black}{gives}
\[
 \norm{\mathcolor{black}{\psi}_{\mathcolor{black}{j,a}}\mathcolor{black}{-\psi}_{\mathcolor{black}{j,a,\alpha}}}_{\mathcolor{black}{L}^{\mathcolor{black}{2}}}\mathcolor{black}{\leq}\overline C\,\mathcolor{black}{\overline m}^{\mathcolor{black}{-\gamma}_{\mathcolor{black}{j}}}\norm{\mathcolor{black}{\overline f}_{\mathcolor{black}{j,a}}}_{\mathcolor{black}{W}^{\mathcolor{black}{s,2}}}
\]
\textcolor{black}{for each of these networks.}
\textcolor{black}{Set} $\mathcolor{black}{\phi}_{\mathcolor{black}{j,a}}\mathcolor{black}{=\psi}_{\mathcolor{black}{j,a,\alpha}}$.
\textcolor{black}{The triangle inequality gives the bound for} $\norm{\mathcolor{black}{\overline f}_{\mathcolor{black}{j,a}}\mathcolor{black}{-\phi}_{\mathcolor{black}{j,a}}}_{\mathcolor{black}{L}^{\mathcolor{black}{2}}}$.
}
\end{enumerate}

\textcolor{black}{In both cases we have} $\mathcolor{black}{\kappa}_{\mathcolor{black}{0}}\mathcolor{black}{=2}$\textcolor{black}{, and} Steps~1--4 \textcolor{black}{yield}
the stated transformer bound.

\end{proof}
\end{VRevisionBlackBlock}

\begin{proof}[Proof of \cref{thm:relu-endpoint-uniform}]
The result \cite[Corollary~1.2]{mao2026radon} provides the scalar
shallow-network approximation bound required in Step~2. \textcolor{black}{In dimension}
$\mathcolor{black}{d}\,\mathcolor{black}{n}_{\mathcolor{black}{j}}$\textcolor{black}{, this is the uniform rate} $\mathcolor{black}{\overline m}^{\mathcolor{black}{-s}_{\mathcolor{black}{j}}^{\mathcolor{black}{*}}\mathcolor{black}{/(d}\,\mathcolor{black}{n}_{\mathcolor{black}{j}})}$
\textcolor{black}{controlled by the} $\mathcolor{black}{W}^{\mathcolor{black}{s}_{\mathcolor{black}{j}}^{\mathcolor{black}{*}}\mathcolor{black}{,2}}$ \textcolor{black}{norm, where} $\mathcolor{black}{s}_{\mathcolor{black}{j}}^{\mathcolor{black}{*}}\mathcolor{black}{=\ell+(d}\,\mathcolor{black}{n}_{\mathcolor{black}{j}}\mathcolor{black}{+1)/2}$
\textcolor{black}{(the corollary applies thanks to the embedding}
$\mathcolor{black}{W}^{\mathcolor{black}{s,2}}\mathcolor{black}{(B}_{\mathcolor{black}{R}'}^{\mathcolor{black}{d}\,\mathcolor{black}{n}_{\mathcolor{black}{j}}}\mathcolor{black}{)\hookrightarrow W}^{\mathcolor{black}{s}_{\mathcolor{black}{j}}^{\mathcolor{black}{*}}\mathcolor{black}{,2}}\mathcolor{black}{(B}_{\mathcolor{black}{R}'}^{\mathcolor{black}{d}\,\mathcolor{black}{n}_{\mathcolor{black}{j}}})$
\textcolor{black}{since} $\mathcolor{black}{s=\ell+(d}\,\mathcolor{black}{n}_{\mathcolor{black}{\mathbf J}}\mathcolor{black}{+1)/2\geq s}_{\mathcolor{black}{j}}^{\mathcolor{black}{*}}$).
\textcolor{black}{We also have}
$\mathcolor{black}{s}_{\mathcolor{black}{j}}^{\mathcolor{black}{*}}\mathcolor{black}{/(d}\,\mathcolor{black}{n}_{\mathcolor{black}{j}}\mathcolor{black}{)=1/2+(\ell+1/2)/(d}\,\mathcolor{black}{n}_{\mathcolor{black}{j}}\mathcolor{black}{)\geq s/(d}\,\mathcolor{black}{n}_{\mathcolor{black}{\mathbf J}})$.
\textcolor{black}{After the exact conversion of \cref{lem:relu-conversion}(i), apply}
\textcolor{black}{\cref{lem:positional-isolation}(i) with} $\mathcolor{black}{\kappa}_{\mathcolor{black}{0}}\mathcolor{black}{=2}$.
Applying Steps~1--4 yields the stated transformer bound.

\end{proof}

\begin{proof}[Proof of \cref{thm:sobolev-rate}]
\textcolor{black}{In Step}~\textcolor{black}{2, use a smooth nonpolynomial first difference}
$\mathcolor{black}{\Delta}_{\mathcolor{black}{\delta}}\mathcolor{black}{\sigma}$ \textcolor{black}{supplied by \cref{lem:activation-differences}.}
For sufficiently large $\overline m$, choose an integer $\kappa$ such that
$(\kappa+1)^{\mathcolor{black}{d}\,n_{\mathcolor{black}{j}}}\leq \overline m$ and $\kappa\asymp \overline m^{1/(\mathcolor{black}{d}\,n_{\mathcolor{black}{j}})}$.
As in  \cite[Theorem~4.2]{lixu2014spectral}, there is a polynomial
$P_{\kappa}$ of total degree at most $\kappa$ with
\[
 \norm{\overline f_{\mathcolor{black}{j,}a}-P_{\kappa}}_{W^{k,p}(B_{R'}^{\mathcolor{black}{d}\,\mathcolor{black}{n}_{\mathcolor{black}{j}}})}
 \leq \overline{C}\kappa^{-(s-k)}\norm{\overline f_{\mathcolor{black}{j,}a}}_{W^{s,p}(B_{R'}^{\mathcolor{black}{d}\,\mathcolor{black}{n}_{\mathcolor{black}{j}}})}.
\]
As in Ito \cite[Proposition~4 and the subsequent shift argument]{ito1993derivatives},
$P_{\kappa}$ can be approximated arbitrarily closely in $C^k(B_{R'}^{\mathcolor{black}{d}\,\mathcolor{black}{n}_{\mathcolor{black}{j}}};\R)$ by a shallow
network $\Phi_{\kappa}$ of width at most
$(\kappa+1)^{\mathcolor{black}{d}\,n_{\mathcolor{black}{j}}}\leq \overline m$ and such that
\[\norm{P_{\kappa}-\Phi_{\kappa}}_{W^{k,p}(B_{R'}^{\mathcolor{black}{d}\,\mathcolor{black}{n}_{\mathcolor{black}{j}}})}
\leq \kappa^{-(s-k)}\norm{\overline f_{\mathcolor{black}{j,}a}}_{W^{s,p}(B_{R'}^{\mathcolor{black}{d}\,\mathcolor{black}{n}_{\mathcolor{black}{j}}})}.\]
The triangle inequality gives the shallow-network bound required in Step~2.
\textcolor{black}{\Cref{lem:positional-isolation} applies with} $\mathcolor{black}{\kappa}_{\mathcolor{black}{0}}\mathcolor{black}{=2}$,
and Steps~3--4 yield the stated transformer bound.
\textcolor{black}{For the remaining widths} $\mathcolor{black}{\overline m\leq m}_{\mathcolor{black}{0}}$\textcolor{black}{, where} $\mathcolor{black}{m}_{\mathcolor{black}{0}}$ \textcolor{black}{is the threshold}
\textcolor{black}{for the polynomial construction above, we take} $\mathcolor{black}{T=0}$ \textcolor{black}{and enlarge the constant}
\textcolor{black}{using the Sobolev norm comparison in Step}~\textcolor{black}{2 and the fact that} $\mathcolor{black}{Lq}$ \textcolor{black}{is bounded}
\textcolor{black}{in this range.}
\end{proof}

\begin{proof}[Proof of \cref{thm:holder-rate}]
\textcolor{black}{In Step}~\textcolor{black}{2, use a smooth nonpolynomial first difference}
$\mathcolor{black}{\Delta}_{\mathcolor{black}{\delta}}\mathcolor{black}{\sigma}$ \textcolor{black}{supplied by \cref{lem:activation-differences}.}
As in  \cite[Lemmas~1--2]{goebbels2022multivariate},
use a common polynomial to approximate all required derivatives; the lemmas apply since $\overline f_{\mathcolor{black}{j,}a}$ has compact support in $B_{R'}^{\mathcolor{black}{d}\,\mathcolor{black}{n}_{\mathcolor{black}{j}}}$ (Step~1).
For sufficiently large $\overline m$, choose an integer $\kappa\geq k$ such that $(\kappa+1)^{\mathcolor{black}{d}\,n_{\mathcolor{black}{j}}}\leq\overline m$ and $\kappa\asymp\overline m^{1/(\mathcolor{black}{d}\,n_{\mathcolor{black}{j}})}$.
Lemma~2 gives one polynomial of degree at most $\kappa$, and Lemma~1 approximates
it and all derivatives through order $k$ arbitrarily closely using
$(\kappa+1)^{\mathcolor{black}{d}\,n_{\mathcolor{black}{j}}}\leq \overline m$ neurons.
Since $\kappa\asymp\overline m^{1/(\mathcolor{black}{d}\,n_{\mathcolor{black}{j}})}$ and $\omega_1(\partial^\beta\overline f_{\mathcolor{black}{j,}a},\mathcolor{black}{1/\kappa})_\infty\leq\mathcolor{black}{\kappa}^{\mathcolor{black}{-}\alpha}\norm{\overline f_{\mathcolor{black}{j,}a}}_{C^{r,\alpha}}$ for $|\beta|=r$, Lemma~2 gives the $C^k$ bound required in Step~2.
\textcolor{black}{\Cref{lem:positional-isolation} applies with} $\mathcolor{black}{\kappa}_{\mathcolor{black}{0}}\mathcolor{black}{=2}$,
and Steps~3--4 yield the stated transformer bound.
\textcolor{black}{For the remaining small widths} $\mathcolor{black}{\overline m}$\textcolor{black}{, we proceed as in the proof of}
\textcolor{black}{\cref{thm:sobolev-rate}.}
\end{proof}

\begin{VRevisionBlackBlock}
\begin{proof}[Proof of \cref{thm:barron-measure-rate}]
{
\textcolor{black}{We adapt Steps}~\textcolor{black}{1--4 as follows. Here}
$\mathcolor{black}{\mathbf J=\mathbf M}$\textcolor{black}{, so} $\mathcolor{black}{P}_{\mathcolor{black}{i}}$ \textcolor{black}{selects all visible tokens}
\textcolor{black}{(recall \cref{def:active-token-dependence}).}

\emph{\textcolor{black}{Step}~\textcolor{black}{1.}} \textcolor{black}{Write} $\mathcolor{black}{f}_{\mathcolor{black}{i}}\mathcolor{black}{(X)=f}_{\mathcolor{black}{i}}^{\mathcolor{black}{\sharp}}\mathcolor{black}{(P}_{\mathcolor{black}{i}}\mathcolor{black}{\vecop X)}$ \textcolor{black}{and set}
$\mathcolor{black}{\widetilde f}_{\mathcolor{black}{i}}^{\mathcolor{black}{\sharp}}\mathcolor{black}{=f}_{\mathcolor{black}{i}}^{\mathcolor{black}{\sharp}}\mathcolor{black}{-f}_{\mathcolor{black}{i}}^{\mathcolor{black}{\sharp}}\mathcolor{black}{(0)}$.
\textcolor{black}{Put} $\mu_{\mathcolor{black}{i}}\mathcolor{black}{=(P}_{\mathcolor{black}{i}}\mathcolor{black}{\circ\vecop)}_{\mathcolor{black}{\#}}\mathcolor{black}{\mu}$ \textcolor{black}{and}
$\mathcolor{black}{F}_{\mathcolor{black}{a,i}}^{\mathcolor{black}{\sharp}}\mathcolor{black}{=(P}_{\mathcolor{black}{i}}\mathcolor{black}{\circ\vecop)}_{\mathcolor{black}{\#}} \mathcolor{black}{F}_{\mathcolor{black}{a,i}}$\textcolor{black}{, so}
$\mathcolor{black}{\mu}_{\mathcolor{black}{i}}(B_R^{\mathcolor{black}{d}\,n_{\mathcolor{black}{i}}}\mathcolor{black}{)=}\mu(B_R)\mathcolor{black}{=1}$\textcolor{black}{. For} $\mathcolor{black}{z\in} B_R^{\mathcolor{black}{d}\,\mathcolor{black}{n}_{\mathcolor{black}{i}}}$, \textcolor{black}{set}
$\mathcolor{black}{X}_{\mathcolor{black}{z}}\mathcolor{black}{=\vecop}^{\mathcolor{black}{-1}}\mathcolor{black}{(P}_{\mathcolor{black}{i}}^{\mathcolor{black}{\top}} \mathcolor{black}{z)}$\textcolor{black}{. Since} $\mathcolor{black}{P}_{\mathcolor{black}{i}}\mathcolor{black}{P}_{\mathcolor{black}{i}}^{\mathcolor{black}{\top}}\mathcolor{black}{=I}_{\mathcolor{black}{d}\,\mathcolor{black}{n}_{\mathcolor{black}{i}}}$\textcolor{black}{, we have}
$\mathcolor{black}{P}_{\mathcolor{black}{i}}\mathcolor{black}{\vecop X}_{\mathcolor{black}{z}}\mathcolor{black}{=z}$ and $\norm{\mathcolor{black}{X}_{\mathcolor{black}{z}}}\mathcolor{black}{=|z|\leq R}$.
\textcolor{black}{Evaluating \eqref{eq:barron-fourier-representation} at} $\mathcolor{black}{X}_{\mathcolor{black}{z}}$ \textcolor{black}{and using}
$\mathcolor{black}{\langle\omega,X}_{\mathcolor{black}{z}}\mathcolor{black}{\rangle}_{\mathcolor{black}{\mathrm F}}\mathcolor{black}{=(P}_{\mathcolor{black}{i}}\mathcolor{black}{\vecop\omega)\cdot z}$ \textcolor{black}{gives}
\[
 \mathcolor{black}{(\widetilde f}_{\mathcolor{black}{i}}^{\mathcolor{black}{\sharp}})_{\mathcolor{black}{a}}\mathcolor{black}{(z)=f}_{\mathcolor{black}{a,i}}\mathcolor{black}{(X}_{\mathcolor{black}{z}}\mathcolor{black}{)-f}_{\mathcolor{black}{a,i}}\mathcolor{black}{(0)}
 \mathcolor{black}{=\int}_{\mathcolor{black}{\R}^{\mathcolor{black}{d\times n}}}\bigl(\mathcolor{black}{e}^{\mathcolor{black}{\mathrm i(P}_{\mathcolor{black}{i}}\mathcolor{black}{\vecop\omega)\cdot z}}\mathcolor{black}{-1}\bigr)\,\mathcolor{black}{dF}_{\mathcolor{black}{a,i}}\mathcolor{black}{(\omega)}
 \mathcolor{black}{=\int}_{\mathcolor{black}{\R}^{\mathcolor{black}{d}\,\mathcolor{black}{n}_{\mathcolor{black}{i}}}}\bigl(\mathcolor{black}{e}^{\mathcolor{black}{\mathrm i\zeta\cdot z}}\mathcolor{black}{-1}\bigr)\,\mathcolor{black}{dF}_{\mathcolor{black}{a,i}}^{\mathcolor{black}{\sharp}}\mathcolor{black}{(\zeta).}
\]
\textcolor{black}{Since the total variation measure} $\mathcolor{black}{|F}_{\mathcolor{black}{a,i}}^{\mathcolor{black}{\sharp}}\mathcolor{black}{|}$ \textcolor{black}{is bounded by}
$\mathcolor{black}{(P}_{\mathcolor{black}{i}}\mathcolor{black}{\circ\vecop)}_{\mathcolor{black}{\#}}\mathcolor{black}{|F}_{\mathcolor{black}{a,i}}\mathcolor{black}{|}$ \textcolor{black}{and} $\mathcolor{black}{|P}_{\mathcolor{black}{i}}\mathcolor{black}{\vecop\omega|\leq}\norm{\mathcolor{black}{\omega}}$\textcolor{black}{, we have}
\[
 \begin{aligned}
 \overline C_{\mathcolor{black}{a,i}}\mathcolor{black}{\coloneqq\int}_{\mathcolor{black}{\R}^{\mathcolor{black}{d}\,\mathcolor{black}{n}_{\mathcolor{black}{i}}}}\mathcolor{black}{|\zeta|}\,\mathcolor{black}{d|F}_{\mathcolor{black}{a,i}}^{\mathcolor{black}{\sharp}}\mathcolor{black}{|(\zeta)}
 &\mathcolor{black}{\leq\int}_{\mathcolor{black}{\R}^{\mathcolor{black}{d\times n}}}\mathcolor{black}{|P}_{\mathcolor{black}{i}}\mathcolor{black}{\vecop\omega|}\,\mathcolor{black}{d|F}_{\mathcolor{black}{a,i}}\mathcolor{black}{|(\omega)\leq\int}_{\mathcolor{black}{\R}^{\mathcolor{black}{d\times n}}}\norm{\mathcolor{black}{\omega}}\,\mathcolor{black}{d|F}_{\mathcolor{black}{a,i}}\mathcolor{black}{|(\omega).}
 \end{aligned}
\]
\textcolor{black}{In particular,} $\mathcolor{black}{\sum}_{\mathcolor{black}{i,a}}\overline C_{\mathcolor{black}{a,i}}\mathcolor{black}{\leq}\overline C_{\mathcolor{black}{F}}$.

\emph{\textcolor{black}{Step}~\textcolor{black}{2.}} \textcolor{black}{If} $\overline C_{\mathcolor{black}{F}}\mathcolor{black}{=0}$\textcolor{black}{, each} $\mathcolor{black}{F}_{\mathcolor{black}{a,i}}$ \textcolor{black}{is supported at the origin, so}
\textcolor{black}{\eqref{eq:barron-fourier-representation} gives} $\mathcolor{black}{f(X)=f(0)}$ \textcolor{black}{on} $\mathcolor{black}{B}_{\mathcolor{black}{R}}$.
\textcolor{black}{The constant transformer} $\mathcolor{black}{T(X)=f(0)}$ \textcolor{black}{then has zero error.}

\textcolor{black}{Assume now} $\overline C_{\mathcolor{black}{F}}\mathcolor{black}{>0}$ \textcolor{black}{and} $\mathcolor{black}{L}_{\mathcolor{black}{*}}\mathcolor{black}{q\geq4nd}$
\textcolor{black}{(the case} $\mathcolor{black}{L}_{\mathcolor{black}{*}}\mathcolor{black}{q<4nd}$ \textcolor{black}{is treated at the end of Step}~\textcolor{black}{4).}
\textcolor{black}{Use} $\mathcolor{black}{\kappa}_{\mathcolor{black}{0}}\mathcolor{black}{=2}$\textcolor{black}{, so}
$\mathcolor{black}{\overline m=\lfloor L}_{\mathcolor{black}{*}}\mathcolor{black}{q/(4nd)\rfloor\geq1}$.
\textcolor{black}{Apply} \VRevisionPartialCite{barron1993universal}[\textcolor{black}{Theorem~1}]{barron1993universal} \textcolor{black}{to each}
$\mathcolor{black}{(\widetilde f}_{\mathcolor{black}{i}}^{\mathcolor{black}{\sharp}})_{\mathcolor{black}{a}}$ \textcolor{black}{on} $\mathcolor{black}{B}_{\mathcolor{black}{R}}^{\mathcolor{black}{d}\,\mathcolor{black}{n}_{\mathcolor{black}{i}}}$ \textcolor{black}{under} $\mathcolor{black}{\mu}_{\mathcolor{black}{i}}$
\textcolor{black}{(note that the first moment in that theorem is} $\mathcolor{black}{R}\overline C_{\mathcolor{black}{a,i}}$\textcolor{black}{, since}
$\mathcolor{black}{\sup}_{\mathcolor{black}{z\in B}_{\mathcolor{black}{R}}^{\mathcolor{black}{d}\,\mathcolor{black}{n}_{\mathcolor{black}{i}}}}\mathcolor{black}{|\zeta\cdot z|=R|\zeta|}$).
Since $(\widetilde f_{i}^{\sharp})_{a}(0)=0$, the theorem gives networks with zero output bias,
$\psi_{a,i}(z)=\sum_{h=1}^{\overline m}c_{a,i,h}\sigma(u_{a,i,h}(z))$,
where $u_{a,i,h}(z)=w_{a,i,h}^{\top} z+b_{a,i,h}$, such that
\begin{equation}\label{eq:barron-scalar-estimates}
 \norm{(\widetilde f_{i}^{\sharp})_{a}-\psi_{a,i}}_{L_{\mu_{i}}^{2}}
 \leq 2R\overline C_{a,i}\overline m^{-1/2},\qquad
 \sum_{h=1}^{\overline m}|c_{a,i,h}|\leq2R\overline C_{a,i}.
\end{equation}
\par

{
{
\textcolor{black}{Let} $\mathcolor{black}{\psi}_{\mathcolor{black}{a,i,\alpha}}$ \textcolor{black}{be the network}
\textcolor{black}{obtained by replacing} $\mathcolor{black}{\sigma}$ \textcolor{black}{by} $\mathcolor{black}{\Delta}_{\mathcolor{black}{\alpha}}\mathcolor{black}{\sigma}$ \textcolor{black}{in} $\mathcolor{black}{\psi}_{\mathcolor{black}{a,i}}$.
\textcolor{black}{By \cref{lem:relu-conversion}(iii),} $\mathcolor{black}{\psi}_{\mathcolor{black}{a,i,\alpha}}\mathcolor{black}{\to\psi}_{\mathcolor{black}{a,i}}$ \textcolor{black}{uniformly}
\textcolor{black}{on} $\mathcolor{black}{B}_{\mathcolor{black}{R}}^{\mathcolor{black}{d}\,\mathcolor{black}{n}_{\mathcolor{black}{i}}}$ \textcolor{black}{as} $\mathcolor{black}{\alpha\to+\infty}$\textcolor{black}{. Since there are finitely many such}
\textcolor{black}{networks, we can choose} $\mathcolor{black}{\alpha>0}$ \textcolor{black}{so that, for every} $\mathcolor{black}{a,i}$\textcolor{black}{, the uniform error is}
\textcolor{black}{at most} $\mathcolor{black}{(2R}\sqrt{\mathcolor{black}{\overline m}})^{\mathcolor{black}{-1}}\mathcolor{black}{\sum}_{\mathcolor{black}{h=1}}^{\mathcolor{black}{\overline m}}\mathcolor{black}{|c}_{\mathcolor{black}{a,i,h}}\mathcolor{black}{|}$.
\textcolor{black}{If the coefficient sum is zero, the two networks coincide for every} $\mathcolor{black}{\alpha}$.
\textcolor{black}{Write} $\mathcolor{black}{\phi}_{\mathcolor{black}{a,i}}\mathcolor{black}{=\psi}_{\mathcolor{black}{a,i,\alpha}}$.
\textcolor{black}{Using \eqref{eq:barron-scalar-estimates} and the fact that} $\mathcolor{black}{\mu}_{\mathcolor{black}{i}}$ \textcolor{black}{is a probability measure, we obtain}
\[
 \norm{\mathcolor{black}{\phi}_{\mathcolor{black}{a,i}}\mathcolor{black}{-\psi}_{\mathcolor{black}{a,i}}}_{\mathcolor{black}{L}_{\mathcolor{black}{\mu}_{\mathcolor{black}{i}}}^{\mathcolor{black}{2}}}
 \mathcolor{black}{\leq} \frac{\mathcolor{black}{1}}{\mathcolor{black}{2R}\sqrt{\mathcolor{black}{\overline m}}}\mathcolor{black}{\sum}_{\mathcolor{black}{h=1}}^{\mathcolor{black}{\overline m}}\mathcolor{black}{|c}_{\mathcolor{black}{a,i,h}}\mathcolor{black}{|}
 \mathcolor{black}{\leq}\overline C_{\mathcolor{black}{a,i}}\mathcolor{black}{\overline m}^{\mathcolor{black}{-1/2}}.
\]
}
\textcolor{black}{By the triangle inequality,}
\[
 \norm{\mathcolor{black}{(\widetilde f}_{\mathcolor{black}{i}}^{\mathcolor{black}{\sharp}})_{\mathcolor{black}{a}}\mathcolor{black}{-\phi}_{\mathcolor{black}{a,i}}}_{\mathcolor{black}{L}_{\mathcolor{black}{\mu}_{\mathcolor{black}{i}}}^{\mathcolor{black}{2}}}\mathcolor{black}{\leq (2R+1)}\overline C_{\mathcolor{black}{a,i}}\mathcolor{black}{\overline m}^{\mathcolor{black}{-1/2}}.
\]
\par
}

\emph{\textcolor{black}{Step}~\textcolor{black}{3.}} \textcolor{black}{Stack the scalar networks as}
$\mathcolor{black}{\phi}_{\mathcolor{black}{i}}\mathcolor{black}{=(\phi}_{\mathcolor{black}{1,i}}\mathcolor{black}{,\ldots,\phi}_{\mathcolor{black}{d,i}})^{\mathcolor{black}{\top}}$.
\textcolor{black}{By \cref{lem:positional-isolation}, the shared family} $\mathcolor{black}{\boldsymbol\Phi}$ \textcolor{black}{uses at most}
$\mathcolor{black}{2}(nd\,\mathcolor{black}{\overline m+n)\leq L}_{\mathcolor{black}{*}}\mathcolor{black}{q}$ \textcolor{black}{units, and \cref{thm:compiler} realizes it as} in Step~\textcolor{black}{3 above.}
Additionally, place $f_i(0)$ in the final $d$ coordinates
of $p_i$\textcolor{black}{, so} $\mathcolor{black}{p}_{\mathcolor{black}{i}}\mathcolor{black}{=}\bigl(\mathcolor{black}{0}_{\mathcolor{black}{d}}^{\mathcolor{black}{\top}}\mathcolor{black}{,\rho}_{\mathcolor{black}{i}}^{\mathcolor{black}{\top}}\mathcolor{black}{,0}_{\mathcolor{black}{\min\{q,nd\}}}^{\mathcolor{black}{\top}}\mathcolor{black}{,f}_{\mathcolor{black}{i}}\mathcolor{black}{(0)}^{\mathcolor{black}{\top}}\bigr)^{\mathcolor{black}{\top}}$.
These coordinates are ignored by the attention and feed-forward input
matrices and pass through the residual \textcolor{black}{connections}. The resulting
transformer \textcolor{black}{belongs to} $\mathcolor{black}{\cT}_{\mathcolor{black}{\mathfrak a,\mathbf M}}\mathcolor{black}{(\sigma)}$ \textcolor{black}{and satisfies}
\[
 [T\mathcolor{black}{(X)]}_{\mathcolor{black}{:,i}}\mathcolor{black}{=\Phi}_{\mathcolor{black}{i}}\mathcolor{black}{(\vecop X)+f}_{\mathcolor{black}{i}}\mathcolor{black}{(0)=}\phi_{\mathcolor{black}{i}}\mathcolor{black}{(P}_{\mathcolor{black}{i}}\mathcolor{black}{\vecop X)+f}_{\mathcolor{black}{i}}\mathcolor{black}{(0).}
\]
\textcolor{black}{This adds} at most $nd$ nonzero entries, so the nonzero
count is at most $P_{\mathrm{nz}}(L,q)+nd$ \textcolor{black}{and the total parameter} count remains
$P_{\mathfrak a}$.

\emph{\textcolor{black}{Step}~\textcolor{black}{4.}} \textcolor{black}{Using \eqref{eq:reduced-measure-norm} and the shared width bound}
$\mathcolor{black}{\overline m\geq Lq/(16n}^{\mathcolor{black}{2}}\mathcolor{black}{d}^{\mathcolor{black}{2}})$\textcolor{black}{, we obtain}
\[
 \begin{aligned}
 \norm{\mathcolor{black}{f-}T}_{\mathcolor{black}{L}_{\mathcolor{black}{\mu}}^{\mathcolor{black}{2}}}
 &\mathcolor{black}{=}\left(\mathcolor{black}{\sum}_{\mathcolor{black}{i},a}\norm{(\mathcolor{black}{\widetilde f}_{\mathcolor{black}{i}}^{\mathcolor{black}{\sharp}})_{\mathcolor{black}{a}}\mathcolor{black}{-\phi}_{\mathcolor{black}{a},i}}_{\mathcolor{black}{L}_{\mathcolor{black}{\mu}_i}^{\mathcolor{black}{2}}}^{\mathcolor{black}{2}}\right)^{\mathcolor{black}{1/2}}
 \mathcolor{black}{\leq (2R+1)\overline m}^{\mathcolor{black}{-1/2}}\left(\mathcolor{black}{\sum}_{\mathcolor{black}{i,a}}\overline C_{\mathcolor{black}{a,i}}^{\,\mathcolor{black}{2}}\right)^{\mathcolor{black}{1/2}}\\
 &\mathcolor{black}{\leq (2R+1)\overline m}^{\mathcolor{black}{-1/2}}\mathcolor{black}{\sum}_{\mathcolor{black}{i,a}}\overline C_{\mathcolor{black}{a,i}}
 \mathcolor{black}{\leq}\overline C_{\mathcolor{black}{n,d,R}}\overline C_{\mathcolor{black}{F}}\mathcolor{black}{(Lq)}^{\mathcolor{black}{-1/2}}.
 \end{aligned}
\]

\textcolor{black}{Finally, we treat} the \textcolor{black}{case} $L_*q<\mathcolor{black}{4n}d$.
{
\textcolor{black}{Take} $\mathcolor{black}{T(X)=f(0)}$.
\textcolor{black}{Applying \eqref{eq:barron-fourier-representation} entrywise and using} $\mathcolor{black}{|e}^{\mathcolor{black}{\mathrm it}}\mathcolor{black}{-1|\leq |t|}$,
\textcolor{black}{we obtain, for} $\mathcolor{black}{X\in B}_{\mathcolor{black}{R}}$,
\[
 \norm{\mathcolor{black}{f(X)-T(X)}}\mathcolor{black}{\leq\sum}_{i\mathcolor{black}{,a}}\mathcolor{black}{\int}_{\mathcolor{black}{\R}^{\mathcolor{black}{d\times n}}}\mathcolor{black}{|\langle\omega,X\rangle}_{\mathcolor{black}{\mathrm F}}\mathcolor{black}{|}\,\mathcolor{black}{d|F}_{\mathcolor{black}{a,i}}\mathcolor{black}{|(\omega)\leq}\norm{\mathcolor{black}{X}}\,\overline C_{\mathcolor{black}{F}}\mathcolor{black}{\leq R}\overline C_{\mathcolor{black}{F}}.
\]
\textcolor{black}{Since} $\mathcolor{black}{\mu(B}_{\mathcolor{black}{R}}\mathcolor{black}{)=1}$\textcolor{black}{, it follows that} $\norm{\mathcolor{black}{f-T}}_{\mathcolor{black}{L}_{\mathcolor{black}{\mu}}^{\mathcolor{black}{2}}}\mathcolor{black}{\leq R}\overline C_{\mathcolor{black}{F}}$.}
\textcolor{black}{Since} $\mathcolor{black}{Lq\leq2nd}\,\mathcolor{black}{L}_{\mathcolor{black}{*}}\mathcolor{black}{q<8n}^{\mathcolor{black}{2}}\mathcolor{black}{d}^{\mathcolor{black}{2}}$\textcolor{black}{, enlarging}
$\overline C_{\mathcolor{black}{n,d,R}}$ \textcolor{black}{gives} the \textcolor{black}{stated rate}.
\par
}
\end{proof}
\end{VRevisionBlackBlock}

\begin{VRevisionBlackBlock}
\begin{proof}[Proof of \cref{thm:barron-rate}]

\textcolor{black}{In Step}~\textcolor{black}{1 proceed as usual. In Step}~\textcolor{black}{2, use the activation}
$\mathcolor{black}{\Delta}_{\mathcolor{black}{1}}\mathcolor{black}{\nu\ne0}$.\textcolor{black}{\footnote{\textcolor{black}{The decay bound with $\zeta>1$ gives $\nu\in L^{1}(\R)$ and hence $\Delta_{1}\nu\in L^{1}(\R)$. If $\Delta_{1}\nu=0$ almost everywhere, then $\nu$ is $1$-periodic almost everywhere. The integrals of $|\nu|$ over the intervals $[j,j+1]$, $j\in\mathbb Z$, are then all equal. Since their sum is finite, each must vanish, so $\nu=0$ almost everywhere, contrary to the hypothesis. Thus $\Delta_{1}\nu\ne0$ in $L^{1}(\R)$.}}} \textcolor{black}{The weak derivatives of} $\mathcolor{black}{\Delta}_{\mathcolor{black}{1}}\mathcolor{black}{\nu}$ \textcolor{black}{through order} $\mathcolor{black}{k}$ \textcolor{black}{retain the same}
\textcolor{black}{decay exponent. Apply} \cite[\textcolor{black}{Theorem~2}]{siegel2020activation},
\textcolor{black}{with activation} $\mathcolor{black}{\Delta}_{\mathcolor{black}{1}}\mathcolor{black}{\nu}$ \textcolor{black}{in dimension} $\mathcolor{black}{d}\,\mathcolor{black}{n}_{\mathcolor{black}{i}}$\textcolor{black}{, to obtain}
the scalar bound in Step~2 \textcolor{black}{with source norm order} $\mathcolor{black}{s=k+1}$ \textcolor{black}{and exponent} $\mathcolor{black}{\gamma}_{\mathcolor{black}{i}}\mathcolor{black}{=}\tfrac{\mathcolor{black}{1}}{\mathcolor{black}{2}}$.

\textcolor{black}{In Step}~\textcolor{black}{3}, \textcolor{black}{apply \cref{lem:positional-isolation}} with \textcolor{black}{base activation}
$\mathcolor{black}{\nu}$\textcolor{black}{, giving} $\mathcolor{black}{\kappa}_{\mathcolor{black}{0}}\mathcolor{black}{=2J}$.
\textcolor{black}{After assembling} $\mathcolor{black}{T}$ \textcolor{black}{in Step}~\textcolor{black}{3, we use} the \textcolor{black}{same estimate for all three spectral Barron rates. Let} $\mathcolor{black}{s}$ \textcolor{black}{be the order of the source norm,} $\mathcolor{black}{\gamma}_{\mathcolor{black}{i}}$ \textcolor{black}{the scalar rate exponent in dimension} $\mathcolor{black}{d}\,\mathcolor{black}{n}_{\mathcolor{black}{i}}$\textcolor{black}{, and} $\mathcolor{black}{\gamma=\min}_{\mathcolor{black}{i}}\mathcolor{black}{\gamma}_{\mathcolor{black}{i}}$\textcolor{black}{. Restricting the scalar estimates to the reduced balls and using the} width \textcolor{black}{bound,} the \textcolor{black}{extension and cutoff bound of Remark}~\textcolor{black}{\ref{rem:barron-extension}, and \eqref{eq:reduced-barron-comparison}, we obtain}
{\[
 \norm{f-T}_{W^{k,2}\mathcolor{black}{,\mathbf J}}\mathcolor{black}{\leq}\overline{C}\mathcolor{black}{\sum}_{\mathcolor{black}{i}}\mathcolor{black}{\overline m}^{\mathcolor{black}{-\gamma}_{\mathcolor{black}{i}}}\norm{\mathcolor{black}{\overline f}_{\mathcolor{black}{i}}}_{\mathcolor{black}{\mathcal B}^{\mathcolor{black}{s}}\mathcolor{black}{(\R}^{\mathcolor{black}{d}\,\mathcolor{black}{n}_{\mathcolor{black}{i}}})}\mathcolor{black}{\leq}\overline{C}\mathcolor{black}{(Lq)}^{\mathcolor{black}{-\gamma}}\norm{\mathcolor{black}{f}}_{\mathcolor{black}{\mathcal B}^{\mathcolor{black}{s}}\mathcolor{black}{(B}_{\mathcolor{black}{R}})}.
\]}
\textcolor{black}{Step}~4 \textcolor{black}{gives} the stated \textcolor{black}{ambient error} bound.

\end{proof}
\end{VRevisionBlackBlock}

\begin{VRevisionBlackBlock}
\begin{proof}[Proof of \cref{thm:sharper-barron-rate}]
Apply \cite[Theorem~5]{siegel2020activation} with activation
$\mathcolor{black}{\Delta}_{\mathcolor{black}{1}}\nu$, as in \textcolor{black}{the preceding proof, to}
\textcolor{black}{obtain the scalar bound in Step}~\textcolor{black}{2.}
\textcolor{black}{Its derivatives through order} $\mathcolor{black}{k+1}$ \textcolor{black}{retain the assumed decay, and the same}
\textcolor{black}{conversion and isolation give} $\mathcolor{black}{\kappa}_{\mathcolor{black}{0}}\mathcolor{black}{=2J}$.
\textcolor{black}{In dimension} $\mathcolor{black}{d}\,\mathcolor{black}{n}_{\mathcolor{black}{i}}$\textcolor{black}{, the source exponent is}
$\mathcolor{black}{1/2+\theta/((2+\theta)(d}\,\mathcolor{black}{n}_{\mathcolor{black}{i}}\mathcolor{black}{+1))}$\textcolor{black}{, at least the stated exponent with} $\mathcolor{black}{d}\,\mathcolor{black}{n}_{\mathcolor{black}{\mathbf J}}$.
\textcolor{black}{The estimate in the proof of \cref{thm:barron-rate}, with} $\mathcolor{black}{s=k+1+\varepsilon}$, gives the \textcolor{black}{reduced error} bound\textcolor{black}{, and} Step~\textcolor{black}{4 gives} the \textcolor{black}{ambient} bound.
\end{proof}
\end{VRevisionBlackBlock}

\begin{VRevisionBlackBlock}
\begin{proof}[Proof of \cref{thm:cosine-rate}]
Apply \cite[Theorem~1]{siegel2022highorder} \textcolor{black}{with activation}
$\mathcolor{black}{\sigma(u)=\cos u}$ \textcolor{black}{to obtain} the scalar shallow-network approximation bound
required in Step~2.
\textcolor{black}{In dimension} $\mathcolor{black}{d}\,\mathcolor{black}{n}_{\mathcolor{black}{i}}$\textcolor{black}{, the rate exponent is}
$\mathcolor{black}{\gamma}_{\mathcolor{black}{i}}\mathcolor{black}{=}\tfrac{\mathcolor{black}{1}}{\mathcolor{black}{2}}\mathcolor{black}{+(s-k)/(d}\,\mathcolor{black}{n}_{\mathcolor{black}{i}}\mathcolor{black}{)\geq}\tfrac{\mathcolor{black}{1}}{\mathcolor{black}{2}}\mathcolor{black}{+(s-k)/(d}\,\mathcolor{black}{n}_{\mathcolor{black}{\mathbf J}})$.
\textcolor{black}{Thanks to the identity} $\mathcolor{black}{\cos(y)=}\tfrac{\mathcolor{black}{1}}{\mathcolor{black}{2}}\mathcolor{black}{(\Delta}_{\mathcolor{black}{\pi}}\mathcolor{black}{\cos)(y)}$\textcolor{black}{, we absorb the factor}
$\tfrac{\mathcolor{black}{1}}{\mathcolor{black}{2}}$ \textcolor{black}{into the output coefficients and apply \cref{lem:positional-isolation}(i)}
\textcolor{black}{with} $\mathcolor{black}{\delta=\pi}$ \textcolor{black}{and} $\mathcolor{black}{\kappa}_{\mathcolor{black}{0}}\mathcolor{black}{=2}$.
\textcolor{black}{The estimate in the proof of \cref{thm:barron-rate}, with} the stated $\mathcolor{black}{s}$\textcolor{black}{, gives the reduced error bound, and Step}~\textcolor{black}{4 gives the ambient} bound.
\end{proof}
\end{VRevisionBlackBlock}

\subsection{Proofs for Section~\ref{sec:lower}: Optimal Rates under Continuous Selection}
\label{app:proofs-lower}

\subsubsection{Upper bound with continuous selection}
\label{sec:selection-upper}

\textcolor{black}{In this subsubsection,} $\mathcolor{black}{\mathcal A}$ \textcolor{black}{uses the one-hot positional encoding}
\textcolor{black}{with} $\mathcolor{black}{g=n}$\textcolor{black}{, as in \cref{sec:rates}.}

\begin{proposition}[Function-value upper bound with continuous selection]
\label[proposition]{prop:continuous-upper}
Let $\sigma\in C^\infty(\R;\R)$ be nonpolynomial, let $s\geq1$ be an integer,
and let $1\mathcolor{black}{<}p<\infty$. \textcolor{black}{Assume} $\mathcolor{black}{d}\,\mathcolor{black}{n}_{\mathcolor{black}{j}}\mathcolor{black}{\geq2}$ \textcolor{black}{for every} $\mathcolor{black}{j}$.
There exists $\overline{C}>0$ such that, for every $\mathfrak a\in\mathcal A$, there is an
affine map
$\mathsf S_{\mathfrak a}:\mathcolor{black}{B}_{\mathcolor{black}{R}}^{s,p\mathcolor{black}{,\mathbf J}}\to\R^{P_{\mathfrak a}}$, continuous in $L^p$, such that
\begin{equation*}
 \sup_{f\in \mathcolor{black}{B}_{\mathcolor{black}{R}}^{s,p\mathcolor{black}{,\mathbf J}}}
 \norm{f-T_{\mathfrak a}(\mathsf S_{\mathfrak a}(f))}_{L^p}
 \leq \overline{C}(Lq)^{-s/(d\,n_{\mathcolor{black}{\mathbf J}})}.
\end{equation*}
\textcolor{black}{For every} $\mathcolor{black}{f\in B}_{\mathcolor{black}{R}}^{\mathcolor{black}{s,p,\mathbf J}}$\textcolor{black}{, the selected transformer} $\mathcolor{black}{T}_{\mathcolor{black}{\mathfrak a}}\mathcolor{black}{(\mathsf S}_{\mathcolor{black}{\mathfrak a}}\mathcolor{black}{(f))}$ \textcolor{black}{belongs to} $\mathcolor{black}{\cT}_{\mathcolor{black}{\mathfrak a,\mathbf J}}\mathcolor{black}{(\sigma)}$.
\textcolor{black}{For fixed} $\mathcolor{black}{\mathfrak a}$\textcolor{black}{, only} the feed-forward output coefficients \textcolor{black}{vary with} $f$, linearly.
Consequently, with
$\overline{C}_{n,d}$ from
\eqref{eq:budget-equivalence}, there is $\overline{C}'>0$ such
that, for every integer total parameter budget $P$ and every $\mathfrak a\in\mathcal A$
with $P_{\mathfrak a}\leq P\leq 2\overline{C}_{n,d}Lq$,
\begin{equation*}
 \sup_{f\in \mathcolor{black}{B}_{\mathcolor{black}{R}}^{s,p\mathcolor{black}{,\mathbf J}}}
 \norm{f-T_{\mathfrak a}(\mathsf S_{\mathfrak a}(f))}_{L^p}
 \leq \overline{C}'P^{-s/(d\,n_{\mathcolor{black}{\mathbf J}})}.
\end{equation*}
\end{proposition}
\begin{remark}
\label[remark]{rem:budget-window}
In \cref{prop:continuous-upper}, note that:
\begin{itemize}
\item every $\mathfrak a\in\mathcal A$ with $P/(2\overline{C}_{n,d})\leq Lq\leq P/\overline{C}_{n,d}$ satisfies $P_{\mathfrak a}\leq P\leq2\overline{C}_{n,d}Lq$. Indeed, $P_{\mathfrak a}\leq \overline{C}_{n,d}Lq\leq P$ by \eqref{eq:budget-equivalence}, and $P\leq2\overline{C}_{n,d}Lq$;
\item such architectures exist for every $P\geq P_0\coloneqq2\overline{C}_{n,d}$, for instance a single block ($L=1$, $H=H_*$). Indeed, for $P\geq2\overline{C}_{n,d}$ the interval $[P/(2\overline{C}_{n,d}),P/\overline{C}_{n,d}]$ has length at least $1$ and hence contains an integer $q$, and with $L=1$ and $H=H_*$ we have $G=1=L$, so this architecture lies in $\mathcal A$.
\end{itemize}
\end{remark}

\begin{VRevisionBlackBlock}
\begin{proof}[Proof of \cref{prop:continuous-upper}]
{
We \textcolor{black}{follow} Steps~1--4 of \textcolor{black}{Subsection}~\textcolor{black}{\ref{app:general-transfer-scheme}} with the following additions.

\textit{\textcolor{black}{Step}~\textcolor{black}{1.}} \textcolor{black}{We show that the localized reduced components used in} Step~2
\textcolor{black}{depend linearly and continuously on} $\mathcolor{black}{f}$ \textcolor{black}{in the ambient} $\mathcolor{black}{L}^{\mathcolor{black}{p}}$ \textcolor{black}{topology.}
\textcolor{black}{In particular,} we \textcolor{black}{exploit that} the \textcolor{black}{reduced Sobolev unit ball}
$B_{\mathcolor{black}{R}}^{\mathcolor{black}{s,}p\mathcolor{black}{,d}\,\mathcolor{black}{n}_{\mathcolor{black}{i}}}\mathcolor{black}{\coloneqq}\bigl\{\mathcolor{black}{g}\in W^{\mathcolor{black}{s,}p}(B_{\mathcolor{black}{R}}^{\mathcolor{black}{d}\,n_{\mathcolor{black}{i}}}\mathcolor{black}{;\R}^{\mathcolor{black}{d}}):
\norm{\mathcolor{black}{g}}_{\mathcolor{black}{W}^{\mathcolor{black}{s},p}\mathcolor{black}{(B}_{\mathcolor{black}{R}}^{\mathcolor{black}{d}\,\mathcolor{black}{n}_{\mathcolor{black}{i}}}\mathcolor{black}{;\R}^{\mathcolor{black}{d}})}\leq 1\bigr\}$
\textcolor{black}{has compact closure in} $\mathcolor{black}{L}^{\mathcolor{black}{p}}\mathcolor{black}{(B}_{\mathcolor{black}{R}}^{\mathcolor{black}{d}\,\mathcolor{black}{n}_{\mathcolor{black}{i}}}\mathcolor{black}{;\R}^{\mathcolor{black}{d}})$ \textcolor{black}{by Rellich's theorem.}
\textcolor{black}{Using this, we show that the map} $\mathcolor{black}{f\mapsto f}_{\mathcolor{black}{i}}^{\mathcolor{black}{\sharp}}$ \textcolor{black}{is linear and continuous on}
$\mathcolor{black}{B}_{\mathcolor{black}{R}}^{\mathcolor{black}{s,p,\mathbf J}}$ \textcolor{black}{from ambient to reduced} $\mathcolor{black}{L}^{\mathcolor{black}{p}}$.

\textcolor{black}{Recall the bounded and injective linear lift operator} $\mathcolor{black}{\mathcal L}_{\mathcolor{black}{i}}$
\textcolor{black}{from \cref{rem:ambient-reduced-lebesgue}(i).}
\textcolor{black}{On this compact closure,}
\textcolor{black}{the continuous injection} $\mathcolor{black}{\mathcal L}_{\mathcolor{black}{i}}$ \textcolor{black}{is a homeomorphism onto its image.}

\textcolor{black}{For} $\mathcolor{black}{f\in B}_{\mathcolor{black}{R}}^{\mathcolor{black}{s,p,\mathbf J}}$ \textcolor{black}{and each} $\mathcolor{black}{i}$\textcolor{black}{, we have}
$\norm{\mathcolor{black}{f}_{\mathcolor{black}{i}}^{\mathcolor{black}{\sharp}}}_{\mathcolor{black}{W}^{\mathcolor{black}{s,p}}\mathcolor{black}{(B}_{\mathcolor{black}{R}}^{\mathcolor{black}{d}\,\mathcolor{black}{n}_{\mathcolor{black}{i}}}\mathcolor{black}{;\R}^{\mathcolor{black}{d}})}\mathcolor{black}{\leq}\norm{f}_{W^{s,p}\mathcolor{black}{,\mathbf J}}\mathcolor{black}{\leq1}$,
\textcolor{black}{so} $\mathcolor{black}{f}_{\mathcolor{black}{i}}^{\mathcolor{black}{\sharp}}\mathcolor{black}{\in B}_{\mathcolor{black}{R}}^{\mathcolor{black}{s,p,d}\,\mathcolor{black}{n}_{\mathcolor{black}{i}}}$.
\textcolor{black}{By definition,} $\mathcolor{black}{\mathcal L}_{\mathcolor{black}{i}} \mathcolor{black}{f}_{\mathcolor{black}{i}}^{\mathcolor{black}{\sharp}}\mathcolor{black}{=f}_{\mathcolor{black}{i}}$.
\textcolor{black}{Writing} $\mathcolor{black}{\pi}_{\mathcolor{black}{i}}\mathcolor{black}{(f)=f}_{\mathcolor{black}{i}}$ for the \textcolor{black}{continuous projection onto the} $\mathcolor{black}{i}$\textcolor{black}{-th output}
\textcolor{black}{component, we have}
\[
 \mathcolor{black}{f}_{\mathcolor{black}{i}}^{\mathcolor{black}{\sharp}}\mathcolor{black}{=(\mathcal L}_{\mathcolor{black}{i}}^{\mathcolor{black}{-1}}\mathcolor{black}{\circ\pi}_{\mathcolor{black}{i}}\mathcolor{black}{)(f),}\qquad \mathcolor{black}{f\in B}_{\mathcolor{black}{R}}^{\mathcolor{black}{s,p,\mathbf J}}.
\]
\textcolor{black}{This inverse is linear}
\textcolor{black}{on the range of} $\mathcolor{black}{\mathcal L}_{\mathcolor{black}{i}}$ \textcolor{black}{and continuous on the image of the compact}
\textcolor{black}{closure, proving the claim}.

\textcolor{black}{Finally, note that the fixed} $\mathcolor{black}{L}^{\mathcolor{black}{p}}$\textcolor{black}{-bounded linear}
\textcolor{black}{extension operator from \cref{rem:sobolev-extension} and multiplication by the}
\textcolor{black}{fixed cutoff used in Step}~\textcolor{black}{1 in Subsection}~\textcolor{black}{\ref{app:general-transfer-scheme}}
\textcolor{black}{also preserve linearity and continuity.}

\textit{\textcolor{black}{Step}~\textcolor{black}{2.}} \textcolor{black}{Fix a smooth nonpolynomial difference} $\mathcolor{black}{\Delta}_{\mathcolor{black}{\delta}}\mathcolor{black}{\sigma}$
\textcolor{black}{supplied by \cref{lem:activation-differences}. Since} $\mathcolor{black}{d}\,n_{\mathcolor{black}{j}}\mathcolor{black}{\geq2}$,
\textcolor{black}{we apply} \VRevisionPartialCite{pinkus1999approximation}[\textcolor{black}{Theorem~6.8 and the following remark, pp.~176--177}]{pinkus1999approximation}
\textcolor{black}{to obtain} the \textcolor{black}{scalar} rate
$\overline m^{-s/(\mathcolor{black}{d}\,n_{\mathcolor{black}{j}})}$ with \textcolor{black}{fixed} hidden weights and biases and output
coefficients \textcolor{black}{that} depend linearly and continuously on \textcolor{black}{the localized}
\textcolor{black}{component in} $\mathcolor{black}{L}^p$.

\textit{Step~3.} \textcolor{black}{\cref{lem:positional-isolation}(i) and \cref{thm:compiler} give an}
\textcolor{black}{affine} $\mathcolor{black}{L}^{\mathcolor{black}{p}}$\textcolor{black}{-continuous selector whose transformers have the prescribed token}
\textcolor{black}{dependence} $\mathcolor{black}{\mathbf J}$.

\textit{\textcolor{black}{Step}~\textcolor{black}{4.}} \textcolor{black}{Finally}, \textcolor{black}{we obtain} the \textcolor{black}{ambient error} bound
$\overline C(Lq)^{-s/(d\,n_{\mathcolor{black}{\mathbf J}})}$ \textcolor{black}{as usual}.
\par}
\end{proof}
\end{VRevisionBlackBlock}

\subsubsection{Lower bound with continuous selection}
\label{sec:continuous-lower}

We obtain the following lower bound (cf.~\cite[Theorem~6.5, pp.~173--175]{pinkus1999approximation}).

\begin{proposition}[Lower bound with continuous selection]
\label[proposition]{prop:continuous-lower}
Let $s\geq1$ be an integer and let $1\leq p<\infty$.
There exists $c>0$ such that, for every integer total parameter budget $P\geq1$, every
$L^p$-continuous map $\mathsf S:B_{R}^{s,p,\mathbf J}\to\R^P$ and every map
$\mathsf R:\R^P\to L^p(B_R;\R^{d\times n})$ satisfy\footnote{No continuity assumption on $\mathsf R$ is needed.}
\begin{equation*}
 \sup_{f\in \mathcolor{black}{B}_{\mathcolor{black}{R}}^{s,p\mathcolor{black}{,\mathbf J}}}
 \norm{f-\mathsf R(\mathsf S(f))}_{L^p}
 \geq c P^{-s/(d\,n_{\mathcolor{black}{\mathbf J}})}.
\end{equation*}
\end{proposition}

Here $\mathsf R$ is an arbitrary reconstruction map from parameter vectors to functions in $L^p(B_R;\R^{d\times n})$. For transformers, it is the realization map of a fixed architecture, as used in the proof of \cref{thm:optimal-sobolev}.

\begin{VRevisionBlackBlock}
\begin{proof}
{
\emph{\textcolor{black}{Step}~\textcolor{black}{1. Embed a scalar target.}}
\textcolor{black}{Choose} $\mathcolor{black}{i}_{\mathcolor{black}{*}}\mathcolor{black}{\in}\operatorname*{\mathcolor{black}{arg}\,\mathcolor{black}{max}}_{\mathcolor{black}{1\leq i\leq n}}\mathcolor{black}{|J}_{\mathcolor{black}{i}}\mathcolor{black}{|}$\textcolor{black}{, so}
$\mathcolor{black}{|J}_{\mathcolor{black}{i}_{\mathcolor{black}{*}}}\mathcolor{black}{|=\max}_{\mathcolor{black}{1\leq i\leq n}}\mathcolor{black}{|J}_{\mathcolor{black}{i}}\mathcolor{black}{|=n}_{\mathcolor{black}{\mathbf J}}$ \textcolor{black}{and}
$\mathcolor{black}{d}\,\mathcolor{black}{n}_{\mathcolor{black}{i}_{\mathcolor{black}{*}}}\mathcolor{black}{=d}\,\mathcolor{black}{n}_{\mathcolor{black}{\mathbf J}}$.
\textcolor{black}{Set}\footnote{\textcolor{black}{When} $\mathcolor{black}{d}\,\mathcolor{black}{n}_{\mathcolor{black}{i}_{\mathcolor{black}{*}}}\mathcolor{black}{<nd}$\textcolor{black}{, restricting to} $\mathcolor{black}{B}_{\mathcolor{black}{R/2}}^{\mathcolor{black}{d}\,\mathcolor{black}{n}_{\mathcolor{black}{i}_{\mathcolor{black}{*}}}}$ \textcolor{black}{gives a uniform unweighted} $\mathcolor{black}{L}^{\mathcolor{black}{p}}$ \textcolor{black}{recovery bound in Step}~\textcolor{black}{2.}} $\mathcolor{black}{B}_{\mathcolor{black}{R/2}}^{\mathcolor{black}{s,p,d}\,\mathcolor{black}{n}_{\mathcolor{black}{i}_{\mathcolor{black}{*}}}}\mathcolor{black}{=\{u\in W}^{\mathcolor{black}{s,p}}\mathcolor{black}{(B}_{\mathcolor{black}{R/2}}^{\mathcolor{black}{d}\,\mathcolor{black}{n}_{\mathcolor{black}{i}_{\mathcolor{black}{*}}}}):\norm {\mathcolor{black}{u}}_{\mathcolor{black}{W}^{\mathcolor{black}{s,p}}}\mathcolor{black}{\leq1\}}$.
\textcolor{black}{By \cref{rem:sobolev-extension}, there is an} $\mathcolor{black}{L}^{\mathcolor{black}{p}}$\textcolor{black}{-bounded linear extension}
$\mathcolor{black}{E:W}^{\mathcolor{black}{s,p}}\mathcolor{black}{(B}_{\mathcolor{black}{R/2}}^{\mathcolor{black}{d}\,\mathcolor{black}{n}_{\mathcolor{black}{i}_{\mathcolor{black}{*}}}}\mathcolor{black}{)\to W}^{\mathcolor{black}{s,p}}\mathcolor{black}{(B}_{\mathcolor{black}{R}}^{\mathcolor{black}{d}\,\mathcolor{black}{n}_{\mathcolor{black}{i}_{\mathcolor{black}{*}}}})$.
\textcolor{black}{Choose} $\mathcolor{black}{\lambda>0}$ \textcolor{black}{such that}
$\norm{\mathcolor{black}{\lambda Eu}}_{\mathcolor{black}{W}^{\mathcolor{black}{s,p}}\mathcolor{black}{(B}_{\mathcolor{black}{R}}^{\mathcolor{black}{d}\,\mathcolor{black}{n}_{\mathcolor{black}{i}_{\mathcolor{black}{*}}}})}\mathcolor{black}{\leq1}$ \textcolor{black}{for every} $\mathcolor{black}{u\in B}_{\mathcolor{black}{R/2}}^{\mathcolor{black}{s,p,d}\,\mathcolor{black}{n}_{\mathcolor{black}{i}_{\mathcolor{black}{*}}}}$.
\textcolor{black}{Define}
\[
 \mathcolor{black}{I:L}^{\mathcolor{black}{p}}\mathcolor{black}{(B}_{\mathcolor{black}{R/2}}^{\mathcolor{black}{d}\,\mathcolor{black}{n}_{\mathcolor{black}{i}_{\mathcolor{black}{*}}}}\mathcolor{black}{;\R)\longrightarrow L}^{\mathcolor{black}{p}}\mathcolor{black}{(B}_{\mathcolor{black}{R}}\mathcolor{black}{;\R}^{\mathcolor{black}{d\times n}}),
 \quad \mathcolor{black}{(Iu)(X)=\lambda(Eu)(P}_{\mathcolor{black}{i}_{\mathcolor{black}{*}}}\mathcolor{black}{\vecop X)}\,\mathcolor{black}{e}_{\mathcolor{black}{1}}\mathcolor{black}{e}_{\mathcolor{black}{i}_{\mathcolor{black}{*}}}^{\mathcolor{black}{\top}}
 \quad\text{\textcolor{black}{for a.e.} }\mathcolor{black}{X\in B}_{\mathcolor{black}{R}},
\]
\textcolor{black}{where} $\mathcolor{black}{e}_{\mathcolor{black}{1}}$ \textcolor{black}{and} $\mathcolor{black}{e}_{\mathcolor{black}{i}_{\mathcolor{black}{*}}}$ \textcolor{black}{are standard basis vectors of} $\mathcolor{black}{\R}^{\mathcolor{black}{d}}$ \textcolor{black}{and} $\mathcolor{black}{\R}^{\mathcolor{black}{n}}$,
\textcolor{black}{respectively. Then} $\mathcolor{black}{I(B}_{\mathcolor{black}{R/2}}^{\mathcolor{black}{s,p,d}\,\mathcolor{black}{n}_{\mathcolor{black}{i}_{\mathcolor{black}{*}}}}\mathcolor{black}{)\subseteq B}_{\mathcolor{black}{R}}^{\mathcolor{black}{s,p,\mathbf J}}$\textcolor{black}{, and} $\mathcolor{black}{I}$ \textcolor{black}{is continuous.}

\noindent\emph{\textcolor{black}{Step}~\textcolor{black}{2. Recover the scalar function.}}
\textcolor{black}{If} $\mathcolor{black}{d}\,\mathcolor{black}{n}_{\mathcolor{black}{i}_{\mathcolor{black}{*}}}\mathcolor{black}{<nd}$\textcolor{black}{, put} $\mathcolor{black}{M=nd-d}\,\mathcolor{black}{n}_{\mathcolor{black}{i}_{\mathcolor{black}{*}}}$ \textcolor{black}{and write}
$\mathcolor{black}{\{1,\ldots,n\}\setminus J}_{\mathcolor{black}{i}_{\mathcolor{black}{*}}}\mathcolor{black}{=\{\ell}_{\mathcolor{black}{1}}\mathcolor{black}{<\cdots<\ell}_{\mathcolor{black}{M/d}}\}$.
\textcolor{black}{Let} $\mathcolor{black}{Q}_{\mathcolor{black}{i}_{\mathcolor{black}{*}}}\mathcolor{black}{:\R}^{\mathcolor{black}{nd}}\mathcolor{black}{\to\R}^{\mathcolor{black}{M}}$ \textcolor{black}{project onto the coordinates complementary to} $\mathcolor{black}{P}_{\mathcolor{black}{i}_{\mathcolor{black}{*}}}$\textcolor{black}{, i.e.,}
$\mathcolor{black}{Q}_{\mathcolor{black}{i}_{\mathcolor{black}{*}}}\mathcolor{black}{=(e}_{\mathcolor{black}{\ell}_{\mathcolor{black}{1}}}\mathcolor{black}{,\ldots,e}_{\mathcolor{black}{\ell}_{\mathcolor{black}{M/d}}})^{\mathcolor{black}{\top}}\mathcolor{black}{\otimes I}_{\mathcolor{black}{d}}$\textcolor{black}{, where} $\mathcolor{black}{e}_{\mathcolor{black}{\ell}}$ \textcolor{black}{is the} $\mathcolor{black}{\ell}$\textcolor{black}{-th standard basis vector of} $\mathcolor{black}{\R}^{\mathcolor{black}{n}}$.
\textcolor{black}{We write the ambient input in active and inactive coordinates} $\mathcolor{black}{(X}_{\mathcolor{black}{P}}\mathcolor{black}{,X}_{\mathcolor{black}{Q}})$,
\textcolor{black}{so that} $\mathcolor{black}{X=\vecop}^{\mathcolor{black}{-1}}\mathcolor{black}{(P}_{\mathcolor{black}{i}_{\mathcolor{black}{*}}}^{\mathcolor{black}{\top}} \mathcolor{black}{X}_{\mathcolor{black}{P}}\mathcolor{black}{+Q}_{\mathcolor{black}{i}_{\mathcolor{black}{*}}}^{\mathcolor{black}{\top}} \mathcolor{black}{X}_{\mathcolor{black}{Q}})$\textcolor{black}{. In these coordinates,}\footnote{\textcolor{black}{Indeed, for}
$\mathcolor{black}{X}_{\mathcolor{black}{P}}\mathcolor{black}{\in B}_{\mathcolor{black}{R/2}}^{\mathcolor{black}{d}\,\mathcolor{black}{n}_{\mathcolor{black}{i}_{\mathcolor{black}{*}}}}$, $\mathcolor{black}{X}_{\mathcolor{black}{Q}}\mathcolor{black}{\in B}_{\mathcolor{black}{R/2}}^{\mathcolor{black}{M}}$\textcolor{black}{, we have}
$\mathcolor{black}{|\vecop X|}^{\mathcolor{black}{2}}\mathcolor{black}{=|X}_{\mathcolor{black}{P}}\mathcolor{black}{|}^{\mathcolor{black}{2}}\mathcolor{black}{+|X}_{\mathcolor{black}{Q}}\mathcolor{black}{|}^{\mathcolor{black}{2}}\mathcolor{black}{\leq(R/2)}^{\mathcolor{black}{2}}\mathcolor{black}{+(R/2)}^{\mathcolor{black}{2}}\mathcolor{black}{=R}^{\mathcolor{black}{2}}\mathcolor{black}{/2<R}^{\mathcolor{black}{2}}$.}
$\mathcolor{black}{B}_{\mathcolor{black}{R/2}}^{\mathcolor{black}{d}\,\mathcolor{black}{n}_{\mathcolor{black}{i}_{\mathcolor{black}{*}}}}\mathcolor{black}{\times B}_{\mathcolor{black}{R/2}}^{\mathcolor{black}{M}}\mathcolor{black}{\subseteq B}_{\mathcolor{black}{R}}$.
\textcolor{black}{Define the bounded linear map, for} $\mathcolor{black}{X}_{\mathcolor{black}{P}}\mathcolor{black}{\in B}_{\mathcolor{black}{R/2}}^{\mathcolor{black}{d}\,\mathcolor{black}{n}_{\mathcolor{black}{i}_{\mathcolor{black}{*}}}}$,
\[
 \mathcolor{black}{A:L}^{\mathcolor{black}{p}}\mathcolor{black}{(B}_{\mathcolor{black}{R}}\mathcolor{black}{;\R}^{\mathcolor{black}{d\times n}}\mathcolor{black}{)\to L}^{\mathcolor{black}{p}}\mathcolor{black}{(B}_{\mathcolor{black}{R/2}}^{\mathcolor{black}{d}\,\mathcolor{black}{n}_{\mathcolor{black}{i}_{\mathcolor{black}{*}}}}\mathcolor{black}{;\R),}
 \quad \mathcolor{black}{(Av)(X}_{\mathcolor{black}{P}}\mathcolor{black}{)=}\frac{\mathcolor{black}{1}}{\mathcolor{black}{\lambda |B}_{\mathcolor{black}{R/2}}^{\mathcolor{black}{M}}\mathcolor{black}{|}}\mathcolor{black}{\int}_{\mathcolor{black}{B}_{\mathcolor{black}{R/2}}^{\mathcolor{black}{M}}}\mathcolor{black}{v}_{\mathcolor{black}{1,i}_{\mathcolor{black}{*}}}\mathcolor{black}{(X}_{\mathcolor{black}{P}}\mathcolor{black}{,X}_{\mathcolor{black}{Q}})\,\mathcolor{black}{dX}_{\mathcolor{black}{Q}}.
\]
\textcolor{black}{Since} $\mathcolor{black}{AIu=u}$\textcolor{black}{, we have} $\mathcolor{black}{u-Av=A(Iu-v)}$\textcolor{black}{. Applying Jensen's inequality in} $\mathcolor{black}{X}_{\mathcolor{black}{Q}}$
\textcolor{black}{and integrating in} $\mathcolor{black}{X}_{\mathcolor{black}{P}}$ \textcolor{black}{gives}
\[
 \norm{\mathcolor{black}{u-Av}}_{\mathcolor{black}{L}^{\mathcolor{black}{p}}\mathcolor{black}{(B}_{\mathcolor{black}{R/2}}^{\mathcolor{black}{d}\,\mathcolor{black}{n}_{\mathcolor{black}{i}_{\mathcolor{black}{*}}}})}^{\mathcolor{black}{p}}
 \mathcolor{black}{\leq C\int}_{\mathcolor{black}{B}_{\mathcolor{black}{R/2}}^{\mathcolor{black}{d}\,\mathcolor{black}{n}_{\mathcolor{black}{i}_{\mathcolor{black}{*}}}}\mathcolor{black}{\times B}_{\mathcolor{black}{R/2}}^{\mathcolor{black}{M}}}
 \left|\mathcolor{black}{(Iu-v)}_{\mathcolor{black}{1,i}_{\mathcolor{black}{*}}}\mathcolor{black}{(X}_{\mathcolor{black}{P}}\mathcolor{black}{,X}_{\mathcolor{black}{Q}})\right|^{\mathcolor{black}{p}}\,\mathcolor{black}{dX}_{\mathcolor{black}{P}}\,\mathcolor{black}{dX}_{\mathcolor{black}{Q}}
 \mathcolor{black}{\leq C}\norm{\mathcolor{black}{Iu-v}}_{\mathcolor{black}{L}^{\mathcolor{black}{p}}\mathcolor{black}{(B}_{\mathcolor{black}{R}})}^{\mathcolor{black}{p}}.
\]
\textcolor{black}{If} $\mathcolor{black}{d}\,\mathcolor{black}{n}_{\mathcolor{black}{i}_{\mathcolor{black}{*}}}\mathcolor{black}{=nd}$\textcolor{black}{, use} $\mathcolor{black}{Av(X}_{\mathcolor{black}{P}}\mathcolor{black}{)=\lambda}^{\mathcolor{black}{-1}}\mathcolor{black}{v}_{\mathcolor{black}{1,i}_{\mathcolor{black}{*}}}\mathcolor{black}{(\vecop}^{\mathcolor{black}{-1}}\mathcolor{black}{X}_{\mathcolor{black}{P}})$ \textcolor{black}{on} $\mathcolor{black}{B}_{\mathcolor{black}{R/2}}^{\mathcolor{black}{d}\,\mathcolor{black}{n}_{\mathcolor{black}{i}_{\mathcolor{black}{*}}}}$\textcolor{black}{, with the same conclusions.}

\noindent\emph{\textcolor{black}{Step}~\textcolor{black}{3. Apply the scalar lower bound.}}
\textcolor{black}{Apply the scalar lower bound of Pinkus}
\VRevisionPartialCite{pinkus1999approximation}[\textcolor{black}{Theorem~6.5, pp.~173--175}]{pinkus1999approximation} \textcolor{black}{in dimension}
$\mathcolor{black}{d}\,\mathcolor{black}{n}_{\mathcolor{black}{i}_{\mathcolor{black}{*}}}$ \textcolor{black}{to the continuous encoder} $\mathcolor{black}{\mathsf S\circ I}$ \textcolor{black}{and the}
\textcolor{black}{decoder} $\mathcolor{black}{A\circ\mathsf R}$\textcolor{black}{. Since} $\mathcolor{black}{AIu=u}$ \textcolor{black}{and}
$\mathcolor{black}{I(B}_{\mathcolor{black}{R/2}}^{\mathcolor{black}{s,p,d}\,\mathcolor{black}{n}_{\mathcolor{black}{i}_{\mathcolor{black}{*}}}}\mathcolor{black}{)\subseteq B}_{\mathcolor{black}{R}}^{\mathcolor{black}{s,p,\mathbf J}}$\textcolor{black}{, we obtain}
\[
 \mathcolor{black}{cP}^{\mathcolor{black}{-s/(d}\,\mathcolor{black}{n}_{\mathcolor{black}{i}_{\mathcolor{black}{*}}})}
 \mathcolor{black}{\leq\sup}_{\mathcolor{black}{u\in B}_{\mathcolor{black}{R/2}}^{\mathcolor{black}{s,p,d}\,\mathcolor{black}{n}_{\mathcolor{black}{i}_{\mathcolor{black}{*}}}}}\norm{\mathcolor{black}{u-A\mathsf R(\mathsf S(Iu))}}_{\mathcolor{black}{L}^{\mathcolor{black}{p}}\mathcolor{black}{(B}_{\mathcolor{black}{R/2}}^{\mathcolor{black}{d}\,\mathcolor{black}{n}_{\mathcolor{black}{i}_{\mathcolor{black}{*}}}})}
 \mathcolor{black}{\leq}\norm{\mathcolor{black}{A}}\mathcolor{black}{\sup}_{\mathcolor{black}{f\in B}_{\mathcolor{black}{R}}^{\mathcolor{black}{s,p,\mathbf J}}}
      \norm{\mathcolor{black}{f-\mathsf R(\mathsf S(f))}}_{\mathcolor{black}{L}^{\mathcolor{black}{p}}\mathcolor{black}{(B}_{\mathcolor{black}{R}})}.
\]
\par}
\end{proof}
\end{VRevisionBlackBlock}

\begin{proof}[Proof of \cref{thm:optimal-sobolev}]
For the upper bound, let $P\geq P_0$, take an architecture as in \cref{rem:budget-window}, and use its selector from \cref{prop:continuous-upper}. For the lower bound, fix an architecture
$\mathfrak a$ with $P_{\mathfrak a}\leq P$ and a continuous selector in
\eqref{eq:continuous-error}.\footnote{By \eqref{eq:full-parameter-count}, every architecture has \textcolor{black}{total parameter count} $P_{\mathfrak a}=w(2d+n)+L(4Htw+2qw+q+w)\geq2d+n+8$, since $w,L,H,t,q\geq1$. If, for possibly small $P$, no architecture satisfies $P_{\mathfrak a}\leq P$, then $\mathcal E_{P,\mathrm{cont}\mathcolor{black}{,\mathbf J}}^{s,p}(\sigma)=\inf\emptyset=+\infty$ and the lower bound holds trivially.} Pad the selector's parameter vector with zeros to obtain a continuous map
into $\R^P$. Apply \cref{prop:continuous-lower} with
$\mathsf R(\vartheta)=T_{\mathfrak a}(\vartheta_1,\ldots,
\vartheta_{P_{\mathfrak a}})$. The lower constant is independent of the
selector and architecture, so taking both infima gives the result.
\end{proof}

\subsection{\textcolor{black}{A simpler rate transfer for unmasked attention}}
\label{app:unmasked-rate-transfer}

\textcolor{black}{Appendix}~\textcolor{black}{\ref{app:proofs-rates} adapts classical shallow-network approximation}
\textcolor{black}{arguments to masked attention and prescribed token dependence. Transferring}
\textcolor{black}{further rates by this route may require a separate activation conversion.}
\textcolor{black}{For full attention and unrestricted targets (}$\mathcolor{black}{J}_{\mathcolor{black}{i}}\mathcolor{black}{=M}_{\mathcolor{black}{i}}\mathcolor{black}{=\{1,\ldots,n\}}$ \textcolor{black}{for every} $\mathcolor{black}{i}$),
\textcolor{black}{we give a simpler construction that uses the source activation directly.}
\textcolor{black}{We use it to supply the shallow approximants for equivariant rate transfers}
\textcolor{black}{in Appendix}~\textcolor{black}{\ref{sec:equivariant} and extend it to deep feed-forward networks}
\textcolor{black}{in Appendix}~\textcolor{black}{\ref{sec:deep}. Note that the simpler translation argument}
\textcolor{black}{below uses the full input at every output position, so it}
\textcolor{black}{can fail when a mask hides input tokens. It can also fail to enforce the prescribed token dependence, even with full attention. Appendix}~\textcolor{black}{\ref{app:proofs-rates} addresses both issues.}

The construction encodes position by translating the input within $\R^{nd}$.
\textcolor{black}{We use any positional encoding} $\mathcolor{black}{\rho}_{\mathcolor{black}{1}}\mathcolor{black}{,\ldots,\rho}_{\mathcolor{black}{n}}\mathcolor{black}{\in\R}^{\mathcolor{black}{g}}$
\textcolor{black}{and associated mixing matrix} $\mathcolor{black}{S}$ \textcolor{black}{as in \cref{def:code}.}
\textcolor{black}{It modifies the} four steps \textcolor{black}{of Appendix}~\textcolor{black}{\ref{app:proofs-rates} as follows}.

\begin{enumerate}
\item \emph{Combine the target components into one function.}\footnote{This disjoint-translation construction does not directly
cover all the density results of Appendix~\ref{app:proofs-hornik}:
for a measure $\mu$ with unbounded support, translated copies of
$\supp\mu$ need not be disjoint. The positional-slice construction
used there avoids this obstruction.}
Given $f=(f_1,\ldots,f_n)$ on $B_R$, identify $B_R$ with the ball in
$\R^{nd}$.  Choose $v=4Re_1$ (where $e_1$ is the first standard basis vector of $\R^{nd}$), set $v_i={i}v$, and put
${R'}=(4n+2)R$.  The balls $v_i+B_{2R}$ have disjoint interiors and lie in
$B_{R'}$.
Define
\[
\overline f:\R^{nd}\to\R^d,\qquad \overline f(z):=\sum_{i=1}^n\widetilde f_{i}(z-v_i),
\]
where $\widetilde f_{i}$ extends $f_i\circ\vecop^{-1}$ from $B_R$ to $\R^{nd}$,
is compactly supported in $\operatorname{int} B_{2R}$, and has the norm control of
\cref{rem:sobolev-extension,rem:barron-extension}. The translated supports are disjoint, so
\[
 \overline f(\xi+v_i)=f_i(\vecop^{-1}\xi),\qquad \xi\in B_R.
\]
\item \emph{Approximate $\overline f$ by one shallow network.}
Consider networks in $\cN_{nd,d}(\sigma)$ (\cref{def:shallow}) of width at most $L_*q$, the width budget of \cref{thm:compiler} for $\mathfrak a\in\mathcal A$. Apply the classical scalar rate estimates componentwise, allocating
${\overline m}\coloneqq\lfloor L_*q/d\rfloor$ hidden units to each of the $d$ output coordinates $\overline f_a$, $a=1,\ldots,d$.
Stacking these scalar networks\footnote{If the scalar networks are $\phi_a(z)=c_a^\top\sigma^\bullet(A_az+b_a)+c_{0,a}$, $a=1,\ldots,d$, with $A_a\in\R^{\overline m\times nd}$ and $b_a,c_a\in\R^{\overline m}$, then $\phi(z)=C\sigma^\bullet(Az+b)+c$ with $A=\operatorname{col}(A_1,\ldots,A_d)$, $b=\operatorname{col}(b_1,\ldots,b_d)$, $C=\operatorname{diag}(c_1^\top,\ldots,c_d^\top)\in\R^{d\times d\overline m}$, and $c=(c_{0,1},\ldots,c_{0,d})$, so that $\phi(z)_a=\phi_a(z)$.}
gives an approximant $\phi$ of width $m=d\overline m\leq L_*q$,
to which \cref{thm:compiler} applies.
{Here the bounds for the compactly supported extensions in
\cref{rem:sobolev-extension,rem:barron-extension} control the norm of
$\overline f$ appearing in the classical rate by the corresponding norm
of the original target $f$, with constants independent of $f$, $L$, $q$, and $H$.
For example, under the assumptions of \cref{thm:sobolev-rate} and \cref{thm:holder-rate}, respectively,
\[
\begin{aligned}
 \norm{\overline f-\phi}_{W^{k,p}(B_{R'})}
 &\leq \overline{C}{\overline m}^{-(s-k)/(nd)}\norm{\overline f}_{W^{s,p}(B_{R'})}
 \leq \overline{C}(Lq)^{-(s-k)/(nd)}\norm{f}_{W^{s,p}(B_R)},\\
 {\norm{\overline f-\phi}_{C^k_{B_{R'}}}}
 &{\leq \overline{C}\overline m^{-(r+\alpha-k)/(nd)}\norm{\overline f}_{C^{r,\alpha}}
 \leq \overline{C}(Lq)^{-(r+\alpha-k)/(nd)}\norm{f}_{C^{r,\alpha}}}.
\end{aligned}
\]
The first inequalities are the classical rates with $\overline m$ units per component. For the second, the same extension bounds give $\|\overline f\|\le \overline{C}\|f\|$, and $\mathfrak a\in\mathcal A$ implies\footnote{We have $L_*\geq L/(2nd)$.  Indeed, $L\geq G\geq1$ for $\mathfrak a\in\mathcal A$, and in both cases of \cref{def:effective}, $L_*\geq\lfloor L/G\rfloor$, since $(L-G+1)G-L=(L-G)(G-1)\geq0$ gives $L-G+1\geq L/G$.  As $\lfloor x\rfloor\geq x/2$ for $x\geq1$, it follows that $L_*\geq L/(2G)\geq L/(2nd)$, because $G=\lceil H_*/H\rceil\leq H_*=n\lceil d/t\rceil\leq nd$.  Hence, if $L_*q\geq d$, then $\overline m=\lfloor L_*q/d\rfloor\geq L_*q/(2d)\geq Lq/(4nd^2)$, using $\lfloor x\rfloor\geq x/2$ once more.} $\overline m\ge Lq/(4nd^2)$ whenever $L_*q\ge d$.
We absorb the extension constant and the width factor $(4nd^2)^\gamma$ into $\overline{C}$, where $\gamma=(s-k)/(nd)$ and $(r+\alpha-k)/(nd)$ for the two bounds, respectively. The resulting constants are independent of $f$ and $\mathfrak a$.
The same conversion applies to the other rates.
}
For small ${\overline m}$ (including $\overline m=0$, i.e.\ $L_*q<d$; hence small $Lq$), we take $T=0$ and, possibly, enlarge the constant.

\item \emph{Realize the translated evaluations with a transformer.}
Write $\phi(z)=C\sigma^\bullet(Az+b)+c$ \textcolor{black}{and set}
$\mathcolor{black}{B=(Av)\lambda}^{\mathcolor{black}{\top}}$, \textcolor{black}{where} $\mathcolor{black}{\lambda}^{\mathcolor{black}{\top}}\mathcolor{black}{\rho}_{\mathcolor{black}{i}}\mathcolor{black}{=i}$ \textcolor{black}{by (C2) of \cref{def:code}.}
Then $\mathcolor{black}{B\rho}_{\mathcolor{black}{i}}=Av_{\mathcolor{black}{i}}$ and
\[
\Phi_i(\xi):=\phi(\xi+\mathcolor{black}{v}_i)=C\sigma^\bullet(A\xi+\mathcolor{black}{B\rho}_i+b)+c.
\]
This is the shared-family form in \eqref{eq:mlpclass}
\textcolor{black}{since full attention gives} $\mathcolor{black}{E}_{\mathcolor{black}{i}}^{\mathcolor{black}{\mathbf M}}\mathcolor{black}{=I}_{\mathcolor{black}{nd}}$ \textcolor{black}{(see Lemma}~\textcolor{black}{\ref{lem:masked-recovery}(ii))}.
Since $\phi$ has at most $L_*q$ hidden units, \cref{thm:compiler}
gives $T\in\cT_{\mathfrak a\mathcolor{black}{,\mathbf J}}(\sigma)$ with
\[
 [ T(X)]_{:,i}=\phi(\vecop X+\mathcolor{black}{v}_i).
\]
The depth is $L$, the feed-forward hidden width is $q$, the number of heads is $H$, the head dimension is ${t}$, and the model
width is $2d+{g}+\min\{q,nd\}$.
\item \emph{Transfer the approximation error.}
On $\Omega=\bigcup_i(v_i+B_R)$, translation preserves the componentwise
Lebesgue $L^p$, Sobolev, and uniform derivative errors. For the transformer
$T$ constructed in Step~3, $k\in\N_0$, and $1\leq p\leq\infty$,
whenever the functions involved belong to the indicated spaces,
we have
\[
\begin{aligned}
 \norm{f-T}_{W^{k,p}(B_R)}
 &=\norm{\overline f-\phi}_{W^{k,p}(\Omega)}
 \leq\norm{\overline f-\phi}_{W^{k,p}(B_{R'})}{,}\\
 {\norm{f-T}_{C^k_{B_R}}}
 &{=\norm{\overline f-\phi}_{C^k_{\Omega}}
 \leq\norm{\overline f-\phi}_{C^k_{B_{R'}}}}.
\end{aligned}
\]
Combining these estimates with the bounds of Step~2, we obtain the required bounds.
For a finite measure $\mu$ supported on $B_{R}$,
use the sum of its translates on $\Omega$ instead of Lebesgue measure,
normalizing it when a probability measure is required.
Thus approximation of $\overline f$ gives simultaneous approximation of all $f_i$,
with dimension-dependent rate exponents governed by $nd$.
\end{enumerate}

\section{Transformers with deep feed-forward sublayers}
\label{sec:deep}
The main text treats the encoder block of \cref{def:class-pe}, whose
feed-forward sublayer has one hidden layer. This choice matches the
shallow-network approximation results used in the preceding
sections. We now use the construction of \cref{thm:compiler}
for feed-forward sublayers with several hidden layers and indicate how
approximation results for deep networks can be transferred.

\paragraph{Exact realization.}
Fix $K\geq1$ and replace the feed-forward map of \cref{def:class-pe}(ii) by a network with $K$ hidden layers of common width $q$.
For $Y\in\R^{w\times n}$, define
\[
 \FF(Y)\coloneqq B_{K+1}\,\sigma^\bullet\!\bigl(B_K\sigma^\bullet(\cdots
 B_2\,\sigma^\bullet(B_1Y+b_1\mathbf1_n^\top)+b_2\mathbf1_n^\top\cdots)+b_K\mathbf1_n^\top\bigr)+b_{K+1}\mathbf1_n^\top.
\]
Here $B_1\in\R^{q\times w}$, $B_j\in\R^{q\times q}$ for $2\leq j\leq K$, $B_{K+1}\in\R^{w\times q}$, $b_1,\ldots,b_K\in\R^q$, and $b_{K+1}\in\R^w$; for $K=1$ this is the standard sublayer. This map applies the same network with $K$ hidden layers separately to each column of $Y$. Let $\cT^{\mathrm{PE}}_{n,d,\mathrm{deep}}(\sigma)\supseteq\cT^{\mathrm{PE}}_{n,d}(\sigma)$ be the resulting class of transformers, with the union also taken over $K$, and let $\cS_{n,d,\mathrm{deep}}(\sigma)$ be the class of
deep \textcolor{black}{network families with} shared \textcolor{black}{affine positional biases, given for} $\mathcolor{black}{i=1,\ldots,n}$ \textcolor{black}{by}
\begin{equation}\label{eq:deepclass}
 \Phi_i(\xi)=C\sigma^\bullet\bigl(A^{(K)}\sigma^\bullet(\cdots
 A^{(2)}\sigma^\bullet(A^{(1)}\mathcolor{black}{E}_{\mathcolor{black}{i}}^{\mathcolor{black}{\mathbf M}}\xi+\mathcolor{black}{B\rho}_i+b^{(1)})+b^{(2)}\cdots)+b^{(K)}\bigr)+c,
\end{equation}
with $A^{(1)}\in\R^{q\times nd}$, $\mathcolor{black}{B\in\R}^{\mathcolor{black}{q\times g}}$, $b^{(1)}\in\R^q$, $A^{(j)}\in\R^{q\times q}$ and $b^{(j)}\in\R^q$ for $2\leq j\leq K$, $C\in\R^{d\times q}$, and $c\in\R^d$ shared across positions.
For $K=1$, this is the family in \eqref{eq:mlpclass} with $m=q$.

\begin{proposition}[Exact realization with deep feed-forward sublayers]
\label[proposition]{prop:compiler-deep}
Fix \textcolor{black}{$n\in\N$}, $d\geq1$, and an arbitrary activation function $\sigma:\R\to\R$. Every $\boldsymbol\Phi\in\cS_{n,d,\mathrm{deep}}(\sigma)$ \textcolor{black}{of the form \eqref{eq:deepclass} is realized} as in \eqref{eq:exact} by a \textcolor{black}{mask-compatible} transformer in $\cT^{\mathrm{PE}}_{n,d,\mathrm{deep}}(\sigma)$ with $L=1$, $n$ heads of dimension $d$, model width $2d+g+\min\{q,nd\}$, where $g$ is the dimension of the positional encoding (\cref{def:code}), and a feed-forward sublayer with $K$ hidden layers of width $q$. Its parameters depend on those of $\boldsymbol\Phi$ as in \cref{thm:compiler},
and its hidden layers $2,\ldots,K$ are those of $\boldsymbol\Phi$. \Cref{cor:derivatives,cor:density-transfer} \textcolor{black}{extend to deep shared families} and \textcolor{black}{mask-compatible deep transformers}.
\end{proposition}
\begin{proof}[Proof of \cref{prop:compiler-deep}]
The proof is the same as the base case of the proof of \cref{thm:compiler} with $L=1$ and with $(A^{(1)},\mathcolor{black}{B},b^{(1)})$ in place of $(A,\mathcolor{black}{B},b)$, so that $s=\min\{q,nd\}$, $\Gamma_{(1)}=A^{(1)}$ if $q\geq nd$, and $\Gamma_{(1)}=I_q$ if $q<nd$. We choose the feed-forward parameters as
\[
\begin{gathered}
 B_1\coloneqq\begin{pmatrix}0_{q\times d}&\mathcolor{black}{B}&\Gamma_{(1)}&0_{q\times d}\end{pmatrix},\quad b_1\coloneqq b^{(1)},\quad B_j\coloneqq A^{(j)},\quad b_j\coloneqq b^{(j)},\quad 2\leq j\leq K,\\
 B_{K+1}\coloneqq\begin{pmatrix}0_{d\times q}\\0_{g\times q}\\0_{s\times q}\\C\end{pmatrix},\quad b_{K+1}\coloneqq\begin{pmatrix}0_d\\0_g\\0_s\\c\end{pmatrix}.
\end{gathered}
\]
At token $i$, the first hidden preactivation is
$A^{(1)}\mathcolor{black}{E}_{\mathcolor{black}{i}}^{\mathcolor{black}{\mathbf M}}\vecop(X)+\mathcolor{black}{B\rho}_i+b^{(1)}$, since
$\Gamma_{(1)}M_{(1)}=A^{(1)}$.
The subsequent hidden layers coincide with those of
$\boldsymbol\Phi$. Thus the feed-forward output has
$\Phi_i(\vecop(X))$ in its final $d$ coordinates and zero elsewhere.
Since the output block is zero before this sublayer, the residual
addition followed by the readout gives $\Phi_i(\vecop(X))$.
\end{proof}
\begin{VRevisionBlackBlock}
\paragraph{Transfer of deep-network \textcolor{black}{universality.}}
\textcolor{black}{Fix a mask and consider targets compatible}
\textcolor{black}{with it (recall \cref{def:class-pe,def:active-token-dependence}). We follow the arguments of Appendix}~\textcolor{black}{\ref{app:proofs-hornik} and realize the resulting}
\textcolor{black}{shared deep NNs in a single transformer block by \cref{prop:compiler-deep}.}
\textcolor{black}{If the deep approximant} $\mathcolor{black}{\psi(y,\eta)}$ \textcolor{black}{has first affine layer} $\mathcolor{black}{A}^{\mathcolor{black}{(1)}}\mathcolor{black}{y+B\eta+b}^{\mathcolor{black}{(1)}}$\textcolor{black}{, then} $\mathcolor{black}{\Phi}_{\mathcolor{black}{i}}\mathcolor{black}{(\xi)=\psi(E}_{\mathcolor{black}{i}}^{\mathcolor{black}{\mathbf M}}\mathcolor{black}{\xi,\rho}_{\mathcolor{black}{i}})$ \textcolor{black}{has the required first preactivation} $\mathcolor{black}{A}^{\mathcolor{black}{(1)}}\mathcolor{black}{E}_{\mathcolor{black}{i}}^{\mathcolor{black}{\mathbf M}}\mathcolor{black}{\xi+B\rho}_{\mathcolor{black}{i}}\mathcolor{black}{+b}^{\mathcolor{black}{(1)}}$.
\textcolor{black}{This allows us to transfer deep NN universality} results\textcolor{black}{, for example, the compact-uniform density result} \cite[\textcolor{black}{Theorem~3.2}]{kidger2020universal}.
\end{VRevisionBlackBlock}

\paragraph{\textcolor{black}{Transfer of deep-network rates.}}
\textcolor{black}{For approximation rates on} $\mathcolor{black}{B}_{\mathcolor{black}{R}}$, $\mathcolor{black}{R>0}$\textcolor{black}{, we consider}
\textcolor{black}{unrestricted targets with full attention and follow the construction of}
\textcolor{black}{Appendix}~\textcolor{black}{\ref{app:unmasked-rate-transfer}}.
By \cref{prop:compiler-deep}, the translation \textcolor{black}{argument extends}, with a
single block, to deep feed-forward networks under the activation and norm
assumptions of the source results.\footnote{\textcolor{black}{Evaluating the deep approximant at} $\mathcolor{black}{\xi+v}_{\mathcolor{black}{i}}$ \textcolor{black}{adds} $\mathcolor{black}{A}^{\mathcolor{black}{(1)}}\mathcolor{black}{v}_{\mathcolor{black}{i}}\mathcolor{black}{=B\rho}_{\mathcolor{black}{i}}$ \textcolor{black}{to its first-layer bias, where} $\mathcolor{black}{B=(A}^{\mathcolor{black}{(1)}}\mathcolor{black}{v)\lambda}^{\mathcolor{black}{\top}}$ \textcolor{black}{as in Appendix}~\textcolor{black}{\ref{app:unmasked-rate-transfer}}.} The realization preserves the hidden
depth and width of the source network, so the approximation bounds
transfer to $\cT^{\mathrm{PE}}_{n,d,\mathrm{deep}}(\sigma)$ with the same
exponents in the width and depth of the feed-forward sublayer or in its
number of nonzero weights. Examples are the rates of
\cite{yarotsky2017error,guhring2020error,lu2021deep,siegel2023optimal,deryck2021tanh}.

\textcolor{black}{Transferring rates for a fixed mask from independently}
\textcolor{black}{chosen reduced deep NNs requires assembling them into a single shared}
\textcolor{black}{deep NN with controlled width and depth by extending the positional-isolation}
\textcolor{black}{argument in Appendix}~\textcolor{black}{\ref{app:proofs-rates}, a step we leave for future work.}
\par

\begin{VRevisionBlackBlock}
\section{\textcolor{black}{Permutation-equivariant targets}}
{
\label{sec:equivariant}
We explain how to approximate $\Gamma$-permutation-equivariant targets by transformers that
preserve their symmetry. Write $X=[x_{1},\ldots,x_{n}]$, with one token per
column. A permutation $\pi$ of the token positions is represented by a
matrix $\Pi$ so that $X\Pi=[x_{\pi(1)},\ldots,x_{\pi(n)}]$.
Let $\Gamma$ be a subgroup of the group of $n\times n$ permutation matrices.
A domain $\Omega\subseteq\R^{d\times n}$ is \textbf{$\Gamma$-invariant} if $X\Pi\in\Omega$ for all $X\in\Omega$ and $\Pi\in\Gamma$.
A target $f:\Omega\to\R^{d\times n}$ on such a domain is $\Gamma$-permutation-equivariant
if, for every $X\in\Omega$,
\[
 f(X\Pi)=f(X)\Pi,\qquad \Pi\in\Gamma.
\]
The results of \cref{sec:hornik,sec:rates}
apply to these targets, but the transformer approximants they give need
not be $\Gamma$-permutation-equivariant.
Below, we show how to construct such $\Gamma$-permutation-equivariant transformer approximants.
We proceed in two steps with the one-hot positional encoding
$\rho_{i}=e_{i}\in\R^{n}$ from \cref{ex:onehot}. We use full attention and consider
$\Gamma$-permutation-equivariant
unrestricted targets, so the active and visible token sets satisfy
$J_{i}=M_{i}=\{1,\ldots,n\}$ for $i=1,\ldots,n$.

\paragraph{Step 1.}
For the density results, we take the shallow approximant from
Appendix~\ref{app:proofs-hornik}. For the rate transfers, we use the
construction of Appendix~\ref{app:unmasked-rate-transfer}, since attention
is unmasked and we use $\Gamma$-permutation-equivariant unrestricted targets.\footnote{For the Barron rate, one can symmetrize as in \eqref{eq:symmetrized-family} the $L_{\mu_{\Gamma}}^{2}$ approximant to $f-f(0)$ from Appendix~\ref{app:proofs-rates} and then add back $f(0)$ (which is equivariant since $f(0)\Pi=f(0)$ for every $\Pi\in\Gamma$).}
Following standard approaches (e.g.,~\cite{sannai2024reynolds}), we
average the resulting shallow family $\boldsymbol\Phi$ over
$\Gamma$ to obtain the $\Gamma$-permutation-equivariant approximant
(recall that every permutation matrix $\Pi$ is invertible with inverse $\Pi^{-1}=\Pi^{\top}$)
\begin{equation}\label{eq:symmetrized-family}
 \boldsymbol\Phi_{\Gamma}(\vecop X)\coloneqq
 \frac{1}{|\Gamma|}\sum_{\Pi\in\Gamma}\boldsymbol\Phi(\vecop(X\Pi))\Pi^{-1}.
\end{equation}
{
Next, we show that the averaged family $\boldsymbol\Phi_{\Gamma}$ still has the shared weights
and affine positional biases of \eqref{eq:mlpclass}. With full attention and
one-hot encoding, the original family has the form
$\Phi_{i}(\vecop X)=C\sigma^{\bullet}(A\vecop X+Be_{i}+b)+c$ for $i=1,\ldots,n$,
with $B\in\R^{m\times n}$. Here $m$ is the common hidden width of $\boldsymbol\Phi$.
Fix $\Pi\in\Gamma$. Then $\vecop(X\Pi)=(\Pi^{\top}\otimes I_{d})\vecop X$.
Since $\Pi^{-1}e_{i}=\Pi^{\top} e_{i}=e_{\pi^{-1}(i)}$, right multiplication by $\Pi^{-1}$
places column $\pi^{-1}(i)$ at position $i$. Set $A_{\Pi}=A(\Pi^{\top}\otimes I_{d})$
and $B_{\Pi}=B\Pi^{\top}$. The $i$-th column is therefore
\[
 \bigl[\boldsymbol\Phi(\vecop(X\Pi))\Pi^{-1}\bigr]_{:,i}
 =\Phi_{\pi^{-1}(i)}(\vecop(X\Pi))
 =C\sigma^{\bullet}(A_{\Pi}\vecop X+B_{\Pi} e_{i}+b)+c.
\]
\setlength{\emergencystretch}{2em}
Enumerate $\Gamma=\{\Pi_{1},\ldots,\Pi_{r}\}$, where $r=|\Gamma|$, and set
$A_{\Gamma}=\operatorname{col}(A_{\Pi_{1}},\ldots,A_{\Pi_{r}})$,
$B_{\Gamma}=\operatorname{col}(B_{\Pi_{1}},\ldots,B_{\Pi_{r}})$, and
$b_{\Gamma}=\operatorname{col}(b,\ldots,b)$ (here $b$ is stacked $r$ times), and put $C_{\Gamma}=r^{-1}[\,C\ \cdots\ C\,]$
with $r$ copies of $C$. At each output position $j$, the $k$-th block of
$A_{\Gamma}\vecop X+B_{\Gamma} e_{j}+b_{\Gamma}$ is the preactivation vector for the
$j$-th column of $\boldsymbol\Phi(\vecop(X\Pi_{k}))\Pi_{k}^{-1}$. The activation $\sigma^{\bullet}$ acts entrywise, and
$C_{\Gamma}$ averages the readouts of the blocks. The common output bias
$c$ is unchanged by averaging. Thus
\[
 (\boldsymbol\Phi_{\Gamma})_{i}(\vecop X)
 =C_{\Gamma}\sigma^{\bullet}(A_{\Gamma}\vecop X+B_{\Gamma} e_{i}+b_{\Gamma})+c,
 \qquad i=1,\ldots,n.
\]
The averaged family has the shared form \eqref{eq:mlpclass} with at most
$|\Gamma|m$ hidden units.
\par}

Note that the same averaging leaves $f$ unchanged by its $\Gamma$-permutation equivariance.
For estimates involving classical derivatives, we assume that $f$ is
$\Gamma$-permutation-equivariant on all of $\R^{d\times n}$. For weak Sobolev estimates
on $B_{R}$, we assume equivariance Lebesgue-almost everywhere on the interior of $B_{R}$.
On $\Gamma$-invariant domains, and for $\Gamma$-invariant measures when relevant,
permutations in $\Gamma$ preserve the uniform, $L^{p}$, $C^{k}$, and Sobolev error norms
used here. The triangle inequality for any of these norms $\norm{\cdot}_{\mathcal X}$ gives
\[
 \norm{\boldsymbol\Phi_{\Gamma}\circ\vecop-f}_{\mathcal X}
 \leq\norm{\boldsymbol\Phi\circ\vecop-f}_{\mathcal X}.
\]

For an arbitrary finite Borel measure $\mu$, put
$\mu_{\Gamma}=|\Gamma|^{-1}\sum_{\Pi\in\Gamma}(X\mapsto X\Pi)_{\#}\mu$.
{
By equivariance, $f(X\Pi)\Pi^{-1}=f(X)$ for every $\Pi\in\Gamma$.
Thus $\boldsymbol\Phi_{\Gamma}(\vecop X)-f(X)$ is the average over $\Pi\in\Gamma$
of $\bigl(\boldsymbol\Phi(\vecop(X\Pi))-f(X\Pi)\bigr)\Pi^{-1}$.
For $1\leq p<\infty$, Jensen's inequality gives
\[
 \norm{\boldsymbol\Phi_{\Gamma}(\vecop X)-f(X)}_{\ell^{p}}^{p}
 \leq\frac{1}{|\Gamma|}\sum_{\Pi\in\Gamma}
 \norm{\boldsymbol\Phi(\vecop(X\Pi))-f(X\Pi)}_{\ell^{p}}^{p}.
\]
When integrated against $\mu$, each summand on the right is the integral of
$\norm{\boldsymbol\Phi(\vecop X)-f(X)}_{\ell^{p}}^{p}$ against
$(X\mapsto X\Pi)_{\#}\mu$. The average of these pushforward measures is $\mu_{\Gamma}$.\newline
\mbox{Therefore, $\norm{\boldsymbol\Phi_{\Gamma}\circ\vecop-f}_{L_{\mu}^{p}}
\leq\norm{\boldsymbol\Phi\circ\vecop-f}_{L_{\mu_{\Gamma}}^{p}}$.}
If $\mu$ is $\Gamma$-invariant, then $\mu_{\Gamma}=\mu$.}
The estimate for $p=\infty$ follows by taking essential suprema.
When $f$ and $\boldsymbol\Phi\circ\vecop$ are globally $C^{k}$ and $p<\infty$,
the same inequality holds for $C_{\mu}^{k,p}$ and $C_{\mu_{\Gamma}}^{k,p}$,
since permutations only reorder the scalar components and derivative
indices. For compact-open approximation, use the $\Gamma$-invariant compact set
$K_{\Gamma}=\bigcup_{\Pi\in\Gamma}K\Pi$ in place of $K$ for the original approximant.
\par

\paragraph{Step 2.}
We realize the symmetrized network exactly as a transformer,
which inherits its $\Gamma$-permutation equivariance. With $\rho_{i}=e_{i}$,
\cref{thm:compiler} gives
\[
 L_{*}q_{*}\geq|\Gamma|m
 \quad\Longrightarrow\quad
 T_{\boldsymbol\Phi_{\Gamma}}(X)=\boldsymbol\Phi_{\Gamma}(\vecop X),\qquad X\in\R^{d\times n}.
\]
Taking $L=1$, $H=n$, $t=d$, and $q=|\Gamma|m$ in $\mathcal A$
(where $m$ is the common hidden width of the original shallow family
$\boldsymbol\Phi$ before averaging), we obtain an
exact realization with total parameter count $P_{\mathfrak a}\leq\overline{C}_{n,d}|\Gamma|m$ by
\cref{rem:parameter-counts}. For fixed $n$ and $d$, symmetrization thus
preserves the approximation exponents in $P_{\mathfrak a}$.

Therefore, the NN approximants underlying the results in
\cref{sec:hornik,sec:rates} can be symmetrized and realized as
$\Gamma$-permutation-equivariant transformers. The corresponding universality
and approximation-rate results can thus be transferred.
\par}
\end{VRevisionBlackBlock}

\begin{VRevisionBlackBlock}
\section{\textcolor{black}{Detailed comparison with selected literature}}
\label{app:detailed-comparison}
\textcolor{black}{In this section, we further compare our exact realization and approximation results with selected}
\textcolor{black}{results from the literature,  mentioned in the introduction.}

\subsection{\textcolor{black}{Comparison with exact realization results}}
\label{app:exact-realization-comparison}

\textcolor{black}{We compare in detail our approach with selected previous (global) exact realization results for transformers implying transfer principles.}

\begin{itemize}
\item \textcolor{black}{The paper}~\VRevisionPartialCite{kratsios2026adaptivity}[\textcolor{black}{Proposition~A.1}]{kratsios2026adaptivity} \textcolor{black}{uses a} \textbf{\textcolor{black}{single token}} ($\mathcolor{black}{n=1}$\textcolor{black}{), so the unique softmax coefficient is} $\mathcolor{black}{1}$\textcolor{black}{, making their proof technically straightforward: setting (in their notation)} $\mathcolor{black}{Q=K=0}$, $\mathcolor{black}{V=A}$ \textcolor{black}{gives} $\mathcolor{black}{\operatorname{Attn}(z)=Az}$\textcolor{black}{, and copying the bias and activation yields} $\mathcolor{black}{\sigma(Az+b)}$\textcolor{black}{. This reproduces the entire MLP. The paper}~\VRevisionPartialCite{hong2026closedform}[\textcolor{black}{Proposition~C.3}]{hong2026closedform} \textcolor{black}{retains} $\mathcolor{black}{n=1}$ \textcolor{black}{and uses ReLU, accommodating any prescribed} $\mathcolor{black}{H}$ \textcolor{black}{heads by adding} $\mathcolor{black}{H-1}$ \textcolor{black}{zero-output heads. Then,} \VRevisionPartialCite{kratsios2026adaptivity,hong2026closedform}{kratsios2026adaptivity,hong2026closedform} \textcolor{black}{use this to transfer the uniform approximation rates.}
\textcolor{black}{However, when several tokens are visible (in particular,} $\mathcolor{black}{n>1}$\textcolor{black}{), finite softmax scores give each}
\textcolor{black}{a positive weight, so a single head cannot select one token by its weights}
\textcolor{black}{alone. In particular, the choice} $\mathcolor{black}{Q=K=0}$ \textcolor{black}{in}
\VRevisionPartialCite{kratsios2026adaptivity,hong2026closedform}{kratsios2026adaptivity,hong2026closedform} \textcolor{black}{averages the visible token}
\textcolor{black}{values, so} {\textcolor{black}{their single-token construction does not directly extend to}
\textcolor{black}{ordered multi-token inputs.}}

\item \textcolor{black}{The paper}~\VRevisionPartialCite{kratsios2025context}[\textcolor{black}{Proposition~11}]{kratsios2025context}
\textcolor{black}{proposes an exact MLP-to-transformer realization for transformers acting}
\textcolor{black}{on} $\mathcolor{black}{n}$ \textcolor{black}{tokens without positional encodings, under a} 
\textbf{\textcolor{black}{measure-valued formulation of attention}} \textcolor{black}{(see Section}~\textcolor{black}{2.2 there)}
\textcolor{black}{and a} \textbf{\textcolor{black}{specific activation function}} $\mathcolor{black}{\sigma(x)\coloneqq\alpha}_{\mathcolor{black}{1}}\mathcolor{black}{x}^{\mathcolor{black}{p}}$ \textcolor{black}{for} $\mathcolor{black}{x\geq 0}$,  $\mathcolor{black}{\sigma(x)\coloneqq\alpha}_{\mathcolor{black}{2}}\mathcolor{black}{x}$ \textcolor{black}{for} $\mathcolor{black}{x<0}$;
\textcolor{black}{their proof relies on Lemma}~\textcolor{black}{12. However,} \textit{\textcolor{black}{under standard (unmasked)}
 \textcolor{black}{attention for transformers without positional encodings, the analogue of}
 \textcolor{black}{Lemma}~\textcolor{black}{12 fails}}\textcolor{black}{, as the following}
\textcolor{black}{counterexample shows.}

\textcolor{black}{In the setting described, consider the corresponding statement of Lemma}~\textcolor{black}{12 there, e.g., with} $\mathcolor{black}{N=\tilde d=2}$ \textcolor{black}{(using their notations for convenience): this states that,  for every prescribed} $\mathcolor{black}{B\in\mathbb{R}}^{\mathcolor{black}{2\times2}}$\textcolor{black}{, head parameters can be chosen such that attention is}
\[
\mathcolor{black}{\bigoplus}_{\mathcolor{black}{h=1}}^{\mathcolor{black}{2}}\mathcolor{black}{\operatorname{Attn}(X\mid Q}_{\mathcolor{black}{h}}\mathcolor{black}{,K}_{\mathcolor{black}{h}}\mathcolor{black}{,V}_{\mathcolor{black}{h}}\mathcolor{black}{,\lambda)=BX}
\quad\text{\textcolor{black}{for all} }\mathcolor{black}{X\in\mathbb{R}}^{\mathcolor{black}{2\times2}}.
\]
\textcolor{black}{Here} $\mathcolor{black}{\bigoplus}$ \textcolor{black}{concatenates the head outputs,}
$\mathcolor{black}{Q}_{\mathcolor{black}{h}}\mathcolor{black}{,K}_{\mathcolor{black}{h}}\mathcolor{black}{\in\mathbb R}^{\mathcolor{black}{r}_{\mathcolor{black}{h}}\mathcolor{black}{\times 2}}$, $\mathcolor{black}{V}_{\mathcolor{black}{h}}\mathcolor{black}{\in\mathbb R}^{\mathcolor{black}{1\times 2}}$, $\mathcolor{black}{h\leq 2}$,  $\mathcolor{black}{\lambda>0}$.
\textcolor{black}{With} $\mathcolor{black}{X}_{\mathcolor{black}{n}}\mathcolor{black}{:=X}_{\mathcolor{black}{n,:}}^{\mathcolor{black}{\top}}\mathcolor{black}{\in\mathbb R}^{\mathcolor{black}{2}}$\textcolor{black}{, we have}
\(
\bigl(\mathcolor{black}{\operatorname{Attn}(X\mid Q}_{\mathcolor{black}{h}}\mathcolor{black}{,K}_{\mathcolor{black}{h}}\mathcolor{black}{,V}_{\mathcolor{black}{h}}\mathcolor{black}{,\lambda)}\bigr)_{\mathcolor{black}{n,:}}^{\mathcolor{black}{\top}}
\mathcolor{black}{=\sum}_{\mathcolor{black}{m=1}}^{\mathcolor{black}{2}}
\frac{\mathcolor{black}{e}^{\mathcolor{black}{\lambda\langle K}_{\mathcolor{black}{h}}\mathcolor{black}{X}_{\mathcolor{black}{n}}\mathcolor{black}{,Q}_{\mathcolor{black}{h}}\mathcolor{black}{X}_{\mathcolor{black}{m}}\mathcolor{black}{\rangle}}}{\mathcolor{black}{\sum}_{\mathcolor{black}{k=1}}^{\mathcolor{black}{2}}\mathcolor{black}{e}^{\mathcolor{black}{\lambda\langle K}_{\mathcolor{black}{h}}\mathcolor{black}{X}_{\mathcolor{black}{n}}\mathcolor{black}{,Q}_{\mathcolor{black}{h}}\mathcolor{black}{X}_{\mathcolor{black}{k}}\mathcolor{black}{\rangle}}}
\mathcolor{black}{V}_{\mathcolor{black}{h}}\mathcolor{black}{X}_{\mathcolor{black}{m}}.
\)
\textcolor{black}{This claim cannot hold. Indeed, take}
$\mathcolor{black}{X=}\left(\begin{smallmatrix}\mathcolor{black}{1}&\mathcolor{black}{0}\\\mathcolor{black}{1}&\mathcolor{black}{0}\end{smallmatrix}\right)$\textcolor{black}{, and}
$\mathcolor{black}{B=}\left(\begin{smallmatrix}\mathcolor{black}{1}&\mathcolor{black}{0}\\\mathcolor{black}{0}&\mathcolor{black}{0}\end{smallmatrix}\right)$.
\textcolor{black}{Since} $\mathcolor{black}{X}_{\mathcolor{black}{1}}\mathcolor{black}{=X}_{\mathcolor{black}{2}}\mathcolor{black}{=(1,0)}^{\mathcolor{black}{\top}}$\textcolor{black}{, we have} $\mathcolor{black}{K}_{\mathcolor{black}{h}}\mathcolor{black}{X}_{\mathcolor{black}{1}}\mathcolor{black}{=K}_{\mathcolor{black}{h}}\mathcolor{black}{X}_{\mathcolor{black}{2}}$ \textcolor{black}{for every head} $\mathcolor{black}{h}$\textcolor{black}{, regardless of its parameters.}
\textcolor{black}{The two query positions therefore assign the same weight to each source token and receive the same output from every head.}
\textcolor{black}{If the claimed identity held, the common output row} $\mathcolor{black}{y}$ \textcolor{black}{would have width} $\mathcolor{black}{2}$\textcolor{black}{, i.e.}\ $\mathcolor{black}{y\in\mathbb{R}}^{\mathcolor{black}{1\times2}}$\textcolor{black}{; then}
\[
\mathcolor{black}{\bigoplus}_{\mathcolor{black}{h=1}}^{\mathcolor{black}{2}}\mathcolor{black}{\operatorname{Attn}(X\mid Q}_{\mathcolor{black}{h}}\mathcolor{black}{,K}_{\mathcolor{black}{h}}\mathcolor{black}{,V}_{\mathcolor{black}{h}}\mathcolor{black}{,\lambda)}
\mathcolor{black}{=}\begin{pmatrix}\mathcolor{black}{y}\\\mathcolor{black}{y}\end{pmatrix}
\mathcolor{black}{\ne BX=}\begin{pmatrix}\mathcolor{black}{1}&\mathcolor{black}{0}\\\mathcolor{black}{0}&\mathcolor{black}{0}\end{pmatrix}.
\]
\textcolor{black}{Thus no choice of head parameters can realize the claimed identity for this} $\mathcolor{black}{B}$.
\end{itemize}

\textcolor{black}{In contrast, in our paper, we use positional encodings and} \textbf{\textcolor{black}{standard softmax attention}} \textcolor{black}{in the} \textbf{\textcolor{black}{multi-token}} \textcolor{black}{setting (}$\mathcolor{black}{n>1}$\textcolor{black}{) to exactly realize network families with shared weights and affine positional biases, for any activation function. To overcome the issues mentioned above, our main new technical contribution is to} \textit{\textcolor{black}{engineer a new exact recovery mechanism}}\textcolor{black}{, which we describe in detail in Appendix}~\textcolor{black}{\ref{app:proof-compiler}, leading to the exact realization theorem (\cref{thm:compiler}) and transfer principles.}

\subsection{\textcolor{black}{Comparison with approximation results}}

\textcolor{black}{We compare our approach with selected earlier transformer approaches that use attention to gather token information for approximation.}

\begin{itemize}
\item \textcolor{black}{The paper}~\VRevisionPartialCite{yu2025headcount}{yu2025headcount} \textcolor{black}{obtains uniform} $\mathcolor{black}{\varepsilon}$\textcolor{black}{-approximation}
\textcolor{black}{of generalized} $\mathcolor{black}{D}$\textcolor{black}{-retrieval targets using a five-layer} \textbf{\textcolor{black}{ReLU}} \textcolor{black}{feed-forward}
\textcolor{black}{network and an encoder and feed-forward parameter budget of}
$\mathcolor{black}{O(\varepsilon}^{\mathcolor{black}{-(1+\gamma)}})$ \textcolor{black}{under their component approximation assumptions.}
\textcolor{black}{In their proof, they are able to  exactly recover the input using a single uniform softmax head.}
\textcolor{black}{However, to achieve this, they use a} \textbf{\textcolor{black}{non-standard position-dependent embedding}} \textcolor{black}{layer} $\mathcolor{black}{E}_{\mathcolor{black}{j}} \mathcolor{black}{x}_{\mathcolor{black}{j}}\mathcolor{black}{=e}_{\mathcolor{black}{j}}\mathcolor{black}{\otimes x}_{\mathcolor{black}{j}}$,
\textcolor{black}{where} $\mathcolor{black}{E}_{\mathcolor{black}{j}}\mathcolor{black}{=e}_{\mathcolor{black}{j}}\mathcolor{black}{\otimes I}_{\mathcolor{black}{d}}\mathcolor{black}{\in\R}^{\mathcolor{black}{nd\times d}}$\textcolor{black}{. Furthermore, no exact realization theorem is stated.}

\textcolor{black}{In contrast, we use transformers with positional encoding and a} \textbf{\textcolor{black}{standard embedding}} \textcolor{black}{layer}  $\mathcolor{black}{E}_{\mathcolor{black}{\mathrm{in}}}\mathcolor{black}{X+P}_{\mathcolor{black}{\mathrm{pos}}}$\textcolor{black}{, with shared} $\mathcolor{black}{E}_{\mathcolor{black}{\mathrm{in}}}\mathcolor{black}{\in\R}^{\mathcolor{black}{w\times d}}$ \textcolor{black}{(e.g., as in} \VRevisionPartialCite{jiao2025regression}{jiao2025regression}\textcolor{black}{) and model width} $\mathcolor{black}{w=2d+g+\min\{q,nd\}}$\textcolor{black}{. Our \cref{thm:compiler}  realizes a prescribed shallow network family}
\textcolor{black}{exactly  for} \textbf{\textcolor{black}{any activation function}}\textcolor{black}{, allowing us to transfer classical NN universality results and rates.}

\item \textcolor{black}{The paper}~\VRevisionPartialCite{backdeluca2025positional}{backdeluca2025positional} \textcolor{black}{shows that transformers with positional attention can approximate computations in the Massively Parallel Computation model, using positional attention}
$\mathcolor{black}{A=\operatorname{softmax}((PW}_{\mathcolor{black}{Q}}\mathcolor{black}{)(PW}_{\mathcolor{black}{K}})^{\mathcolor{black}{\top}})$
\textcolor{black}{(in place of the standard masked attention in Definition}~\textcolor{black}{\ref{def:class-pe}).}
\textcolor{black}{Their proof uses such attention to gather information to invoke NN universal approximation.}
\textcolor{black}{However, they provide} \textbf{\textcolor{black}{no exact realization}} \textcolor{black}{theorem for a prescribed NN family,}
\textbf{\textcolor{black}{nor}} \textcolor{black}{do they state} \textbf{\textcolor{black}{universality}} \textcolor{black}{theorems or approximation} \textbf{\textcolor{black}{rates}}.

\textcolor{black}{In contrast, our \cref{thm:compiler} realizes a prescribed shallow family with shared weights}
\textcolor{black}{and affine positional biases exactly, using standard softmax self-attention.}
\textcolor{black}{It allows us to transfer universality and approximation rates from classical NN theory.}

\item \textcolor{black}{The paper}~\VRevisionPartialCite{alberti2023sumformer}{alberti2023sumformer} \textcolor{black}{proves} \textbf{\textcolor{black}{uniform}} \textcolor{black}{universal approximation}
\textcolor{black}{of continuous permutation-equivariant maps on compact domains via transformers}
\textbf{\textcolor{black}{without positional encodings}}.
\textcolor{black}{In their proof, softmax attention gathers the input information}
\textcolor{black}{and feed-forward sublayers perform the approximation. However, they provide} \textbf{\textcolor{black}{no exact realization}} \textcolor{black}{theorem for a prescribed family of NNs,}
\textbf{\textcolor{black}{nor}} \textcolor{black}{do they prove} \textbf{\textcolor{black}{derivative-universality}} \textcolor{black}{or approximation} \textbf{\textcolor{black}{rates}} \textcolor{black}{in the total parameter count for specified smoothness classes.}

\textcolor{black}{In contrast, our \cref{thm:compiler} realizes first a prescribed family of NNs} 
\textcolor{black}{exactly. This allows us to transfer universal approximation and rates from classical NN theory to positional transformers.}

\item \textcolor{black}{The paper}~\VRevisionPartialCite{siegel2026equivariant}{siegel2026equivariant} \textcolor{black}{proves} \textbf{\textcolor{black}{uniform}}
\textcolor{black}{approximation of} \textbf{\textcolor{black}{permutation-equivariant}} $\mathcolor{black}{\alpha}$\textcolor{black}{-H\"older maps on}
$\mathcolor{black}{([0,1]}^{\mathcolor{black}{d}})^{\mathcolor{black}{n}}$ \textcolor{black}{by transformers with} \textbf{\textcolor{black}{ReLU}} \textcolor{black}{sublayers} \textbf{\textcolor{black}{without positional encoding}}\textcolor{black}{, with a parameter bound of}
$\mathcolor{black}{\widetilde O(\varepsilon}^{\mathcolor{black}{-nd/(2\alpha)}})$ \textcolor{black}{under their dimension assumptions.}
\textcolor{black}{In their proof, softmax attention gathers the input information}
\textcolor{black}{and deep feed-forward sublayers perform the approximation.}

\textcolor{black}{Our}
 \textcolor{black}{\cref{thm:compiler} exactly realizes prescribed families of shallow NNs,}
\textcolor{black}{and \cref{prop:compiler-deep} extends this result to  deep NNs for} \textbf{\textcolor{black}{any activation}} \textcolor{black}{function. Applying this extension in Appendix}~\textcolor{black}{\ref{sec:deep}}
\textcolor{black}{to deep ReLU rates}~\VRevisionPartialCite{siegel2023optimal}{siegel2023optimal}\textcolor{black}{, we can recover the same parameter exponent}
$\mathcolor{black}{nd/(2\alpha)}$ \textcolor{black}{for uniform approximation of}  $\mathcolor{black}{\alpha}$\textcolor{black}{-H\"older maps by} \textbf{\textcolor{black}{positional}}
\textcolor{black}{transformers.}
\textcolor{black}{Furthermore, Appendix}~\textcolor{black}{\ref{sec:deep} also allows us to transfer} \textbf{\textcolor{black}{Sobolev rates}}, \textbf{\textcolor{black}{including} $\mathcolor{black}{L}^{\mathcolor{black}{p}}$ \textcolor{black}{rates,}} \textcolor{black}{from}
\textcolor{black}{deep NNs}~\VRevisionPartialCite{guhring2020error,deryck2021tanh}{guhring2020error,deryck2021tanh} \textcolor{black}{to positional transformers} 
\textcolor{black}{(rates not covered by} \VRevisionPartialCite{siegel2026equivariant}{siegel2026equivariant}).
\end{itemize}
\par
\end{VRevisionBlackBlock}

\paragraph{Acknowledgments.}
The author is grateful to Anastasis Kratsios for helpful discussions.
The author acknowledges funding by the Deutsche Forschungsgemeinschaft (DFG, German Research Foundation)
-- CRC/TRR 388 ``Rough Analysis, Stochastic Dynamics and Related Fields'' -- Project ID 516748464.
\paragraph{AI use statement.}
The author proposed the mathematical approach and used ChatGPT (OpenAI) and Claude (Anthropic) to assist in reviewing related literature, developing mathematical claims and proofs, and preparing initial drafts of parts of the manuscript.
Throughout the project, the author reviewed {and revised} all AI-assisted material {and} identified {and corrected} gaps in the arguments and {in the exposition}.
The author takes full responsibility for the content of the manuscript.

\begingroup
\footnotesize
\bibliographystyle{abbrv}
\bibliography{ATT}
\endgroup

\end{document}